\documentclass[acmlarge,screen]{acmart}
\acmJournal{IMWUT}
\setcopyright{cc}
\setcctype{by}
\acmYear{2026}
\copyrightyear{2026}
\acmVolume{10}
\acmNumber{4}
\acmArticle{221}
\acmMonth{12}
\acmDOI{10.1145/3857946}

\AtBeginDocument{\hypersetup{pdfsubject={Accepted author manuscript for ACM IMWUT}}}

\usepackage{amsmath}
\allowdisplaybreaks
\usepackage{array}
\usepackage{booktabs}
\usepackage{circuitikz}
\usepackage{enumerate}
\usepackage{float}
\usepackage[T1]{fontenc}
\usepackage{graphicx}
\usepackage[utf8]{inputenc}
\usepackage{listings}
\usepackage{longtable}
\usepackage{lscape}
\usepackage{mathtools}
\usepackage{microtype}
\usepackage{multicol}
\usepackage{multirow}
\usepackage{subcaption}
\usepackage{siunitx}
\usepackage{tabularx}
\newcolumntype{Y}{>{\raggedright\arraybackslash}X}
\usepackage{textcomp}
\usepackage{tikz}
\usepackage{url}
\usepackage{xcolor}
\usepackage{algorithm}
\usepackage{algorithmic}
\usepackage{placeins}
\begin{document}

\title[MaskTag: Self-Referenced Passive Respiratory Humidity Tracking]{\textit{MaskTag}: A Self-Referenced Passive Interface for Respiratory Humidity Tracking on Face-Mask Valves under Dynamic Wear}

\author{Yongzhi Huang}
\orcid{0000-0003-3728-3502}
\correspondingauthor
\affiliation{%
  \department{Faculty of Computer Science and Artificial Intelligence}
  \institution{Shenzhen University of Advanced Technology}
  \city{Shenzhen}
  \country{China}}
\email{huangyongzhi@email.szu.edu.cn}

\author{Jiayi Zhao}
\orcid{0009-0001-8121-0063}
\affiliation{%
  \department{Data Science and Analytics Thrust, Information Hub}
  \institution{The Hong Kong University of Science and Technology (Guangzhou)}
  \city{Guangzhou}
  \postcode{511453}
  \country{China}}
\email{jzhao238@connect.hkust-gz.edu.cn}

\author{Wenyu Wang}
\orcid{0000-0001-6580-8236}
\affiliation{%
  \department{Smart Manufacturing Thrust, Systems Hub}
  \institution{The Hong Kong University of Science and Technology (Guangzhou)}
  \city{Guangzhou}
  \postcode{511453}
  \country{China}}
\email{wenyuwang@hkust-gz.edu.cn}

\author{Kaishun Wu}
\orcid{0000-0003-2216-0737}
\affiliation{%
  \department{Data Science and Analytics Thrust, Information Hub}
  \institution{The Hong Kong University of Science and Technology (Guangzhou)}
  \city{Guangzhou}
  \postcode{511453}
  \country{China}}
\email{wuks@hkust-gz.edu.cn}
\renewcommand{\shortauthors}{Huang et al.}

\authorsaddresses{%
Authors' Contact Information: \href{https://orcid.org/0000-0003-3728-3502}{Yongzhi Huang} (corresponding author), Faculty of Computer Science and Artificial Intelligence,
Shenzhen University of Advanced Technology, Shenzhen, China,
\href{mailto:huangyongzhi@email.szu.edu.cn}{huangyongzhi@email.szu.edu.cn};
\href{https://orcid.org/0009-0001-8121-0063}{Jiayi Zhao}, Data Science and Analytics Thrust, Information Hub,
The Hong Kong University of Science and Technology (Guangzhou), Guangzhou 511453, China,
\href{mailto:jzhao238@connect.hkust-gz.edu.cn}{jzhao238@connect.hkust-gz.edu.cn};
\href{https://orcid.org/0000-0001-6580-8236}{Wenyu Wang}, Smart Manufacturing Thrust, Systems Hub,
The Hong Kong University of Science and Technology (Guangzhou), Guangzhou 511453, China,
\href{mailto:wenyuwang@hkust-gz.edu.cn}{wenyuwang@hkust-gz.edu.cn};
\href{https://orcid.org/0000-0003-2216-0737}{Kaishun Wu}, Data Science and Analytics Thrust, Information Hub,
The Hong Kong University of Science and Technology (Guangzhou), Guangzhou 511453, China,
\href{mailto:wuks@hkust-gz.edu.cn}{wuks@hkust-gz.edu.cn}.
}

\begin{abstract}

Face masks are widely used across healthcare, occupational, and everyday protection, and their position at the respiratory interface provides a convenient channel for sampling the in-mask microenvironment, including respiratory humidity. Yet passive sensing on a moving face remains fragile: body loading, pose changes, polarization mismatch, and multipath can produce link variations larger than the humidity-induced perturbation. Deployment also demands low cost, a tightly constrained footprint, control of respiratory-path material exposure, and robust, stable fabrication.

We present MaskTag, a compact passive tag that integrates sensing and communication within the mask-valve footprint, enabling meter-scale tracking of respiratory relative humidity (RH) as wearers move and share the reader environment. To separate humidity from common link drift, the tag encodes RH in the spectral spacing between an exposed sensing resonance and a co-located sealed reference. To obtain breath-scale response and recovery, we develop Lock-and-Thread PEDOT:PSS (LaT-PEDOT), a mask-compatible process for poly(3,4-ethylenedioxythiophene):\allowbreak poly(styrene sulfonate) that combines molecular stabilization with laser-patterned microfilaments. A non-contact capacitance--resistance--capacitance (C--R--C) path then converts its monotonic resistance response into MHz-scale sensing-resonance shifts, reducing dependence on fragile amplitude features. A wide-angle ring-slot aperture improves the readability of the paired resonances during head rotation and body motion without beam steering; MirrorSplit wearer identity encoding (MirrorSplit-ID) embeds identity features in the same aperture and bandwidth to separate concurrent wearers. MaskTag exhibits a near-linear response to RH (\(R^2=0.98\)) and supports concurrent wireless RH tracking across multiple wearers. Using a software-defined radio (SDR) reader operating in the 5 GHz Wi-Fi band, it tracked respiratory humidity across 15 participants during three-hour continuous-wear sessions, yielding a median participant-level mean absolute error (MAE) of 0.67\% RH and a median Pearson correlation of \(r=0.994\). Its material design and fabrication process also demonstrated repeated-cycle and short-term storage stability: repeated, nearly nine-hour cyclic-humidity tests at three checkpoints spanning 15 days yielded a pooled MAE of \(\SI{1.03}{\percent}\) RH without special storage handling. Together, these results establish a new passive sensing-and-communication route toward personalized hydration checks and alerts related to dehydration risk or other physiological anomalies. The same trajectories can inform fatigue and heat-strain warnings and respiratory-microclimate management.

\end{abstract}


\maketitle
\hypersetup{pdfauthor={Yongzhi Huang, Jiayi Zhao, Wenyu Wang, Kaishun Wu},pdfsubject={Accepted author manuscript for ACM IMWUT}}
\noindent{\small\textit{Author manuscript.} The journal version is accepted for publication in ACM IMWUT~\citep{Huang2026MaskTagIMWUT}.}\par
\raggedbottom

\begin{figure}[tbp]
    \centering
    \includegraphics[width=\linewidth]{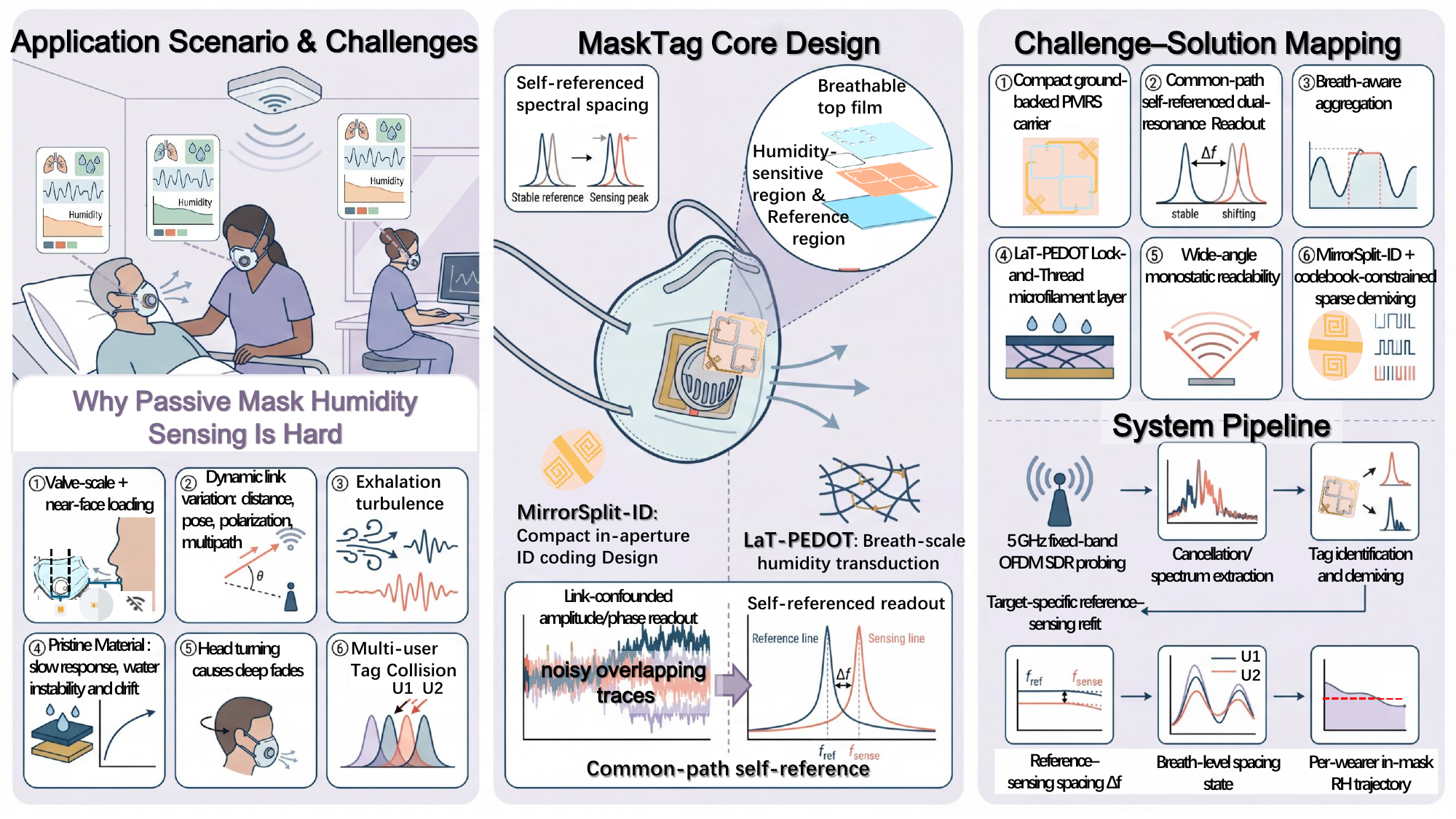}
    \caption{MaskTag overview: turning a dynamic passive mask link into a motion-tolerant respiratory-humidity interface. The left panel establishes the multi-wearer scenario and six coupled obstacles to passive mask humidity sensing: valve-scale near-face loading, dynamic link variation, exhalation turbulence, slow and unstable material response, head-motion fades, and tag collisions. The center panel presents the valve-integrated, common-path self-referenced design: breath-scale humidity transduction, paired reference and sensing resonances on a wide-angle monostatic Phase-Mirror Ring-Slot (PMRS) carrier, and compact in-aperture identity coding. The right panel maps each obstacle to the corresponding material, radio-frequency, or inference mechanism. It also traces the reader pipeline from fixed-band orthogonal frequency-division multiplexing (OFDM) spectral probing with a software-defined radio (SDR) through per-packet adaptive complex-domain static-background cancellation, curvature-enhanced spectral feature extraction, and codebook-constrained sparse demixing in the spectral-feature domain. The pipeline then tracks per-tag resonances and estimates in-mask RH for each wearer. The resulting co-design converts unstable, overlapping on-face spectra into tag-specific, self-referenced RH trajectories.}
    \Description{Three-column system diagram. Left: several mask wearers share a wireless reader; six illustrated challenges concern near-face loading, changing links, breath turbulence, material response, head motion, and colliding tags. Center: an exploded mask-valve inset combines a humidity-sensitive region, a reference region, microfilaments, and compact identity features. Paired resonance positions replace overlapping amplitude traces as the sensing cue. Right: arrows connect fixed-band SDR probing, spectral feature extraction, identity-conditioned demixing, resonance-spacing tracking, breath aggregation, and separate humidity trajectories for individual wearers.}
\label{fig:project_introduction}
\end{figure}

\section{Introduction}\label{sec:Introduction}
Ubiquitous sensing systems increasingly repurpose everyday objects and lightweight contact interfaces to capture fine-grained physical and physiological states~\citep{Huang2021ViLiquid,Huang2023PortableLiquid,Huang2021Lili,Huang2024Beverage}. Along the respiratory pathway, face masks offer a particularly direct sensing vantage point: their continuous exposure to exhaled airflow makes the in-mask microenvironment accessible across clinical, occupational, and daily settings. Yet turning a disposable mask into a practical respiratory sensor requires a low-cost, battery-free form factor rather than bulky rigid electronics or onboard power modules~\citep{Curtiss2021FaceBit, Adhikary2023SpiroMask}. The in-mask microenvironment changes continuously with exhaled breath~\citep{Daviskas1990HeatWater, CourtneyBax2021MaskHumidity, Mansour2020ExhaledRH}. Within this space, relative humidity (RH) directly captures respiratory moisture exchange and provides a valuable window into wearer-specific physiological state~\citep{Marshall2021SystemicRehydration, Noble2007RespiratoryMoisture}. Continuous RH trajectories can inform respiratory microclimate management, fatigue and heat-strain warnings, and personalized hydration assessments~\citep{NIOSH2016Heat, Notley2018WearableHeat} (see Appendix~\ref{ap:motivating_observation} and Fig.~\ref{fig:water_lack} for our preliminary longitudinal observations linking in-mask RH to hydration state). Delivering these insights in practice requires reliable longitudinal RH tracking during natural wear, where head and facial movements induce wireless channel fluctuations far larger than the underlying humidity signal.

To track humidity through this moving link, passive radio-frequency (RF) sensing must distinguish humidity-induced changes from variations in propagation and tag geometry. Existing approaches infer material or environmental states from phase, received signal strength, or tag-response changes \citep{Wang2017MobiCom_TagScan, Sun2024MobiCom_GasTag, Bianco2021Sensorized}. These observables are also affected by tag orientation, bending, and the RF environment \citep{Wang2019Are}, so their use on a moving face requires separating the humidity response from these disturbances.

At the mask valve, this separation must fit within a constrained wearable structure. Radio-frequency identification (RFID) designs already couple antenna form factor, body loading, and wireless readout \citep{Behera2020Wearable}; here, the sensing and antenna structure must fit within a \SI{25}{\milli\meter} breathing valve. Multiple wearers add tag collisions at a shared reader \citep{Khadka2017Tag-to-Tag, Xu2021Embracing}. The required response must therefore remain readable during head motion and attributable to the correct wearer within the same compact aperture and operating band.

Alongside separating humidity from link variation, respiratory humidity tracking requires a sensing layer that can follow the underlying respiratory changes. A sensing layer placed at the breathing valve must also address potential material toxicity and meet respiratory-path material-safety and biocompatibility requirements~\citep{ISO18562-1-2024, ISO10993-1-2025}. Poly(3,4-ethylenedioxythiophene):\allowbreak poly(styrene sulfonate) (PEDOT:PSS) is water-processable and can be engineered into a conductive material for wearable bioelectronic interfaces \citep{Lu2019Pure}. However, an untreated PEDOT:PSS film takes up water and swells at high humidity \citep{Biessmann2018NR}. Retained water is difficult to release, preventing the resistance from recovering between breaths \citep{Zhanshayeva2019ACSomega} and limiting the film's suitability for respiratory applications. The sensing layer must therefore pair a biofriendly material design with sufficiently fast recovery to support breathing-timescale tracking.

Under these constraints, MaskTag constructs a respiratory humidity spectral feature that remains interpretable as the on-face wireless link changes. It is a compact passive sensing-and-communication system that establishes the breathing valve as a motion-tolerant respiratory sensing interface for remotely tracking the in-mask microenvironment during wear. Fig.~\ref{fig:project_introduction} presents the challenges of this application and the solution design. MaskTag shifts from reliance on absolute wireless amplitude or phase features to common-path self-reference. In this mechanism, a humidity-sensitive resonance and a sealed reference resonance share the same carrier, and the spectral spacing between them encodes relative humidity (RH). Near-body loading and environmental changes mainly produce shared spectral drift in the two resonances, while humidity selectively shifts the exposed sensing resonance. Because the reader accepts an RH measurement only when both resonances pass joint confidence gating, ambiguous frames caused by severe motion fades are filtered out rather than corrupting the trajectory. This mechanism converts a fragile absolute link measurement into a self-contained differential readout within a single tag. Translating this principle into a valve-scale device requires three co-designed components. First, to achieve second-scale sorption and desorption without baseline drift, we develop Lock-and-Thread PEDOT:PSS (LaT-PEDOT), which combines molecular crosslinking with laser-patterned microfilaments to shorten vapor diffusion paths. Second, a non-contact capacitance--resistance--capacitance (C--R--C) coupling branch maps the film's monotonic resistance drop into an MHz-scale shift of the sensing resonance without shorting the slot. Third, to maintain readout continuity and multi-user separability during natural movement, a ground-backed Phase-Mirror Ring-Slot (PMRS) aperture sustains wide-angle backscatter across head rotations, while in-aperture MirrorSplit identity encoding (MirrorSplit-ID) embeds paired microspiral signatures in the same band to bind each resonance pair to its wearer.

MaskTag uses an orthogonal frequency-division multiplexing (OFDM) software-defined radio (SDR) reader operating in the 5 GHz Wi-Fi band to sample the shared frequency band, separate concurrent tags, track reference--sensing peak pairs, and recover each wearer's RH trajectory. Here, Wi-Fi-band denotes the operating spectrum; the evaluated SDR reader provides the complex spectral samples used by the sensing pipeline. The material, aperture, and identity mechanisms thus support the same humidity-coded spectral observable throughout this measurement chain.

MaskTag is evaluated here as a non-clinical respiratory-microclimate monitor, using a synchronized local RH sensor as the measurement reference. The evaluation validates MaskTag's stable encoding and tracking of RH. The spectral spacing between the reference and sensing resonances tracks chamber RH with a near-linear relationship (\(R^2=0.98\)). Across 15 participants, an OFDM SDR reader operating in the 5 GHz Wi-Fi band tracked MaskTag at a reader--tag distance of \SI{2}{\meter} during three-hour continuous wearing sessions. Against the synchronized compact in-mask RH reference, the participant-level median mean absolute error (MAE) was \SI{0.67}{\percent} RH, the median Pearson correlation coefficient was \(r=0.994\), and the median participant-level fraction of estimates within the \(\pm 2\%\) RH measurement-tolerance band was 97.4\%. During concurrent operation with multiple wearers, random head turns produced 92.5\% output coverage and 98.3\% wearer-identification accuracy among accepted frames without beam steering. From rest to walking at \SI{2.0}{\meter\per\second}, speed-conditioned RH MAE ranged from \SI{0.96}{\percent} RH to \SI{3.08}{\percent} RH. Across the evaluated speed range, the fitted trajectories continued to follow the principal reference changes and retained visible breathing cycles. Repeated near-nine-hour cyclic-humidity tests across a 15-day interval, using unchanged initial tag-level mappings, yielded a pooled MAE of \SI{1.03}{\percent} RH.

MaskTag establishes the breathing valve as a motion-tolerant passive respiratory-humidity interface for meter-scale tracking during dynamic wear. This central systems contribution is enabled and validated through three advances.

First, we introduce common-path self-reference for passive respiratory-humidity sensing. The resulting within-tag relative observable remains interpretable as the wireless link changes, extending spectral sensing beyond the tracking of a single absolute frequency shift.

Second, we integrate breath-scale LaT-PEDOT transduction with a non-contact C--R--C sensing branch within the mask-valve footprint. A wide-angle monostatic PMRS aperture and in-aperture MirrorSplit-ID encoding support the readability and wearer attribution of the same self-referenced humidity measurement during dynamic wear.

Third, we demonstrate that a fixed tag-specific spectral-spacing-to-RH mapping established before participant testing supports meter-scale longitudinal tracking without wearer-, session-, motion-, or concurrency-specific refitting. By jointly reporting RH error, trajectory agreement, confidence-gated output coverage, wearer attribution, motion-dependent error, and mapping stability, the evaluation demonstrates both the tracking accuracy of MaskTag and its operating boundaries under practical wear.

\section{System Overview}\label{sec:SystemOverview}

The system pairs a passive tag on a face-mask breathing valve with a reusable Wi-Fi-band reader. It is designed for reader-covered clinical and occupational settings, such as nursing stations, inpatient rooms, operating rooms, and work areas where masks are already worn. The tag samples the in-mask respiratory microclimate, while spectral processing and RH estimation run at the reader. The reader prototype uses a universal software radio peripheral (USRP).

On the mask side (Sec.~\ref{sec:principles}), a ground-backed PMRS carrier co-locates an exposed humidity-sensitive resonance at $f_s(t)$ and a sealed reference resonance at $f_r(t)$, encoding in-mask RH in their nonnegative spectral spacing $\Delta f(t)$ (Sec.~\ref{sec:Frequency-Offset}). To sustain link readability on a moving head without active beam steering, the circumferential PMRS slot mitigates deep monostatic fades across pitch and yaw rotations (Sec.~\ref{sec:PMRS}). Within the same footprint and frequency span, mirrored microspiral pairs along the feedline (MirrorSplit-ID) introduce narrowband spectral signatures aligned to designated OFDM subcarriers, enabling multi-wearer differentiation without splitting the operating band (Sec.~\ref{sec:MultiTag}).

On the reader side, a co-located 5 GHz OFDM USRP transceiver continuously probes the shared spectrum and extracts per-packet complex channel responses. Given the superposed reflection from multiple wearers, the demixing pipeline (Sec.~\ref{sec:masktag_id_method}) first identifies active tags via codebook-constrained sparse recovery and rejects low-confidence frames. For each validated wearer, the reader subtracts the reconstructed interference of co-channel tags and refits $f_r(t)$ and $f_s(t)$ at sub-subcarrier resolution. Finally, a breath-aware temporal aggregator (Sec.~\ref{sec:Breathing}) segments respiratory cycles, extracts stable exhalation plateaus, and converts the resulting spacing trajectory into continuous RH estimates via each tag's pre-calibrated linear mapping (evaluated against a synchronized in-mask reference hygrometer in Sec.~\ref{sec:Evaluation}).

\section{Related Work}
\label{sec:related}

\paragraph{Mask-based and breath-oriented sensing.}
Wearable devices support everyday interaction and physiological sensing~\citep{Huang2018Oinput,Huang2025EarCSI,Huang2026EarLog}. Prior smart-mask systems have demonstrated the value of in-mask respiratory monitoring. FaceBit attaches an active sensing platform to masks~\citep{Curtiss2021FaceBit}, while SpiroMask uses microphones to estimate lung-function-related variables~\citep{Adhikary2023SpiroMask}. Other smart-mask systems use pressure sensors, wireless circuits, microfluidics, or electrochemical modules~\citep{Zhong2022SmartFaceMask,Ye2022ZeroPowerSmartMask,Heng2024EBCare,Barandun2025MaskPrintedSensor}. UbiBreathe, MultiSense, and SpaceBeat infer breathing from wireless-channel changes rather than directly sampling local in-mask humidity~\citep{Abdelnasser2015UbiBreathe,Zeng2020MultiSense,Li2024SpaceBeat}. These approaches differ in the respiratory quantities they capture and the location at which they acquire them. MaskTag focuses on the local humidity trajectory introduced above: a valve-scale, battery-free tag samples the in-mask microenvironment and is read remotely without on-mask computation or powered electronics.

\paragraph{Humidity materials and passive RF readout.}
Prior work has demonstrated PEDOT:PSS humidity sensing~\citep{Abbasi2015Humidity}, moisture-stable PEDOT:PSS/poly(ethylene glycol) (PEG) hybrid films~\citep{Zhu2017PEDOTPEG}, and PEDOT:PSS stabilization with poly(ethylene glycol) diglycidyl ether (PEGDGE)~\citep{Solazzo2019PEGDE}. PEDOT:PSS also has an established role in wearable bioelectronics~\citep{Lu2019Pure}. Polymer-loaded radio-frequency identification (RFID) and chipless humidity tags provide passive wireless readout of moisture-responsive materials~\citep{Manzari2012HumiditySensingRFID,Virtanen2011InkjetHumidityRFID,Borgese2017ChiplessHumidityRFID,Bianco2021Sensorized}. The channel-based approach mm-Humidity instead estimates environmental humidity from millimeter-wave channel measurements~\citep{Dai2018mmHumidity}. At the mask valve, the target is the local respiratory microenvironment, and its repeated near-saturated humidity pulses require second-scale response and recovery from the sensing layer. Wireless readout must preserve this response while the face moves: phase, received signal strength, and tag-response observables used in passive RF sensing~\citep{Wang2017MobiCom_TagScan,Sun2024MobiCom_GasTag,Bianco2021Sensorized} are also affected by orientation, bending, and the RF environment~\citep{Wang2019Are}. Thus, a humidity-sensitive material or a readable passive tag alone does not resolve the combined requirement for breath-scale transduction and motion-tolerant humidity readout. MaskTag addresses this requirement within one valve-scale structure by coupling LaT-PEDOT to the non-contact C--R--C sensing branch and encoding RH in the spectral spacing between the sensing and reference resonances.

\paragraph{Concurrency and direction robustness.}
Concurrent RF systems separate tags or people through several complementary mechanisms. Commodity Wi-Fi backscatter provides a communication substrate for RF-powered tags~\citep{Kellogg2014WiFiBackscatter,Zhang2016SenSys_HitchHike}. OFDM-based tags and collision-aware systems use time- or frequency-division multiplexing, orthogonal coding, or collision decoding to support concurrent or scalable communication~\citep{Zhao2019OFDMAEnabledWiFiBackscatter,Du2024Orthcatter,Khadka2017Tag-to-Tag,Xu2021Embracing,Xie2024MobiCom_uTag}; RF vital-sign systems such as SpaceBeat separate people through spatial and channel structure~\citep{Li2024SpaceBeat}. In acoustics, Chameleon separates overlapping keystrokes and adapts recognition to changing recording conditions~\citep{Zhao2024Chameleon}. The RF approaches above establish communication or spatial separation, whereas MaskTag must associate each overlapping reference--sensing pair with its wearer while preserving the humidity-dependent displacement within a shared band.

Readout geometry presents a related constraint. Millimeter-wave backscatter and localization systems use high-frequency comb or beam structure~\citep{Chae2024mmComb,Bae2024SuperSight}, smart-surface and reconfigurable intelligent surface (RIS) systems use external passive or reconfigurable infrastructure~\citep{Li2023RIScan,Nolan2021RoS,Zhao2024RIScatter}, and on-body RFID designs reduce body-induced read-range loss through antenna and ground-backed structures~\citep{Paramasivam2024OnBodyReview}. MaskTag combines a wide-angle PMRS aperture with in-aperture MirrorSplit-ID so that both resonances remain readable during head rotation and attributable within the same valve-scale aperture and operating band.

\section{Breath-Scale Self-Referenced Humidity Transduction}
\label{sec:principles}

The mask valve exposes the tag to respiratory humidity, but the reader observes only a backscattered spectrum through a moving, lossy, near-face link. MaskTag therefore needs a chain that converts humidity into an electrical response, maps that response to a local resonance displacement, and realizes the displacement on a valve-scale carrier. The co-located reference resonance then decouples this humidity-induced shift from dynamic link variations.

\subsection{Breath-Scale Resistive Humidity Transduction}
\label{sec:sensing_layer}

\subsubsection{Humidity-Dependent Resistance}

\begin{figure}[tbp]
    \centering
    \includegraphics[width=0.55\linewidth]{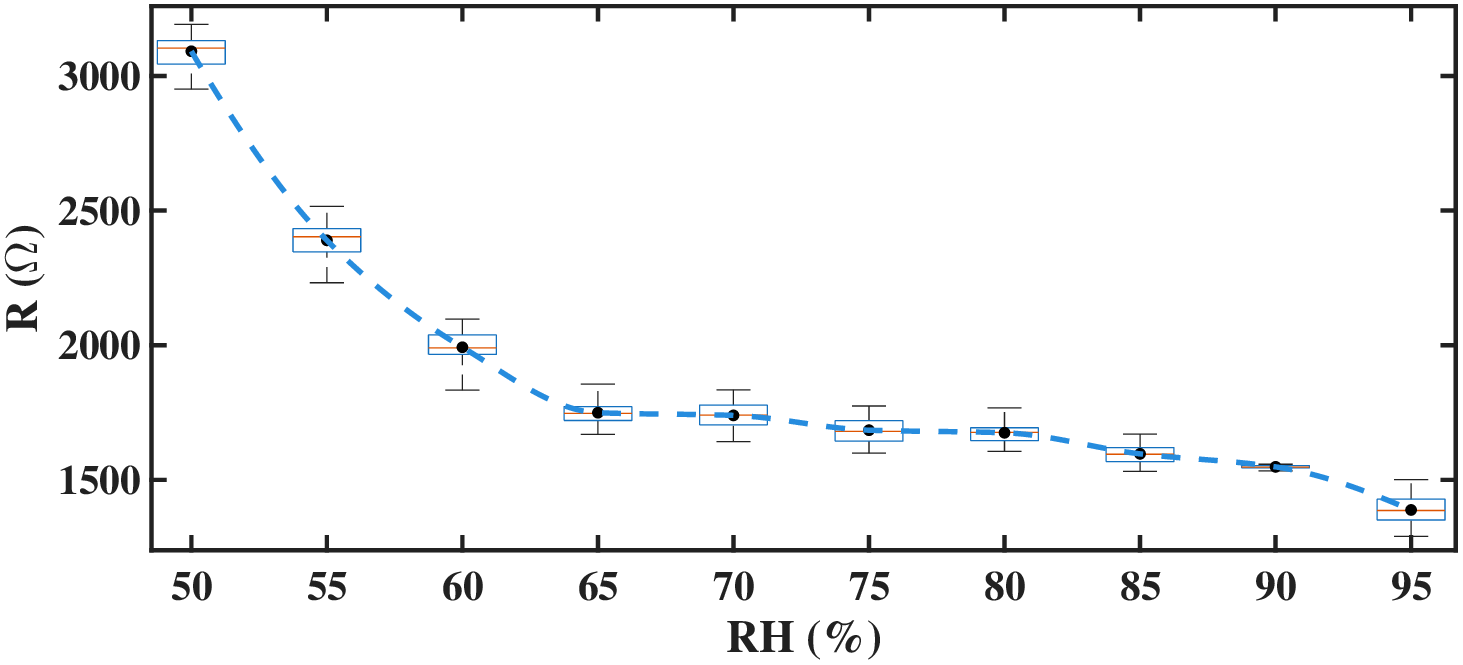}
    \caption{Humidity-dependent resistance of the PEDOT:PSS sensing layer. The measured resistance decreases monotonically across the evaluated RH range, providing the resistive response that MaskTag converts into a resonant frequency shift. Frequency-resolved electrochemical impedance spectroscopy (EIS) measurements are provided in Appendix~\ref{ap:material_eis}.}
    \Description{Resistance versus relative humidity, with a box plot at each humidity setpoint and a dashed line connecting central measurements. Resistance falls steeply at lower humidity and more gradually through the middle of the plotted range, remaining lower at the highest humidity than at the lowest.}
\label{fig:resistance_rh}
\end{figure}

PEDOT:PSS is a processable mixed ionic--electronic conductor whose hydrophilic, PSS-rich phase translates water uptake into a distinct change in conductivity. This combination is useful inside a mask, where the sensing layer encounters repeated humid pulses within a tightly constrained RF geometry. As RH increases, water uptake along the hydrophilic PSS-rich phase forms hydrated ionic and protonic pathways, screens Coulomb interactions, and reorganizes the PEDOT:PSS microphase~\citep{Sedghamiz2023ChemMater, Paulsen2021ARMR, Zhanshayeva2019ACSomega}. The PEDOT backbone provides electronic conduction~\citep{Kim2008JACS_PEDOT}. Together, these effects reduce the film's effective resistance as humidity rises, producing the monotonic response in Fig.~\ref{fig:resistance_rh} that drives the RF transduction.

\subsubsection{LaT-PEDOT for Breath-Scale Humidity Dynamics}
\label{sec:Sensitivity}

\begin{figure}[tbp]
    \centering
    \includegraphics[width=0.5\linewidth]{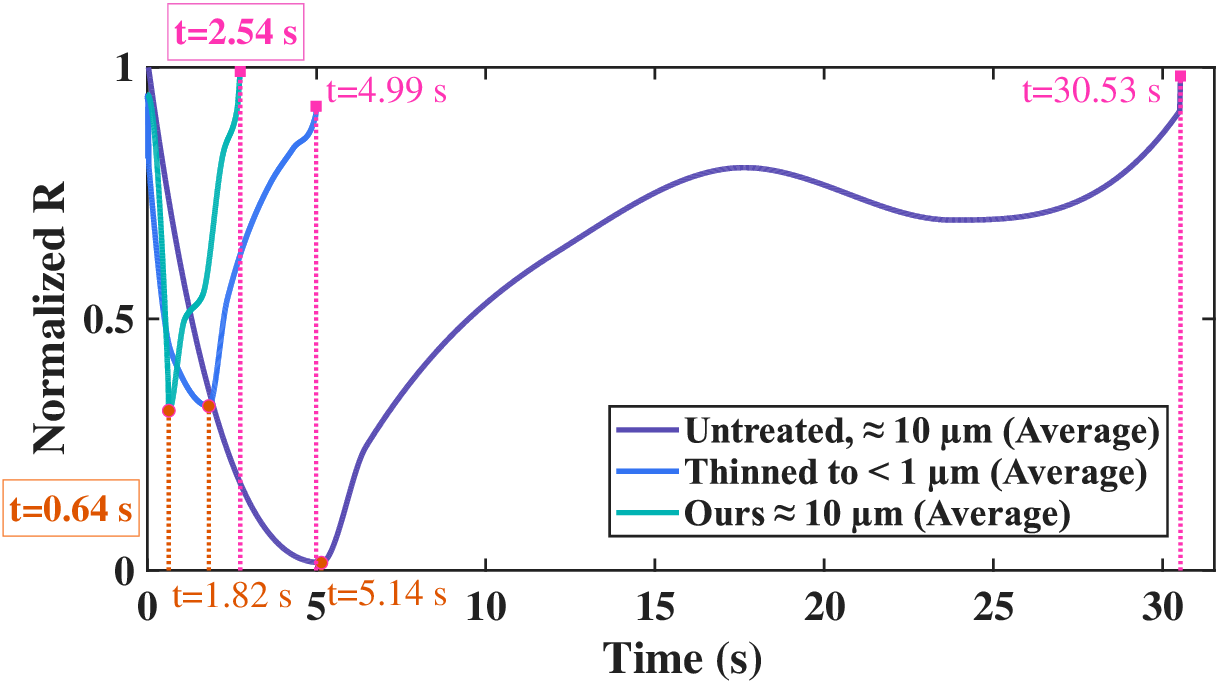}
    \caption{Humidity step responses of PEDOT:PSS films. Solid lines report the mean of 10 trials. The untreated \(\sim\)\SI{10}{\micro\meter} film exhibits multi-second response and tens-of-seconds recovery. Sub-\SI{1}{\micro\meter} thinning shortens both transitions but makes thickness control fragile. LaT-PEDOT reaches a \SI{0.64}{\second} response and an approximately \SI{1.9}{\second} recovery time at a practical thickness, preventing moisture accumulation across consecutive breaths.}
    \Description{Normalized resistance over time for untreated, thinned, and LaT-PEDOT films. All three traces first fall and then recover. The LaT-PEDOT trace completes both transitions earliest; the thinned film is intermediate, while the untreated film has a much longer recovery tail. Vertical dotted guides mark the response and recovery times.}
\label{fig:PPH_response}
\end{figure}

Breath-level tracking requires fast sorption--desorption dynamics without baseline drift or moisture accumulation across consecutive respiratory cycles. At practical thickness, a continuous PEDOT:PSS film responds too slowly for respiratory tracking. The untreated \(\sim\)\SI{10}{\micro\meter} film in Fig.~\ref{fig:PPH_response} exhibits a \SI{5.14}{\second} response and a recovery interval on the order of tens of seconds at high RH. Thinning the film below 1 \(\mu\mathrm{m}\) accelerates vapor transport, but full recovery still requires \(\sim\)4.99 s from pulse onset---spanning nearly an entire natural breathing cycle and exceeding the duration of a single exhalation plateau. Thinning also transfers the fabrication burden to sub-\SI{1}{\micro\meter} thickness control while leaving high-humidity stability and electrical separation from the slot unresolved.

LaT-PEDOT addresses these constraints through Lock and Thread. Thread patterns the sensing layer into microfilaments near the slot-edge field, shortening the vapor-access path while maintaining controlled clearance from both metal rims. Lock introduces sparse PEGDGE-based molecular bridges that stabilize the hygroscopic network against water-induced softening while preserving humidity uptake. Together, the shorter transport paths and reduced water retention promote inter-breath recovery (Appendix~\ref{app:lat_transport}).

At an approximately \SI{10}{\micro\meter} practical thickness, LaT-PEDOT reaches its resistance extremum at \SI{0.64}{\second} and the recovery point at \SI{2.54}{\second}, giving an additional \(\sim\)\SI{1.9}{\second} of recovery after humidity is restored. The continuous resistance traces in Fig.~\ref{fig:PPH_response} show both stages. MaskTag estimates respiratory humidity from exhalation plateaus and longer-term humidity trends, requiring rapid inter-breath recovery to prevent baseline drift. The patterned layer in Fig.~\ref{fig:lat_pedot_integration} retains a monotonic \(R_s(\mathrm{RH})\) response at this shorter timescale.

\subsection{Converting Resistance into Resonance Displacement}

\subsubsection{Why Link-Scaled Amplitude and Phase Readout Fails} \label{sec:AM}

An amplitude- or phase-based readout appears attractive because the hygrosensitive layer already changes tag impedance. During ordinary mask wear, however, reader--tag range, head orientation, polarization mismatch, near-face loading, and multipath perturb the same observables at the scale of the humidity effect.

To test this route, we built a conventional RFID-style control using a commercial tag and shunted part of its resistance with a PEDOT-based element. The original resonance was centered near \SI{865}{\mega\hertz}, and loading shifted it to approximately \SI{885}{\mega\hertz}. Fig.~\ref{fig:RFID_Dis_S11_840MHz_960MHz} shows that humidity remains distinguishable under fixed geometry, but an \SI{8}{\centi\meter} reader--tag range change produces a \(\lvert S_{11}\rvert\) variation and apparent spectral change comparable to approximately \SI{10}{\percent} RH. This control highlights the vulnerability of amplitude- and phase-based readouts to link dynamics, motivating a geometry-defined resonant frequency shift as our primary sensing metric.

\subsubsection{Non-Contact C--R--C Transduction and Co-Design Rule}\label{sec:Frequency}\label{sec:crc_model}

Frequency readout still requires a new transduction geometry. Placing a resistive load directly across or on a resonator increases conductive loss, lowers \(Q\), and broadens the spectral feature. While prior passive humidity tags also rely on hygroscopic material loading, their readers typically track impedance, amplitude, phase, activation power, or an unreferenced resonant frequency~\citep{Abbasi2015Humidity, Manzari2012HumiditySensingRFID, Virtanen2011InkjetHumidityRFID, Borgese2017ChiplessHumidityRFID, Bianco2021Sensorized, Shen2024TagSense}---all of which remain confounded by the dynamic link and body-loading variations demonstrated above.

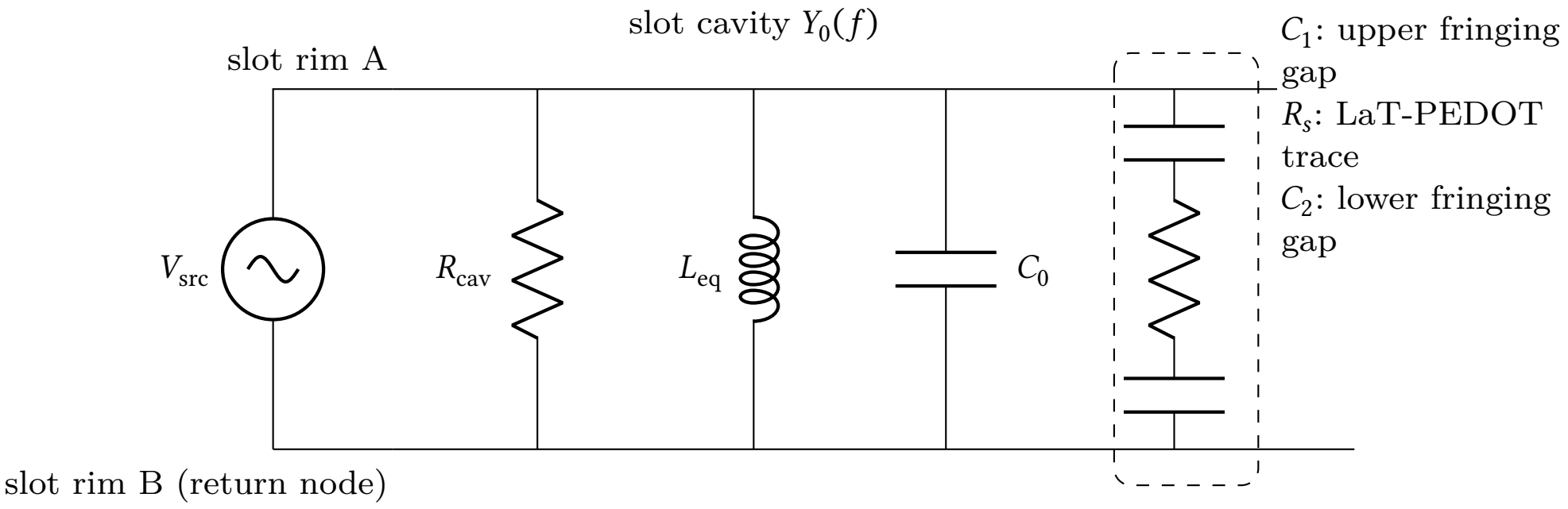
\begin{figure}[tbp]
\centering
\begin{circuitikz}[scale=1.0, transform shape,
  every node/.style={font=\footnotesize},
  every label/.style={font=\footnotesize, fill=white, inner sep=1pt}]
  \draw (0,3) -- (8.0,3);
  \draw (0,0) -- (8.0,0);
  \node[anchor=south east, yshift=1.2mm, fill=white, inner sep=1pt] at (0,3)
        {slot rim A};
  \node[anchor=north east, yshift=-1.2mm, fill=white, inner sep=1pt] at (0,0)
        {slot rim B (return node)};

  \draw (-1,0) to[sV, l^=$V_{\mathrm{src}}$] (-1,3) -- (0,3);
  \draw (0,0) -- (-1,0);

  \node[anchor=south, fill=white, inner sep=1pt] at (3.0,3.35)
        {slot cavity $Y_0(f)$};

  \draw (1.2,3) to[R, l_=$R_{\mathrm{cav}}$, label distance=1.6mm] (1.2,0);
  \draw (3.0,3) to[L, l_=$L_{\mathrm{eq}}$, label distance=1.6mm] (3.0,0);
  \draw (4.6,3) to[C, l^=$C_0$, label distance=1.6mm] (4.6,0);

  \draw (6.5,3) to[C] (6.5,2.1)
        to[R] (6.5,0.9)
        to[C] (6.5,0);

  \draw[dashed,rounded corners] (6.0,3.3) rectangle (7.2,-0.3);
  \node[anchor=west, align=left, text width=2.5cm,
        fill=white, inner sep=1pt] at (7.35,2.6)
    {$C_1$: upper fringing gap\\
     $R_s$: LaT-PEDOT trace\\
     $C_2$: lower fringing gap};
\end{circuitikz}
\caption{Non-contact C--R--C transduction model.
The LaT-PEDOT trace is capacitively coupled to the two slot rims through separate fringing gaps. The cavity resistance \(R_{\mathrm{cav}}\) accounts for radiation and dielectric losses. The humidity-dependent polymer resistance and the two gap capacitances form a coupled C--R--C branch. Changes in \(R_s(\mathrm{RH})\) modify the branch conductance and susceptance, moving the sensing resonance while the capacitive gaps preserve electrical separation from the slot rims.}
\Description{Circuit diagram with an alternating-current source connected across two rails representing the slot rims. Parallel cavity branches contain a resistor, an inductor, and a capacitor. A fourth parallel branch, enclosed by a dashed outline, contains an upper gap capacitor, the humidity-dependent LaT-PEDOT resistance, and a lower gap capacitor in series.}
\label{fig:tag_equiv_crc}
\end{figure}

We couple the humidity-dependent resistance into a controlled reactive branch. A conductive cross-slot bridge has strong field participation but risks excessive loading or shorting. A remote resistive load preserves the resonance but produces insufficient displacement. A continuous coating on the metal primarily increases conductor loss and swelling-induced baseline drift. The selected layout places the LaT-PEDOT trace near the slot-edge field while maintaining clearance from both metal rims. The two slot--polymer gaps form \(C_1\) and \(C_2\), and the patterned trace provides \(R_s(\mathrm{RH})\), yielding the C--R--C branch in Fig.~\ref{fig:tag_equiv_crc}.

Let \(C_s=C_1C_2/(C_1+C_2)\) denote the series-equivalent fringing coupling and let \(\omega=2\pi f\). With \(Y_0(f)\) denoting the unloaded slot-cavity admittance, the branch susceptance is
\begin{equation}
B_{\mathrm{CRC}}(\omega,R_s)
=
\frac{\omega C_s}
{1+\left(\omega C_s R_s\right)^2}.
\label{eq:crc_susceptance}
\end{equation}
The sensing resonance occurs at the zero crossing of \(\operatorname{Im}\{Y_0(f)\}+B_{\mathrm{CRC}}(\omega,R_s)\). Humidity-driven changes in \(R_s\) therefore move the zero crossing and produce the local signed sensing-resonance displacement \(\delta f_s\). The capacitive gaps preserve electrical separation from the slot rims while allowing the resistive sensing layer to perturb a reactive loading term.

In the evaluated layout, increasing RH lowers \(R_s\) and shifts \(f_s\) downward, as verified by Fig.~\ref{fig:humidity_bias}. The sealed reference for this tag lies above \(f_s\), so the local shift increases the reference--sensing spacing. Sec.~\ref{sec:Frequency-Offset} defines the tag-specific spacing convention for both possible peak orderings.

LaT-PEDOT patterning controls the effective \(R_s(\mathrm{RH})\) range, while slot width and trace clearance control \(C_s\). The first-order relation derived in Appendix~\ref{app:crc_derivation} maps \(\Delta R_s\) to \(\delta f_s\) and identifies \(\omega R_s C_s=1/\sqrt{3}\) as a useful initial co-design point for local sensitivity. Trace placement must also preserve resonance visibility and clearance from both slot rims, as discussed in the same derivation.

\subsection{Valve-Scale Carrier and Local Validation}\label{sec:Spectrum}

\begin{figure}[tbp]
    \centering
    \begin{minipage}[t]{0.49\linewidth}
        \centering
        \includegraphics[width=0.8\linewidth]{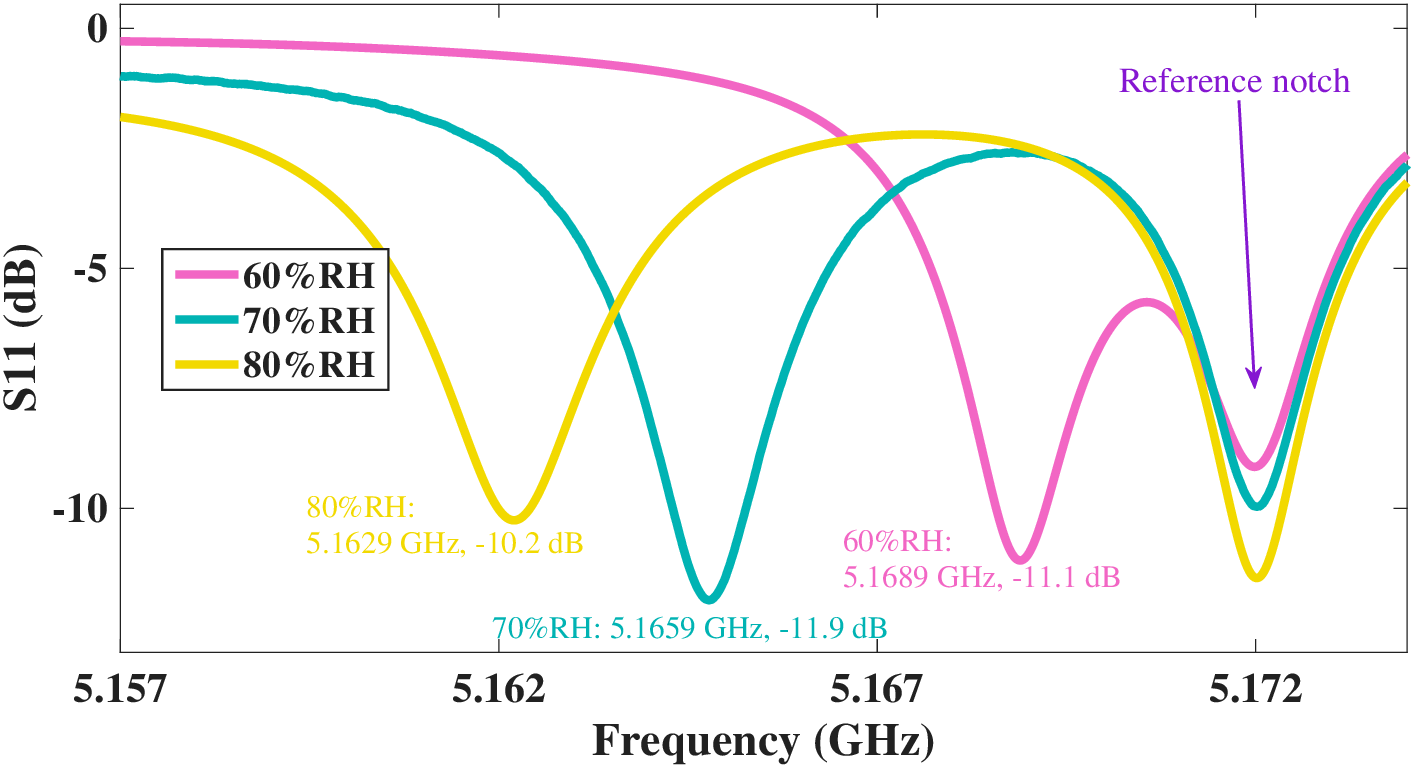}
        \caption{Full-wave validation of localized sensing displacement. Effective material parameters corresponding to the labeled 60\%, 70\%, and 80\% RH conditions are applied only to the exposed sensing region. Increasing RH shifts the sensing notch toward lower frequency, while the sealed reference notch remains nearly stationary. In the simulated layout shown here, the sealed reference lies on the high-frequency side of the sensing resonance, so the downward shift of \(f_s\) increases the reference--sensing spectral spacing.}
        \Description{Three simulated reflection spectra at increasing humidity. The sensing notch moves progressively to lower frequency, while a second notch near the high-frequency edge remains at nearly the same frequency. The horizontal separation between the sensing and reference notches therefore increases.}
\label{fig:HFSS_bias}
    \end{minipage}
    \hfill
    \begin{minipage}[t]{0.49\linewidth}
        \centering
        \includegraphics[width=.8\linewidth]{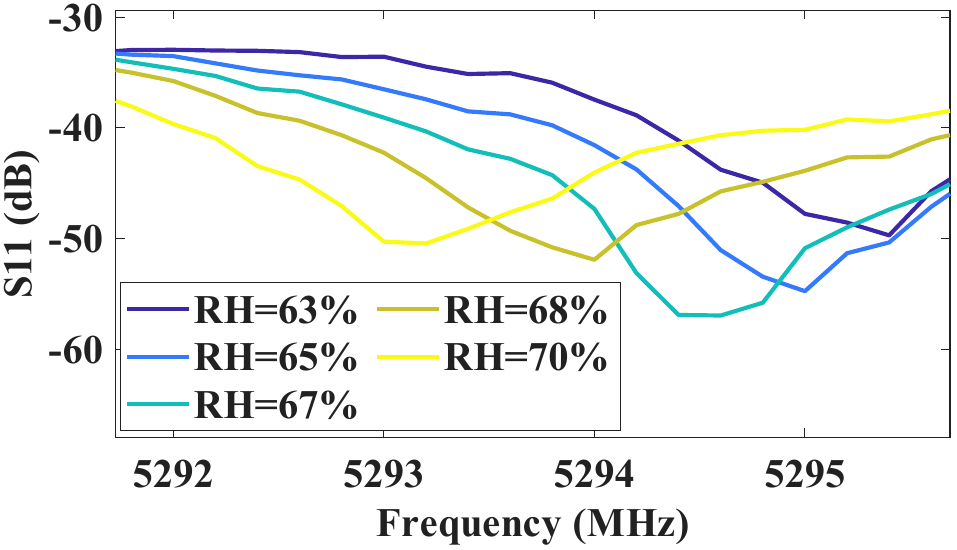}
        \caption{Fabricated-tag validation of OFDM-scale sensing-notch displacement. Under mask-mounted vector network analyzer (VNA) measurement, increasing RH from 63\% to 70\% produces a monotonic downward shift of the sensing notch, \(\delta f_s<0\). This panel zooms the sensing resonance; the sealed reference lies on the high-frequency side (\(f_r>f_s\)) and is tracked in the full readout window.}
        \Description{Measured reflection magnitude near the sensing notch, with five curves for increasing relative humidity. The notch shifts left toward lower frequency as humidity increases. Notch depths also differ across the traces; the reference resonance is outside this zoomed frequency range.}
\label{fig:humidity_bias}
    \end{minipage}
\end{figure}

To fit the valve footprint while remaining stable near the face, MaskTag implements the non-contact branch on a ground-backed PMRS carrier rather than a conventional dipole- or loop-style RFID carrier. The carrier produces a displacement resolvable by the \SI{5}{\giga\hertz} OFDM reader. Its ground plane reduces direct near-field coupling to facial tissue, while the slot concentrates the electric field along the rim. Fig.~\ref{fig:tag_current} shows this field localization, which allows a small non-bridging LaT-PEDOT trace to perturb the sensing resonance without a large coated area or a conductive bridge.

The same carrier provides two separable resonant features. The exposed LaT-PEDOT branch forms the sensing resonance \(f_s\), and the sealed branch forms the reference resonance \(f_r\). Before use, we measure each fabricated tag's spectrum to locate the sensing and reference resonances and record their ordering in the reader.

Using the electrical characterization and microwave model inputs in Appendix~\ref{ap:material_eis}, the full-wave simulation in Fig.~\ref{fig:HFSS_bias} varies the material parameters only in the exposed sensing region. Increasing loading shifts the sensing notch toward lower frequency, while the sealed reference notch remains nearly stationary. This result confirms that the humidity-induced frequency shift originates strictly from the intended LaT-PEDOT--slot coupling region.

In the mask-mounted VNA measurement in Fig.~\ref{fig:humidity_bias}, increasing RH from \SI{63}{\percent} to \SI{70}{\percent} produces a monotonic downward displacement of the sensing notch on the order of \SI{1}{\mega\hertz}. The VNA notch and the peak tracked in the later reflection spectrum correspond to the same resonant feature. Their detailed shapes differ because of vector superposition along the reader--tag propagation path.

\subsection{Self-Referenced Spectral-Spacing Readout on Dynamic On-Face Links} \label{sec:Frequency-Offset}
The absolute location of a single sensing resonance conflates the humidity-induced shift with pose-dependent detuning, near-body loading, polarization mismatch, multipath ripple, and packet-level fitting bias. A separate reference tag would consume additional valve area, introduce a distinct propagation path, and complicate mutual coupling. MaskTag instead co-locates an exposed sensing resonance and a sealed reference resonance on the same carrier. The reader extracts both peaks from the same packet and backscattered spectrum, so they experience highly correlated link distortions while only the sensing resonance follows respiratory humidity.

For tag \(i\), we define the reference--sensing spacing as
\begin{equation}
\Delta f_i(t)=s_i\left(f_{r,i}(t)-f_{s,i}(t)\right),\quad
s_i=\mathrm{sign}\left(f_{r,i}^{(0)}-f_{s,i}^{(0)}\right),
\label{eq:delta_f_definition}
\end{equation}
where \(f_{r,i}^{(0)}\) and \(f_{s,i}^{(0)}\) are the reference and sensing center frequencies measured during initial spectral registration of tag \(i\). The orientation sign \(s_i\) is fixed during registration and remains unchanged during evaluation. When the peak ordering does not cross, \(\Delta f_i(t)\) is equivalent to \(|f_{r,i}(t)-f_{s,i}(t)|\). We use \(\delta f_{s,i}(t)\) for the signed displacement of the sensing resonance itself and \(\Delta f_i(t)\) for the nonnegative reference--sensing spacing. When the tag identity is unambiguous, we omit \(i\) and write \(f_r(t)\), \(f_s(t)\), and \(\Delta f(t)\).

Across tag layouts, the sealed reference may lie on either side of the sensing resonance. Higher RH lowers \(f_s\), while the sealed \(f_r\) remains nearly stationary. Consequently, \(\Delta f\) increases when \(f_r>f_s\) and decreases when \(f_r<f_s\). The fixed tag-specific spacing-to-RH mapping preserves this direction. Same-carrier, same-packet extraction suppresses highly correlated link perturbations to first order, while respiration-synchronous variation and residual fitting errors remain in the accepted spacing trace.
\section{Maintaining Readability and Wearer Attribution during Wear} \label{sec:Tag}

\begin{figure}[tbp]
    \centering
    \includegraphics[width=0.6\linewidth]{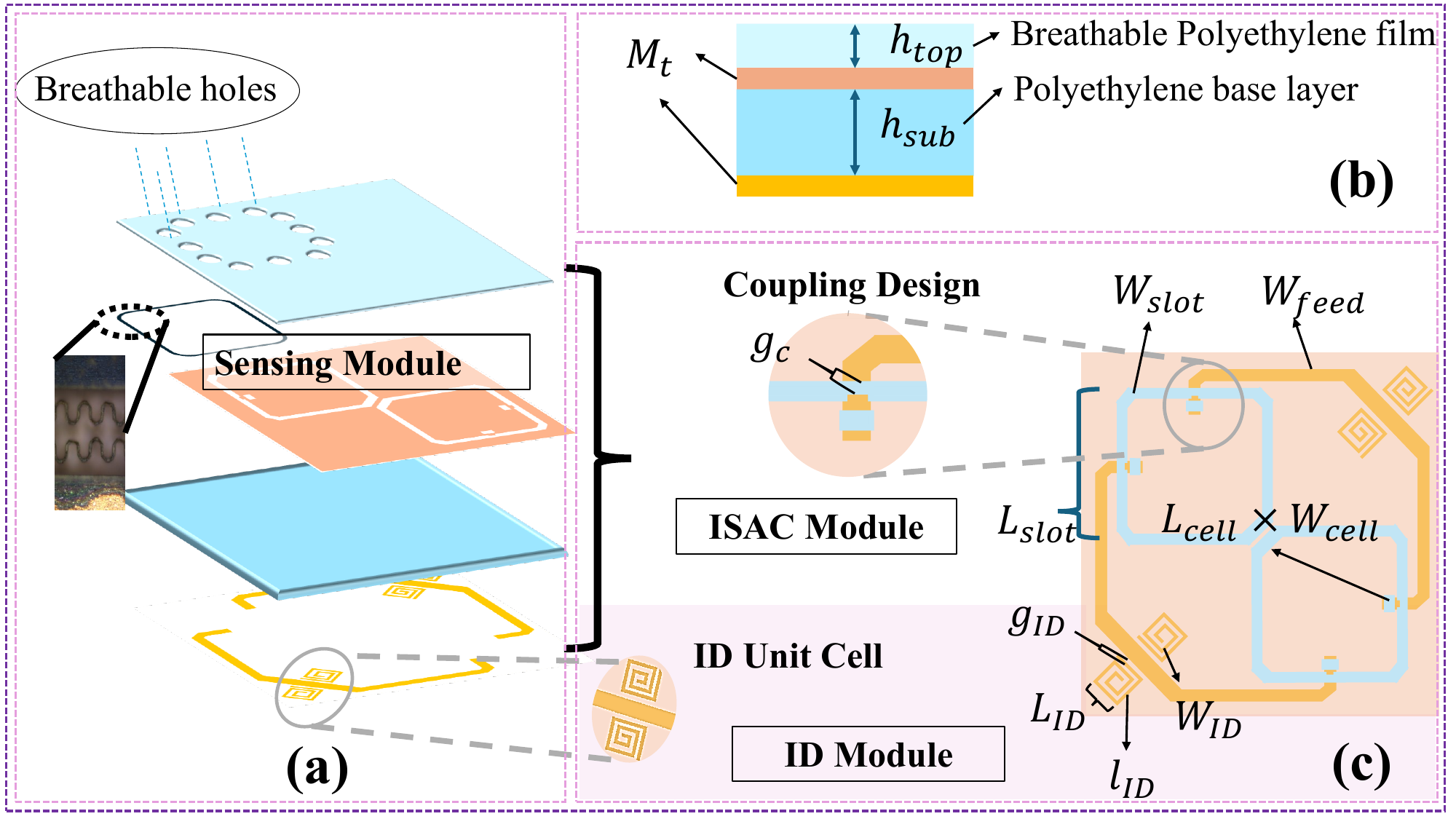}
    \caption{Exploded view of MaskTag. The diagram labels the exposed LaT-PEDOT-loaded sensing unit as the Sensing Module, the shared dual-resonance PMRS carrier as the integrated sensing and communication (ISAC) Module, and the mirrored-microspiral identity layer as the ID Module. Each mirrored pair forms an ID Unit Cell. Coupling Design denotes the local external-coupling window. }
    \Description{Three-part construction diagram. Panel a separates the breathable cover, sensing pattern, substrate, and identity-bearing conductor into layers, with a small microfilament photograph. Panel b shows the upper and lower layer thicknesses in cross-section. Panel c gives a plan view of the ring-slot layout, a magnified coupling gap, and paired spiral identity cells with dimension labels.}
\label{fig:exploded_view}
\end{figure}

The self-referenced spacing remains available only when both resonances can be recovered and assigned to the correct wearer. The wide-angle PMRS aperture preserves their visibility during head motion, while in-aperture identity features retain wearer attribution under spectral superposition. Both functions share the valve-scale carrier shown in Fig.~\ref{fig:exploded_view}.

\subsection{Wide-Angle Monostatic PMRS Readout}\label{sec:SourceAgnostic}\label{sec:PMRS}

Reliable differential readout requires both resonances to remain resolvable at the reader. Natural yaw and pitch change incidence, polarization, near-body loading, and monostatic return, allowing a compact fixed-pattern tag to enter a deep angular fade. The ground-backed PMRS ring slot addresses this loss of visibility at the aperture level: it distributes slot-edge currents around the valve-scale footprint, reducing the likelihood that a single orientation null obscures the entire dual-resonance signature.

Measurements show a flatter reader-facing return and fewer deep fades than the matched non-PMRS control over the evaluated head-motion conditions, without arrays, active phase control, or beam training. This comparison isolates the aperture geometry using the matched-control protocol in Sec.~\ref{sec:ExpSetup}, rather than the commercial RFID-style control of Sec.~\ref{sec:AM}; the equivalent distributed-aperture model is given in Appendix~\ref{ap:Derivation_PMRS_Retrodirection}. PMRS preserves the reference, sensing, and ID features needed by the downstream reader for humidity estimation.

\subsection{Concurrent Wearers without Band Slicing}\label{sec:MultiTag}

A shared reader must associate each resolved resonance pair with the correct wearer. Assigning a separate subband to every tag would consume the spectral space needed by the reference peak, sensing peak, and humidity-driven sensing excursion. We instead place weakly loaded identity features in the existing aperture and identify each tag from their frequency geometry relative to its reference--sensing pair.

\begin{figure}[tbp]
        \centering
        \includegraphics[width=0.5\linewidth]{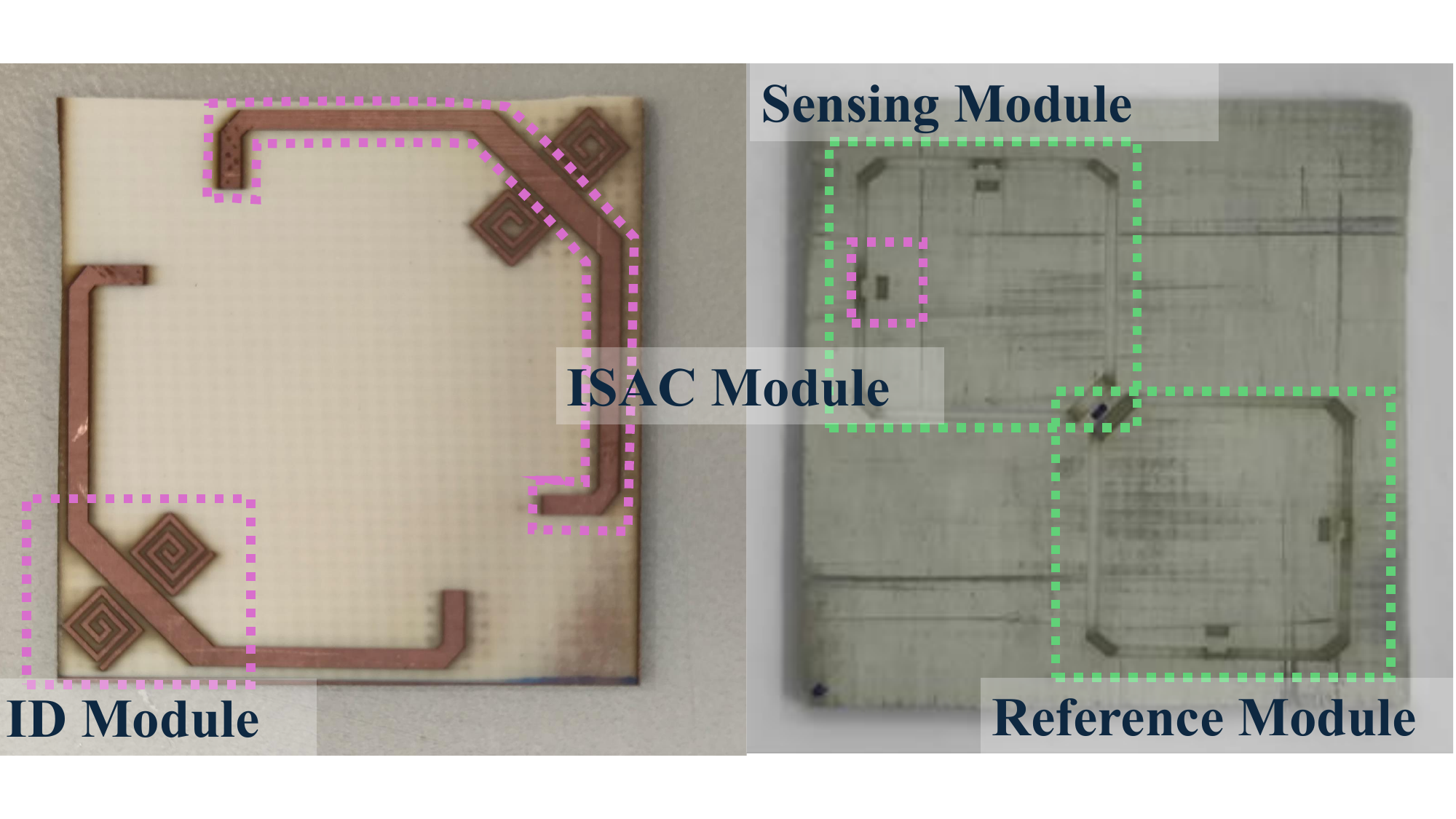}
        \caption{MaskTag prototype and functional regions. The Sensing and Reference Modules are the exposed and sealed resonance branches, respectively. The shared PMRS carrier supports sensing and wireless readout, while the ID Module provides the in-aperture MirrorSplit-ID features.}
        \Description{Two close-up photographs of the fabricated tag. The left view highlights the ring-shaped metal carrier and small spiral identity patterns near opposite corners. The right view outlines separate sensing and reference regions. Colored dashed boxes connect the physical features to their module names.}
\label{fig:Prototype}
\end{figure}

Mirrored microspirals placed symmetrically along the feedline realize the identity features shown in Fig.~\ref{fig:Prototype}. The alternating feed current couples each mirrored pair and excites two related narrowband modes. Spiral length and effective capacitance primarily set the pair center, while mutual coupling controls the internal split. This two-line structure is more distinguishable under superposition, threshold drift, and small frequency jitter than an isolated occupied subcarrier. Each pair acts as a weak shunt perturbation along the feedline. We keep its code lines outside the reference and sensing trajectories and bound its loading near both resonances (Appendix~\ref{ap:In-Aperture}), so the identity features remain visible without obscuring humidity readout.

Placing the paired lines near designated OFDM subcarriers improves their extraction, but absolute occupancy remains fragile under grid leakage, spectral superposition, and shared frequency-axis drift. For mirrored pair \(k\), MaskTag therefore uses the relative coordinates
\[
\begin{aligned}
f_{\mathrm{ID},k}(t)
&=
\frac{f_{+,k}(t)+f_{-,k}(t)}{2},\\
o_{\mathrm{ID},k}(t)
&=
f_{\mathrm{ID},k}(t)-f_s(t),\\
d_{\pm,k}(t)
&=
\left|f_{+,k}(t)-f_{-,k}(t)\right|.
\end{aligned}
\]
The paired lines \(f_{+,k}(t)\) and \(f_{-,k}(t)\), the sensing anchor \(f_s(t)\), and the reference peak used to compute \(\Delta f(t)\) are extracted from the same instantaneous spectrum. The center offset \(o_{\mathrm{ID},k}(t)\) is matched within an allowable region conditioned on the concurrently measured \(\Delta f(t)\), because the sensing resonance intentionally moves with humidity. The split spacing \(d_{\pm,k}(t)\) is dominated by the mirrored geometry and supplies a complementary coordinate. Same-spectrum differences suppress shared spectral-axis offsets and slow common drift.

\begin{figure}[tbp]
    \centering
     \includegraphics[width=0.65\linewidth]{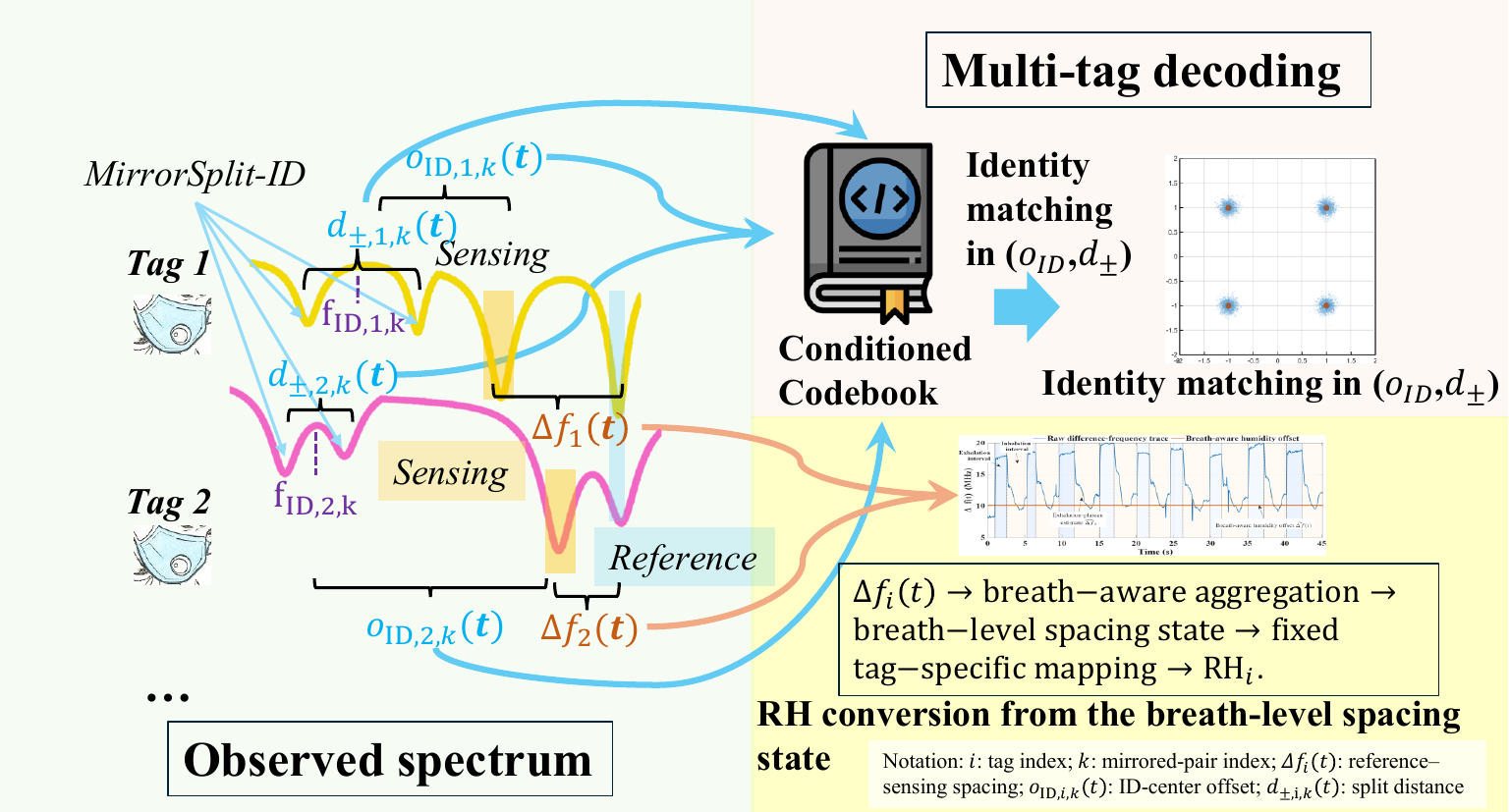}
    \caption{Self-referenced frequency geometry for concurrent identity encoding and decoding.
Each tag is represented by relative frequency distances anchored to the reference--sensing peak pair. Geometric matching of these relative distances improves separability under multi-tag superposition and dynamic links.}
    \Description{Two example tag spectra contain paired identity notches plus sensing and reference notches. Brackets mark relative frequency offsets and separations. Blue arrows route identity geometry to a conditioned codebook and a matching plot; orange arrows route reference-to-sensing spacing to breath aggregation and a fixed tag-specific humidity mapping.}
\label{fig:Encoding}
\end{figure}

The codebook stores each tag's post-fabrication conditioned constellation and matches the joint point set contributed by its mirrored pairs (Fig.~\ref{fig:Encoding}). Its matching regions accommodate subcarrier leakage, fitting residuals, dynamic-link jitter, and humidity-driven motion of the sensing anchor, using the margins defined in Appendix~\ref{ap:conditioned-codebook}. Each prototype provides three mirrored-pair sites, yielding up to six narrowband code-line observations. Tags with overlapping conditioned regions are not assigned to the same deployment codebook. The current system supports the ten evaluated identities within the range--angle geometries tested in Sec.~\ref{sec:ConcurrentWearers}.

\subsubsection{Hierarchical Multi-Tag Attribution under Superposition} \label{sec:masktag_id_method}

The reader observes the superposition of all active tags and must recover a wearer-specific spacing trace from that mixture. After branch-specific complex background cancellation, a curvature-enhanced log-magnitude chain detects narrowband reference, sensing, and MirrorSplit-ID candidates, while a phase-and-group-delay chain supplies an independent stability cue. Candidate peaks are processed independently within each polarization branch. Sub-bin fitting converts the surviving peaks into continuous-frequency hypotheses and returns sharpness and fitting-residual scores.

The reader first forms candidate reference--sensing pairs, then searches around each pair for mirrored ID lines whose center offsets and internal separations match the humidity-conditioned codebook. Codebook-constrained orthogonal matching pursuit (OMP) selects a compact active-tag support from normalized feature scores, and a nonnegative least-squares (NNLS) refit on that support yields nonnegative activation weights. Structural, geometric, confidence, and temporal consistency checks reject ambiguous frames. A short-term tracking-hold state maintains an established identity association during brief signal dropouts without outputting new spacing estimates.

The accepted support and current peak hypotheses then instantiate branch-specific complex-template banks. Each receive branch jointly estimates the link coefficients of its accepted tags. For a target tag, the reader selects the branch with the stronger normalized tag response, subtracts only the fitted contributions of the other accepted tags, and refits the target reference and sensing peaks within the search windows established from each tag's initial spectrum. A valid target-preserving refit yields a refined \(\Delta f_i(t)\) estimate while preserving the humidity-dependent frequency shift. These per-wearer observations feed the breath-aware estimator below; Appendix~\ref{ap:ReaderAttribution} formalizes the attribution and reconstruction steps.

\subsection{Breath-Aware Aggregation of the Reference--Sensing Spacing Trace} \label{sec:Breathing}

Instantaneous packet-level spacing estimates $\Delta f(t)$ naturally oscillate between inhalation and exhalation and contain occasional fitting spikes or motion-induced gaps. Rather than applying a blind low-pass filter---which would mix inhaled ambient air with exhaled breath---the reader aggregates $\Delta f(t)$ synchronously with the wearer's respiratory cycle (Fig.~\ref{fig:Breath}). Specifically, after suppressing isolated outliers and applying respiration-band smoothing, the pipeline tracks the Hilbert phase of the spacing trace to segment individual breaths and identify the exhalation phase (corresponding to the higher-humidity excursion under each tag's peak-ordering convention).

Within each exhalation window, where warm exhaled air briefly equilibrates inside the valve microclimate, the estimator locates a quasi-stationary plateau region characterized by jointly low first and second time derivatives. When an exhalation window yields a contiguous plateau of sufficient duration and sample density, its median spacing forms the breath-level observation $\hat{\Delta f}_k$, which updates the longitudinal spacing state $\tilde{\Delta f}_k$ via a quality-weighted filter. Cycles disrupted by speech, coughing, or brief tracking holds fail this plateau check and leave the initialized state $\tilde{\Delta f}_k$ unchanged until the next clean breath (detailed formulations are provided in Appendix~\ref{ap:Breath-aware}).

\subsection{Realizing the Self-Referenced Dual-Resonance Carrier at Valve Scale}
\label{sec:Fabrication}

Micrometer-scale deviations in the LaT-PEDOT trace, slot gap, coupling window, or metal thickness can change the gap capacitance, branch resistance, loaded \(Q\), resonance spacing, and observable return. A usable prototype must therefore keep LaT-PEDOT vapor-accessible and electrically isolated from both slot rims, preserve resolvable sensing, reference, and identity features across humidity excursion and fabrication tolerance, and maintain enough reader-facing return for peak localization.

\subsubsection{Realizing the Non-Contact Sensing Branch}
\label{sec:lat_pedot_integration}

We pattern the Lock-and-Thread layer into a continuous serpentine trace along the slot edges, with controlled clearance from both metal rims (Sec.~\ref{sec:Sensitivity}). All fabricated tags share a single standardized LaT-PEDOT formulation and a fixed nominal trace geometry.

The fabrication sequence in Fig.~\ref{fig:lat_pedot_integration} combines polymer stabilization with patterning to form the non-contact load. We check the resulting trace for continuity and clearance using the process described in Appendix~\ref{ap:fabrication_design_details}; the C--R--C sensitivity and placement constraints follow Appendix~\ref{app:crc_derivation}.

\subsubsection{Preserving Spectral Separation and Reader-Facing Link Margin}
\label{sec:geometry_rules}
\label{sec:outward_biased_stackup}

Material loading and conductor build-up must preserve the complete spectral geometry. The ring slot first places the sensing and reference resonances within the \SI{5}{\giga\hertz} OFDM readout band. The sensing branch and MirrorSplit-ID features are then introduced as controlled perturbations. Their dimensions and guard regions accommodate humidity excursion, peak-fitting uncertainty, and fabrication tolerance (Appendices~\ref{ap:Parameters} and~\ref{ap:guard-band}).

The edge-following serpentine trace maintains strong slot-edge field coupling while preserving a distinct, resolvable resonance. A small coupling window increases the observable return without retargeting the slot perimeter, while excessive coupling broadens the resonances and weakens frequency localization. We also slightly reduce the wearer-facing electrical thickness to bias the simulated return toward the external reader while preserving sensing exposure and the dual-resonance geometry within the valve footprint (Fig.~\ref{fig:outward_biased_stackup}; Appendix~\ref{ap:Derivation_PMRS_Retrodirection}).

\subsubsection{Integrated Prototype and Mask-Valve Deployment}
\label{sec:prototype_workflow}

Final assembly converts the planar device into a mask-mountable respiratory interface while preserving the same spectral conditions. The sensing side faces the respiratory microenvironment, and the feed and PMRS side faces the external monostatic reader. The reference branch shares the substrate, mounting position, pose perturbations, and reader link with the sensing branch, while its sealed region remains isolated from exhaled humidity. The exposed sensing branch remains vapor-accessible through the breathable top film, which also limits direct user contact and helps maintain the physical spacing of the non-contact load. Adapting the tag to another valve requires retaining vapor access to the sensing region, sealing the reference region, and preserving the non-contact coupling gaps. Changes to the resonator geometry require corresponding frequency registration and RH calibration.

\begin{figure}[tbp]
    \centering
    \includegraphics[width=0.55\linewidth]{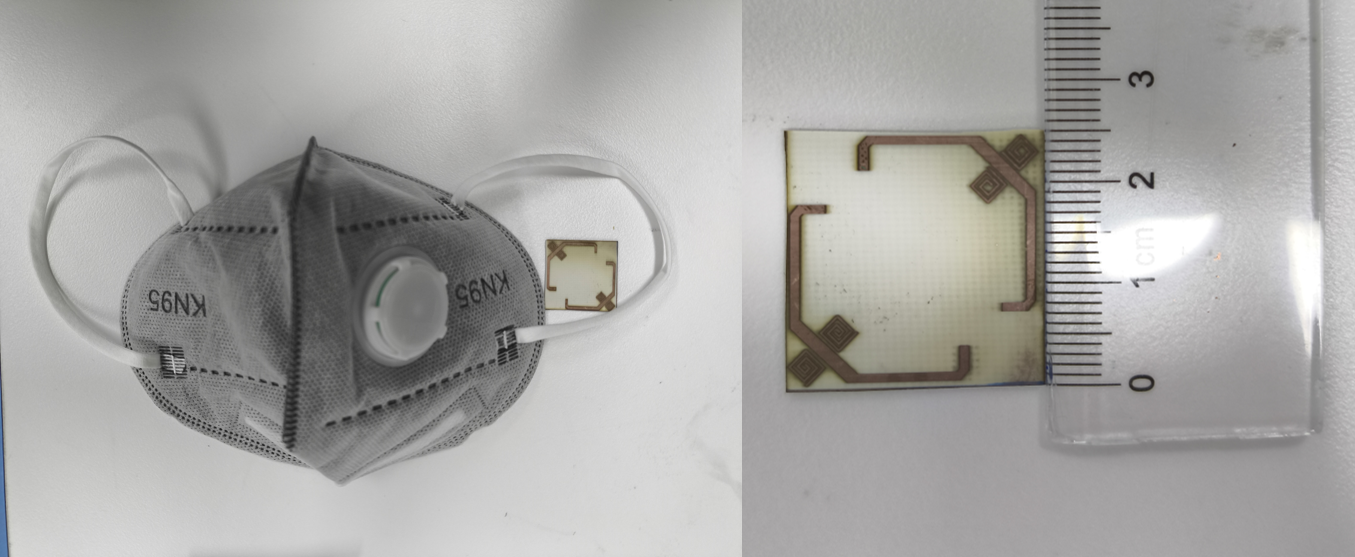}
    \caption{MaskTag form factor.
    Left: the fabricated tag beside a valved mask. Right: the tag next to a centimeter ruler, showing its sub-25~mm valve-scale footprint. The mask-mounted sensing arrangement is shown in Fig.~\ref{fig:human_env_detail}.}
    \Description{Two photographs show the form factor. A valved respirator is placed beside the square tag in the left image. In the right image, the tag is aligned with a centimeter ruler, showing its approximately valve-sized footprint and patterned metal surface.}
\label{fig:ruler_tag}
\end{figure}

The prototypes use a polyethylene (PE) carrier, a titanium (Ti) adhesion layer, and copper (Cu) metallization. They fit within the sub-\SI{25}{\milli\meter} valve-scale footprint shown in Fig.~\ref{fig:ruler_tag}. Installation requires no pump, tubing, battery, on-mask electronics, protruding antenna, or external alignment fixture. The seed--pattern--plate process and sensing-layer integration (Fig.~\ref{fig:prototype_workflow}, Appendix~\ref{ap:fabrication_design_details}) produce the complete stack, which is screened for trace continuity, spectral separation, and identity readability before use (Appendix~\ref{ap:prototype_quality_gates}).

\section{Evaluation}\label{sec:Evaluation}

We mount MaskTag on the mask valve and evaluate its passive respiratory-humidity readout under controlled conditions and during dynamic wear.

\subsection{Experimental Setup, Metrics, and Readout Modes}\label{sec:ExpSetup}

\begin{figure}[tbp]
    \centering
       \begin{minipage}[t]{0.42\linewidth}
        \centering
        \includegraphics[width=\linewidth]{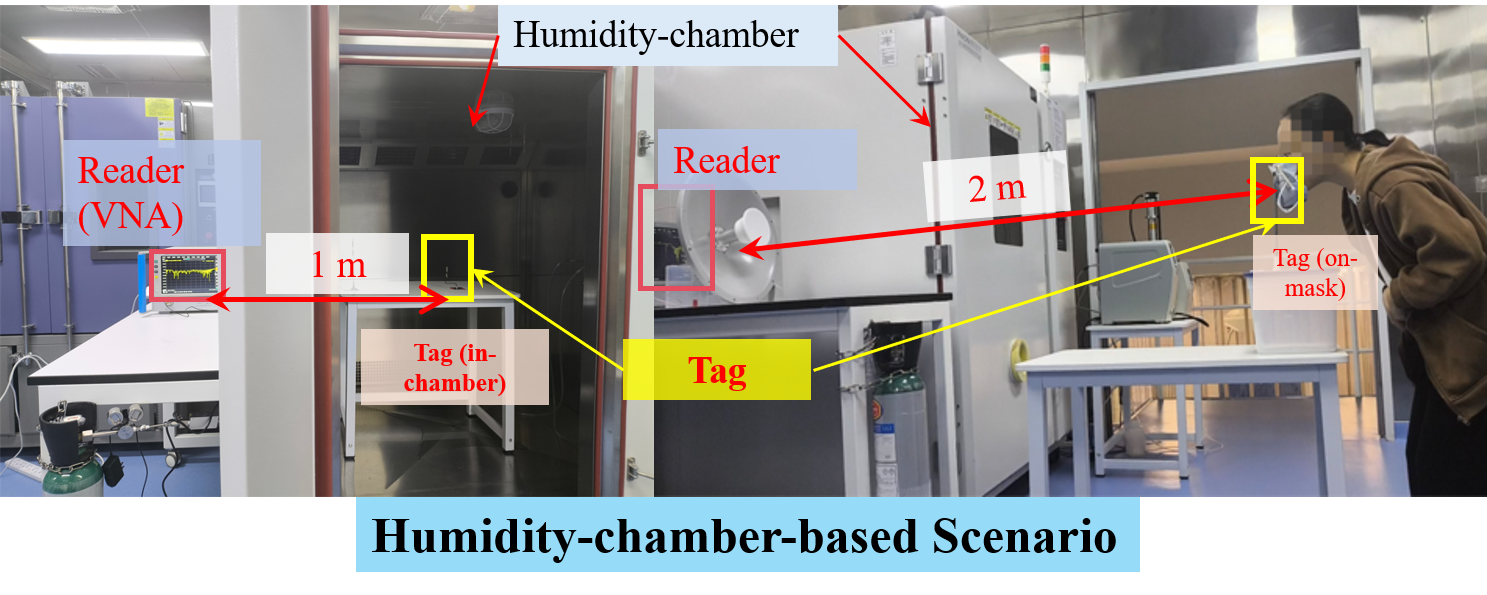}
        \captionof{figure}{Controlled-humidity setups. Left: VNA-based. Right: 5 GHz OFDM SDR-based.}
        \Description{Side-by-side photographs of humidity-chamber experiments. The left photograph labels a VNA reader and a tag inside the chamber, connected by a one-meter distance arrow. The right photograph labels a reader and a mask-mounted tag on a participant near the chamber, with a two-meter arrow. Colored outlines identify the tag locations.}
\label{fig:env_chamber}
    \end{minipage}
    \hfill
    \begin{minipage}[t]{0.56\linewidth}
        \centering
        \includegraphics[width=\linewidth]{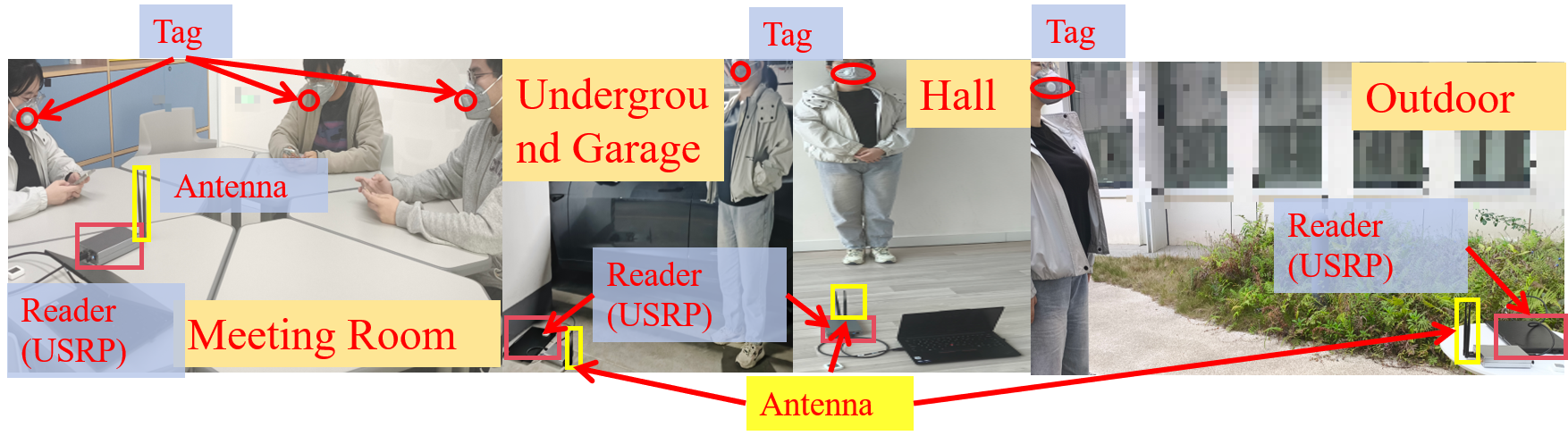}
        \captionof{figure}{Multi-tag evaluation environments across four representative scenes (meeting room, garage, hallway, and outdoor).}
        \Description{Four annotated photographs show experiments in a meeting room, an underground garage, a hallway, and outdoors. Red arrows and circles identify tags worn on masks; boxes identify the USRP reader, and yellow outlines mark the antenna in each setting. The meeting-room scene includes several wearers around a table.}
\label{fig:env_scenario}
    \end{minipage}
\end{figure}

\begin{figure}[tbp]
\centering
\begin{minipage}[b]{0.69\textwidth}
  \centering
    \begin{minipage}[b]{0.49\linewidth}
      \centering
      \includegraphics[width=\linewidth]{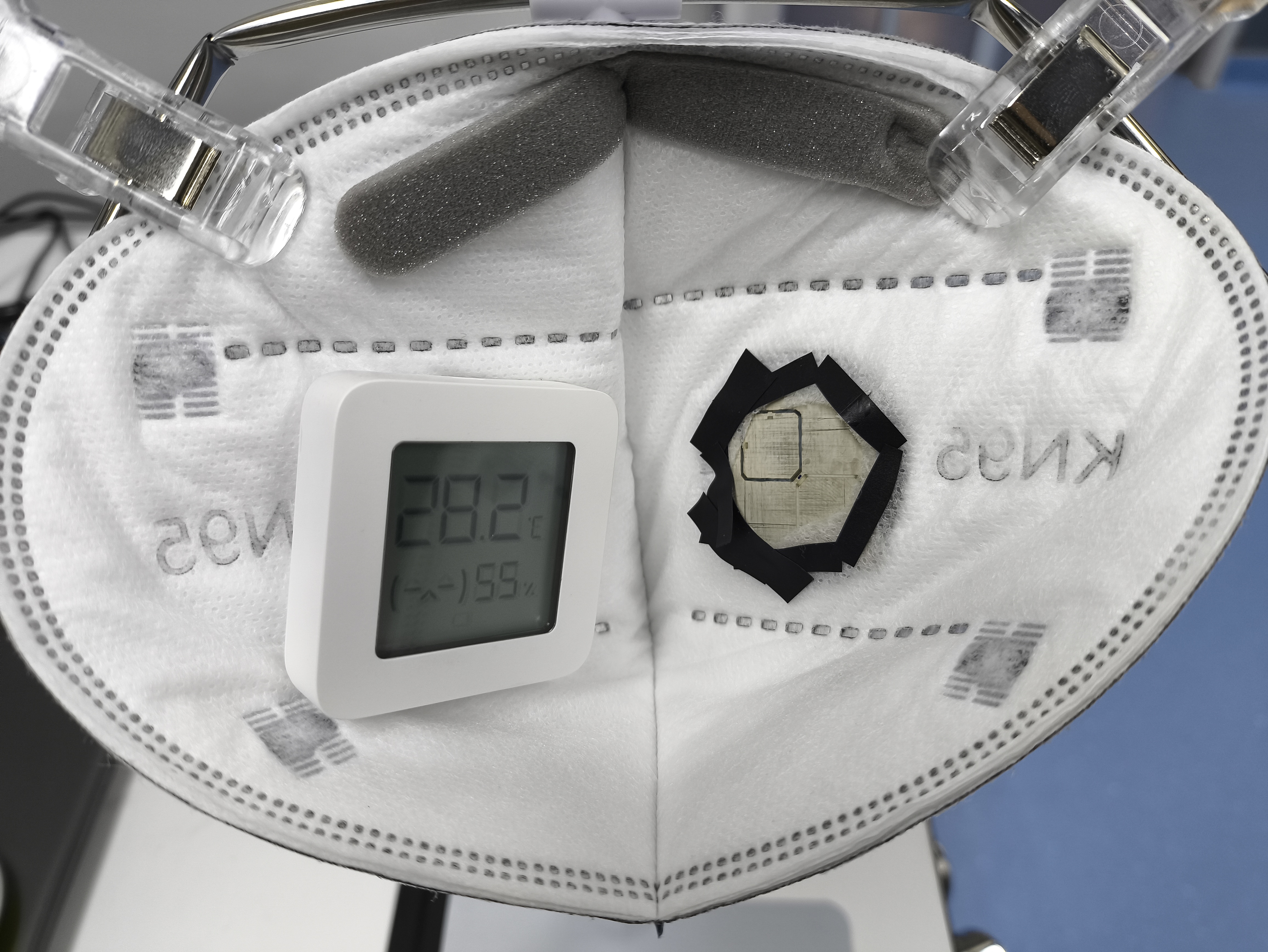}
    \end{minipage}\hfill
    \begin{minipage}[b]{0.49\linewidth}
      \centering
      \includegraphics[width=\linewidth]{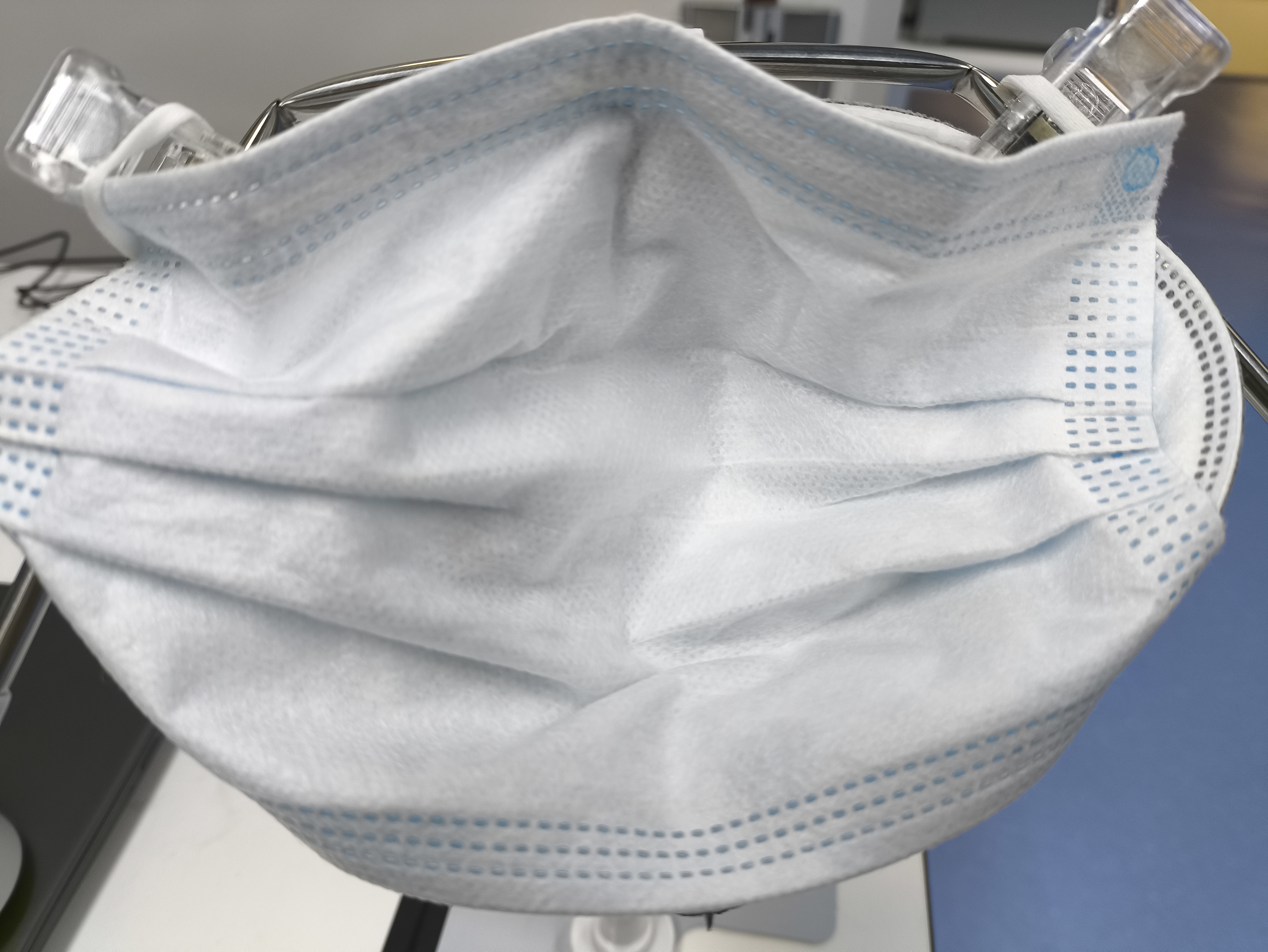}
    \end{minipage}
    \captionof{figure}{Mask-mounted experimental setup with synchronized in-mask reference humidity sensing.}
    \Description{Two close-up photographs show the inside of the experimental mask before and after an inner layer is placed over the instruments. The uncovered view shows a small digital temperature-and-humidity reference next to a tag secured with tape. The second view shows the covering layer over the same interior region.}
\label{fig:human_env_detail}
\end{minipage}%
\hfill
\begin{minipage}[b]{0.29\textwidth}
  \centering
    \includegraphics[width=\linewidth]{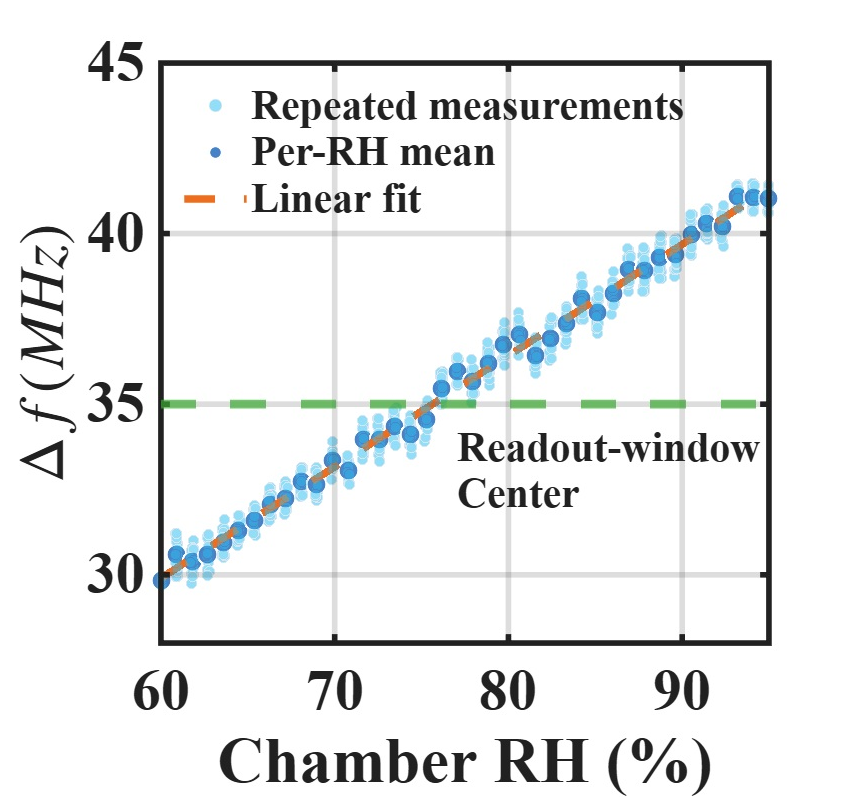}
    \captionof{figure}{Controlled-RH characterization of \(\Delta f\).}
    \Description{Reference-to-sensing frequency spacing plotted against chamber relative humidity. Light points show repeated measurements and darker points show the mean at each setpoint. Both follow an upward, nearly straight trend tracked by a dashed linear fit. A horizontal dashed line marks the readout-window center.}
\label{fig:chamber_humidity}
\end{minipage}
\end{figure}

\paragraph{Human-subjects review.}
The study was approved by the ethics committee of The Hong Kong University of Science and Technology (Guangzhou) (approval no. HKUST(GZ)-RSP-2024-0023). The approved protocol covered the MaskTag prototype, the material stack, the valve-mounted setup, the compact in-mask hygrometer, the 5 GHz OFDM SDR reader, and participant procedures. All participants provided written informed consent before participation, could withdraw at any time, and received no clinical, diagnostic, or hydration-related feedback. Data were pseudonymized before analysis.

\paragraph{Readout modes.}
We use two complementary readout modes. Vector network analyzer (VNA) mode provides high-resolution characterization under controlled conditions, and 5 GHz OFDM SDR mode provides meter-scale readout during deployment-oriented experiments using the hardware and waveform configuration in Appendix~\ref{ap:ReaderAttribution}. For SDR tracking, an initial frequency sweep identifies the tag features; subsequent packets probe a fixed band using those spectral templates.

\paragraph{Pre-Trial Readability Verification.}
Before each session, a brief RF readability check verified that the reference, sensing, and ID lines were detectable under the selected reader geometry. This uncalibrated check used the existing tag parameters and thresholds to establish spectral visibility before recording.

\paragraph{Conversion model.}
Spectral registration identifies the sensing resonance, reference resonance, peak ordering, and ID code lines from the fabricated tag response. RH estimates use the fixed tag-specific spacing-to-RH mapping based on the observable defined in Sec.~\ref{sec:Frequency-Offset} and established through the controlled-RH characterization in Sec.~\ref{sec:ChamberCalib} before participant testing. The same mapping is used across the on-mask, concurrent-wearer, motion-conditioned, and walking-motion tests unless a section states otherwise. The temporal-processing settings and plateau-validity rule in Appendix~\ref{ap:Breath-aware} are likewise shared across wearer and motion conditions.

\paragraph{Reference RH and synchronization.}
As shown in Fig.~\ref{fig:env_chamber}, controlled-RH characterization uses a sealed chamber with temperature and humidity control, with the chamber RH reading serving as the controlled reference condition. For on-mask transfer, long-duration tracking, motion-conditioned, and concurrent-wearer experiments, each valve-mounted MaskTag is paired with a compact in-mask hygrometer that provides a synchronized local RH reference (Fig.~\ref{fig:human_env_detail}). When a room-level RH condition is imposed, it defines the ambient operating condition. The hygrometer is placed at a mirror-symmetric in-mask location, with a comparable height and mouth-to-sensor distance to the valve-mounted MaskTag. Before participant trials, the compact reference was checked against a calibrated fast RH reference over the operating range, as reported in Fig.~\ref{fig:USRP}(a). We timestamp-aligned the MaskTag and hygrometer streams, excluded intervals with missing hygrometer logs, and computed on-mask errors against this local in-mask reference.

\paragraph{Geometry and environments.} For concurrent-wearer stress tests, we use four representative scenes with distinct multipath conditions (meeting room, underground garage, hallway, and outdoor), shown in Fig.~\ref{fig:env_scenario}. We denote the reader--tag range by $d$ and the incidence angle by $\theta$, defined as the angle between the reader boresight and the tag normal. Unless otherwise specified, controlled bench measurements use co-polarized alignment and \(\theta=0^\circ\). SDR-mode on-mask and motion experiments use the polarization-diverse reader configuration described above.

\paragraph{Controls and RH agreement.}
For PMRS angular readability, we report normalized monostatic return versus turning angle against a matched non-PMRS control tag. The control uses the same mask mounting position, reader geometry, operating band, comparable valve-scale footprint, and wearer and motion protocol, but removes the PMRS ring-slot aperture path that distributes the monostatic return. We use a commercial RFID-style tag separately in Sec.~\ref{sec:AM} to illustrate the ambiguity of amplitude- and phase-based readout under distance-varying mask-valve links.

The \(\pm2\%\) RH fraction reports close-reference agreement. For broader trend tracking, we use 3--5 RH percentage points as an engineering comparison band motivated by the 2.68--5\% RH hysteresis reported for prior breath-monitoring humidity sensors~\citep{Li2021SPEEKBreath, Chen2024SodiumMXene}.

\paragraph{Trajectory-level tracking metrics.}
For the additional concurrent-wearer and motion-conditioned tracking experiments, we distinguish reader acceptance, identity attribution, and RH agreement. The evaluation unit is one reader frame for one wearer whose tag is in the deployment codebook, referred to below as a wearer--frame instance. \emph{Coverage} is the fraction of all evaluated wearer--frame instances that yield a valid target-specific spacing estimate after structural, confidence, temporal, and reconstruction checks; rejected frames and short-term tracking-hold states remain outside coverage. Let \(A\) denote such an accepted instance, \(I\) a correct identity assignment given acceptance, and \(R\) a current initialized RH-trajectory value within \(\pm 2\%\) RH after correct attribution. Before the first valid breath-level update, \(R\) is false; after initialization, a breath-level hold leaves the reader event \(A\) unchanged and retains the previous RH state. The dense-readout analysis aggregates per-frame single-shot attribution outcomes in non-overlapping 30-s reporting windows. Temporal consistency for trajectory tracking is applied separately by the short-window gate. \emph{Identity switches per minute} counts persistent changes from the correct wearer identity to another identity in a recovered track. \emph{Reacquisition latency} measures the time required to recover a valid track after a signal-dropout interval. For multi-wearer humidity tracking, \emph{all-frame joint success} is
\[
P(A,I,R)=P(A)P(I\mid A)P(R\mid A,I).
\]
It is the fraction of all wearer--frame instances for which a valid accepted estimate \(A\), correct identity \(I\), and initialized RH agreement \(R\) all hold.

\subsection{Three-Hour Meter-Scale On-Mask RH Tracking against a Compact In-Mask Reference}
\label{sec:OnMaskControlled}

The on-mask study tests whether the humidity observable established in Sec.~\ref{sec:ChamberCalib} remains usable after MaskTag is mounted on a worn mask and read at meter scale. All participants wore the same N95 respirator model fitted with MaskTag, using a consistent fitting procedure with the nose clip individually adjusted for a snug fit. They breathed naturally throughout the protocol. Measurements were collected in a regular room without electromagnetic shielding. The compact in-mask reference used the placement and synchronization described in Sec.~\ref{sec:ExpSetup}. Formal recording began after a 15-min stabilization period following donning. All on-mask MAE, root-mean-square error (RMSE), correlation, and close-agreement values in this section are computed against the synchronized local reference trace. The 5 GHz OFDM SDR reader used the Sec.~\ref{sec:ExpSetup} configuration and performed non-contact readout at \(d=\SI{2}{\meter}\).

\begin{figure}[tbp]
  \centering

  \begin{subfigure}[t]{0.25\columnwidth}
    \centering
    \includegraphics[width=\linewidth]{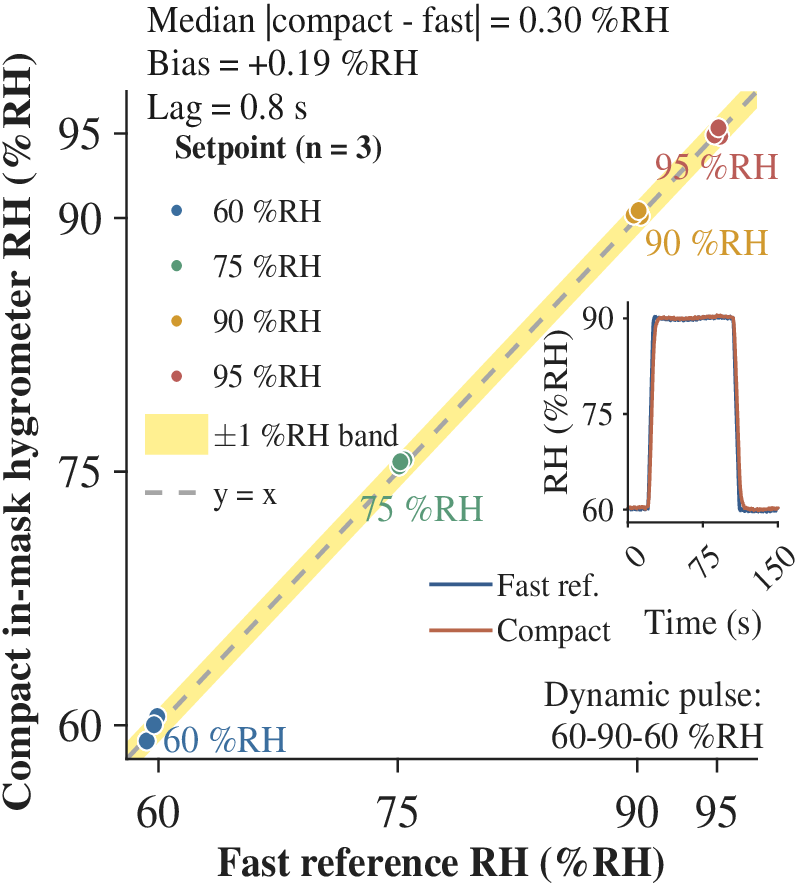}
    \caption{Compact reference check.}
    \label{fig:compact_ref_check}
  \end{subfigure}\hfill
  \begin{subfigure}[t]{0.35\columnwidth}
    \centering
    \includegraphics[width=\linewidth]{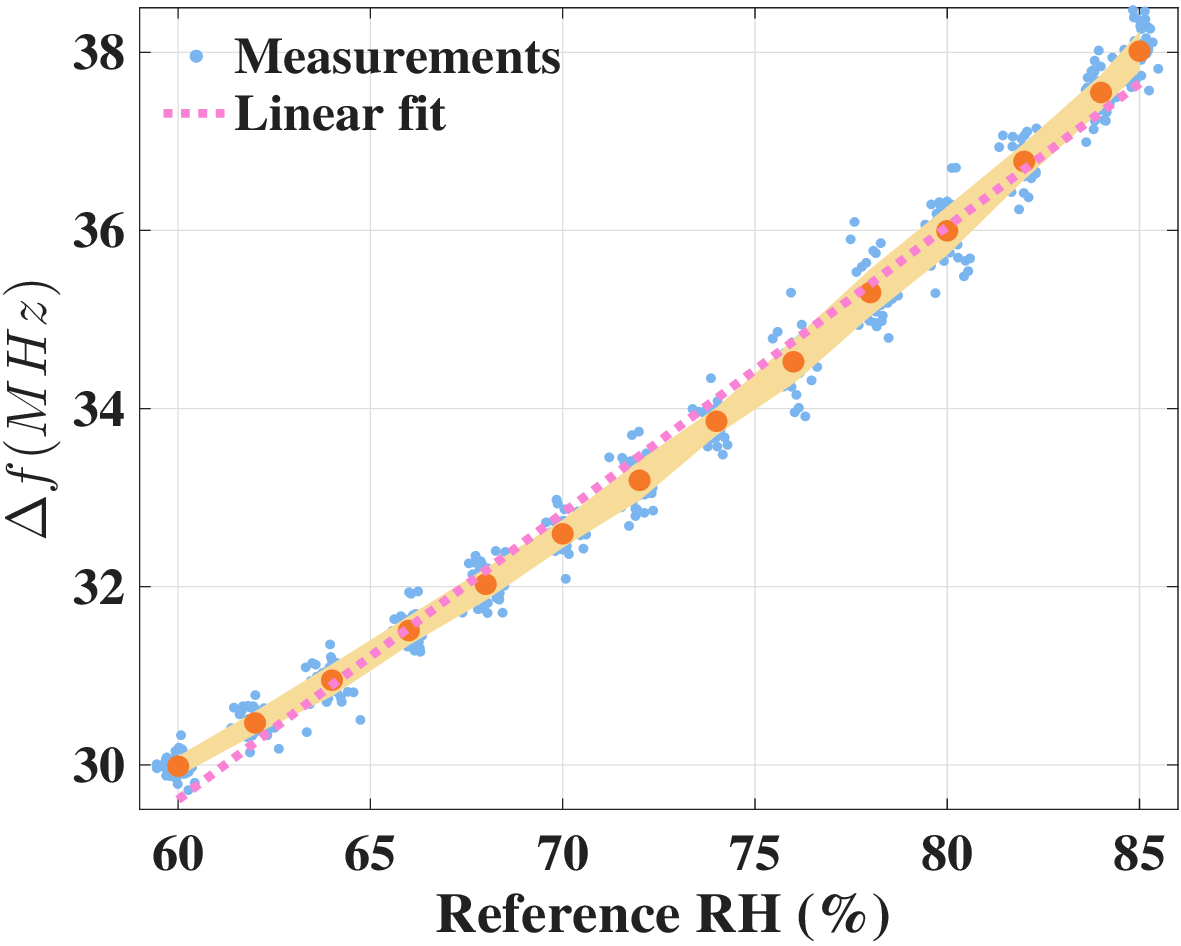}
    \caption{\(\Delta f\) vs. compact in-mask reference RH.}
    \label{RH_F}
  \end{subfigure}\hfill
  \begin{subfigure}[t]{0.39\columnwidth}
    \centering
    \includegraphics[width=\linewidth]{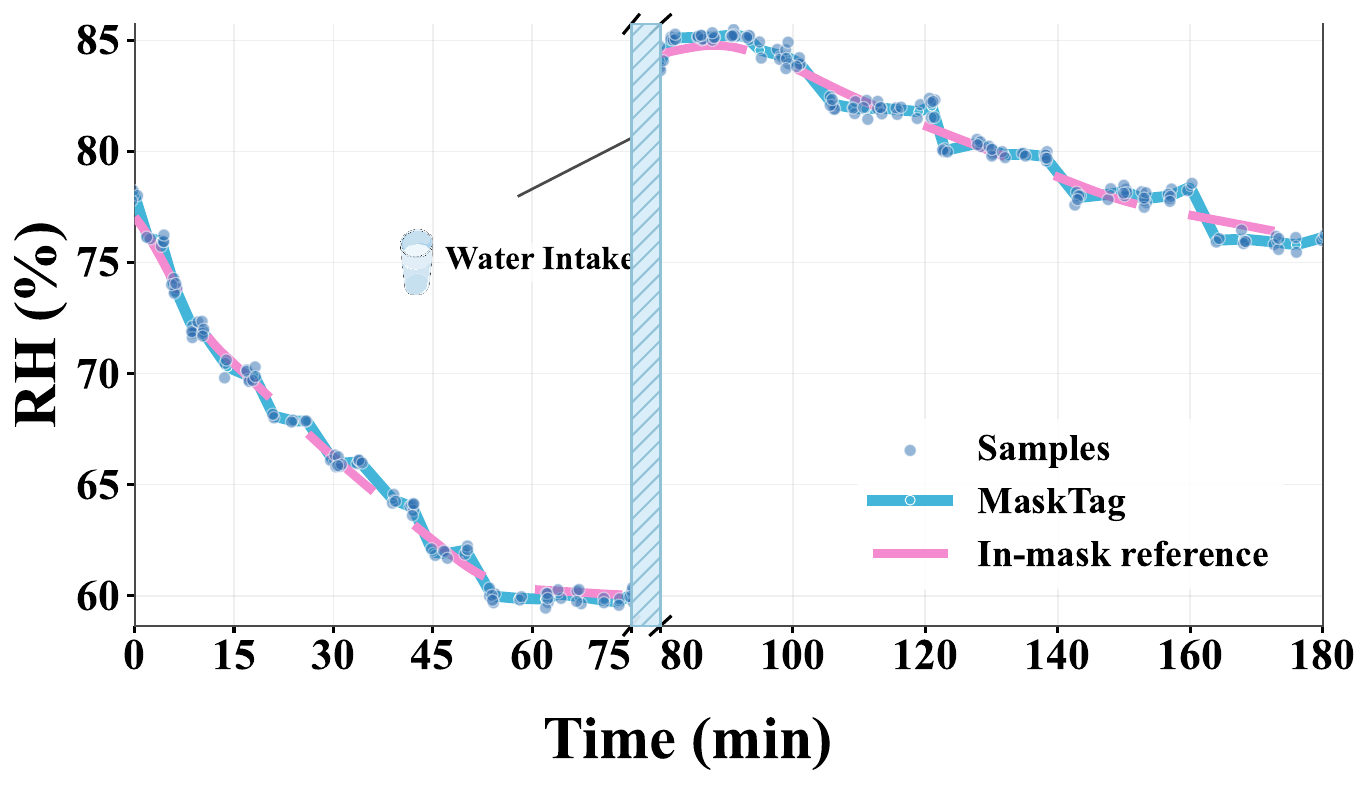}
    \caption{Representative \(\SI{180}{\minute}\) tracking.}
    \label{Human_F}
  \end{subfigure}
 \caption{Meter-scale on-mask RH tracking against a synchronized compact in-mask reference.
(a) Compact in-mask reference checked against a calibrated fast RH reference. The shaded band denotes \(\pm1\%\) RH, and the inset shows a 60--90--60\% RH pulse.
    (b) On-mask setpoint transfer. Reader-extracted \(\Delta f\) remains monotonic with the checked compact reference. The displayed linear fit visualizes this transfer, while RH estimates use the pre-established tag mapping.
    (c) Representative \(\SI{180}{\minute}\) session from the participant whose MAE equals the cohort median. Dots represent synchronized samples, curves show MaskTag and reference trajectories, and the hatched interval marks the planned RF-acquisition pause for water intake.}
  \Description{Three panels show reference checking and on-mask tracking. Left: compact-reference measurements lie close to the identity line, and an inset compares the two references during a humidity pulse. Center: measured resonance spacing rises with reference humidity around a fitted line. Right: MaskTag and in-mask-reference trajectories follow a decline, a marked acquisition pause for water intake, a higher post-pause humidity level, and a subsequent gradual decline over a 180-minute session.}
\label{fig:USRP}
\end{figure}

Before participant trials, we checked the compact in-mask hygrometer against a calibrated fast RH reference (Fig.~\ref{fig:USRP}(a)). Across 60--95\% RH plateaus, it showed a median absolute difference of \(0.30\%\) RH, a bias of \(+0.19\%\) RH, and a \(0.8\)-s lag.

Before evaluating accuracy in converted RH units, we first inspect the raw frequency-spacing trace $\Delta f(t)$ at the breathing timescale. In Fig.~\ref{fig:Breath}, the exhalation plateau lies above or below the inhalation level according to the tag's peak ordering. Occasional packet-level outliers are visible; the cycle-based aggregation in Sec.~\ref{sec:Breathing} extracts a stable estimate from each exhalation plateau.

Sec.~\ref{sec:ChamberCalib} establishes the sensing response under controlled chamber RH. To test its transfer to a worn mask, we collect stable segments spanning multiple in-mask RH levels and compare the reader-extracted \(\Delta f\) with the synchronized compact reference. As shown in Fig.~\ref{fig:USRP}(b), the relationship remains monotonic and near-linear, yielding \(R^2=0.98\). Applying the RH mapping gives 96\% of estimates within \(\pm\SI{2}{\percent}\) RH.

Long-duration on-mask tracking was evaluated over \(\SI{180}{\minute}\) sessions. Participants wore the mask for the full session, and only RF acquisition was paused during the planned water-intake interval shown by the hatched region. Fig.~\ref{fig:USRP}(c) shows P13, whose MAE equals the cohort median. The dots show synchronized samples, the blue curve shows the MaskTag estimate, and the pink curve shows the compact in-mask reference. During the valid recording intervals before and after the planned pause, MaskTag closely tracks the slow humidity evolution over the three-hour wearing session.

Across 15 participants (Appendix~\ref{ap:onmask_subjects}, Table~\ref{tab:onmask_subjects}), the participant-level median MAE was \(\SI{0.67}{\percent}\) RH, with an interquartile range (IQR) of \(\SIrange{0.35}{1.08}{\percent}\). The median RMSE was \(\SI{0.83}{\percent}\) RH (IQR \(\SIrange{0.41}{1.30}{\percent}\)). The median Pearson correlation was \(r=0.994\) (IQR 0.961--0.996), and the median fraction within \(\pm\SI{2}{\percent}\) RH was 97.4\% (IQR 91.8--98.1\%). Residual RF interference and measurement noise can contribute to the spread across participants, alongside small session-to-session differences in mounting. These results show that MaskTag maintains close agreement with the synchronized local reference during the valid intervals of prolonged wearing.

\subsection{Self-Referenced Spectral Spacing Stability under Controlled RH}
\label{sec:ChamberCalib}

Under controlled humidity at \(\SI{25}{\celsius}\), the self-referenced spacing \(\Delta f\) provides a stable and near-linear humidity observable used in the on-mask and motion experiments.

We place MaskTag in the controlled-RH setup at \(d=\SI{1}{\meter}\) and evaluate 40 reference RH setpoints spanning \(\SIrange{60}{95}{\percent}\). At each setpoint, we record 25 repeated spectra, yielding 1,000 spectrum-level RH-setpoint samples in total (40 setpoints \(\times\) 25 spectra per setpoint). From each spectrum, we extract the sealed reference peak \(f_r\) and the exposed sensing peak \(f_s\) using the tag's initially measured spectral profile, and compute \(\Delta f\) using Eq.~\eqref{eq:delta_f_definition}.

As shown in Fig.~\ref{fig:chamber_humidity}, \(\Delta f\) increases monotonically with RH and is well approximated by a linear fit, with \(R^2=0.98\). Light-blue points show the 1,000 spectrum-level RH-setpoint samples, while the 40 dark-blue points represent the mean \(\Delta f\) over 25 repeated spectra acquired at each setpoint. The fitted line visualizes the tag's spacing-to-RH mapping. The horizontal dashed line marks the nominal \(\Delta f\) center used to keep humidity-driven excursions within the OFDM readout window.

\begin{figure}[htb]
    \centering
    \begin{minipage}[b]{0.34\linewidth}
        \centering
        \includegraphics[width=0.75\linewidth]{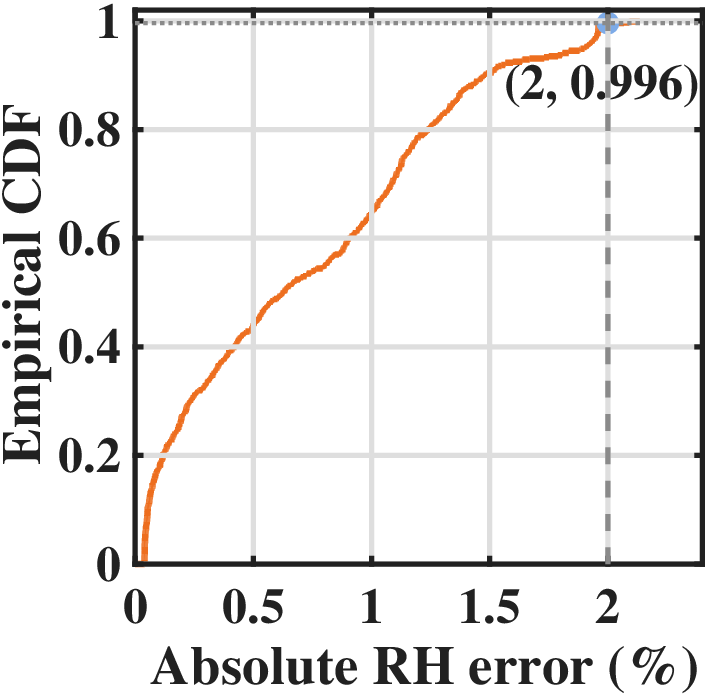}
        \caption{Cumulative distribution function of controlled-RH repeatability error. Using the RH mapping, 99.6\% of the RH-setpoint samples fall within \(\pm\SI{2}{\percent}\) RH against the chamber reference.}
        \Description{Empirical cumulative distribution of absolute humidity error. The orange curve rises from near zero error toward a cumulative probability of one. Dashed horizontal and vertical guides highlight the marked point at two percentage points of relative humidity error and a cumulative probability of 0.996.}
\label{fig:CDF}
    \end{minipage}%
    \hfill
    \begin{minipage}[b]{0.63\linewidth}
        \centering
        \includegraphics[width=\linewidth]{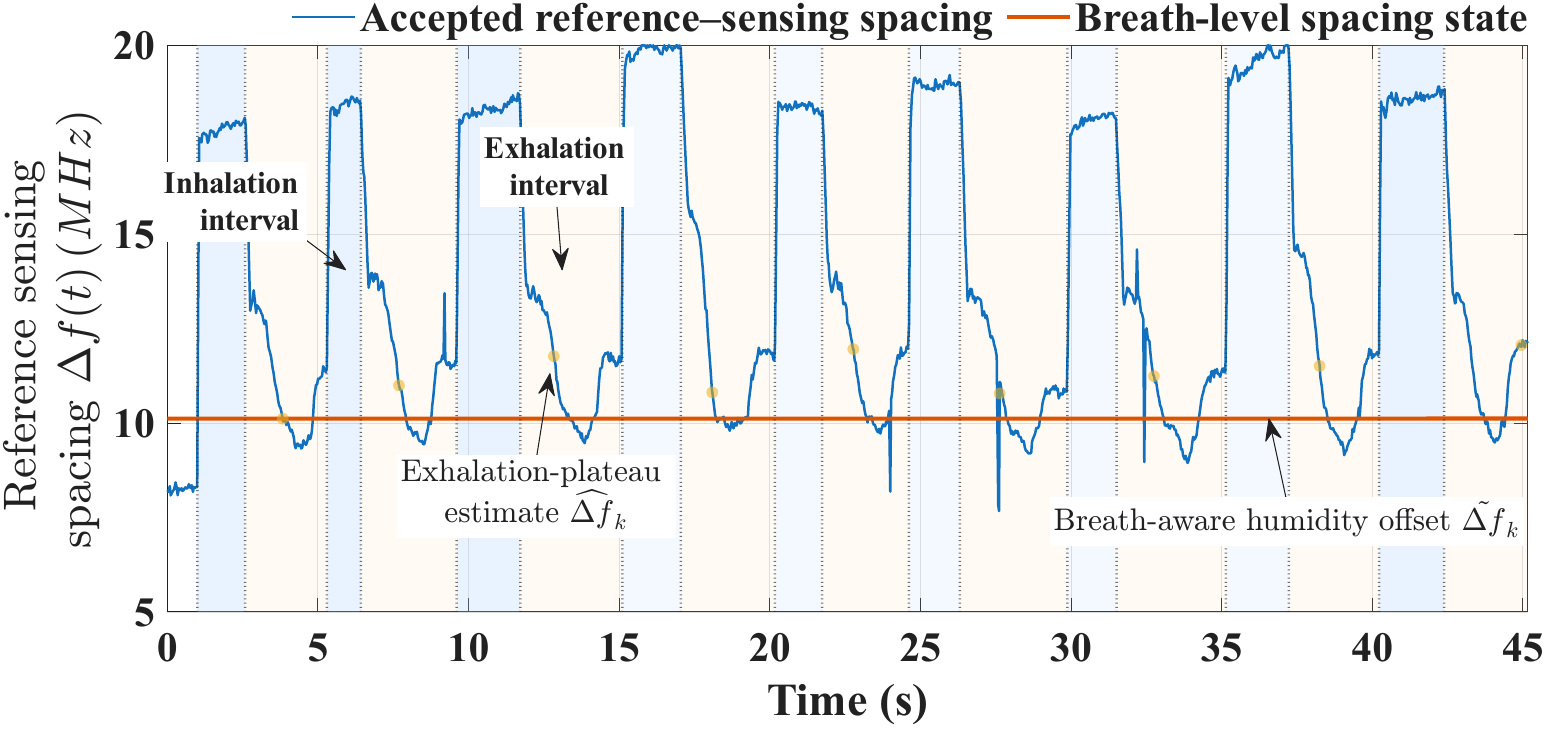}
        \captionof{figure}{Breath-aware aggregation of the respiration-synchronous spacing trace. The labeled intervals show respiratory segmentation, the yellow markers show valid exhalation-plateau estimates, and the orange line shows the resulting breath-level spacing trajectory used for RH conversion.}
        \Description{Time series of accepted reference-to-sensing frequency spacing over several breathing cycles. The blue trace repeatedly rises and falls across shaded respiratory intervals. Yellow markers identify individual exhalation estimates, while an orange, nearly horizontal line shows the aggregated breath-level spacing state. Arrows label the respiratory intervals and the two types of estimate.}
\label{fig:Breath}
    \end{minipage}
\end{figure}

Applying this fixed mapping to the samples gives the chamber-reference RH error. As shown in Fig.~\ref{fig:CDF}, 996 of the 1,000 RH-setpoint samples fall within \(\pm\SI{2}{\percent}\) RH, yielding a close-agreement rate of 99.6\%. This result quantifies controlled-RH repeatability before on-mask testing.

\subsubsection{Tag-to-tag transfer and calibration cost.}

To quantify transfer across fabricated tags, we fabricated five MaskTags from the same process batch and measured each tag at 40 RH setpoints from \SI{60}{\percent} to \SI{95}{\percent} at \SI{25}{\celsius}. All strategies use the same spectral registration of the sensing peak, reference peak, peak ordering, and ID lines. They differ only in how much humidity calibration is performed for the new tag. We compute transfer errors on per-tag, per-RH means so that within-condition repetitions are not treated as independent samples.

We use a leave-one-tag-out protocol. In each fold, one tag is treated as unseen, while the remaining four tags fit a shared batch-level linear model. Each held-out tag is then evaluated under three calibration levels: uncalibrated batch transfer (using the batch model directly without tag-specific RH calibration), one-point offset correction at 80\% RH, and two-point calibration at two pre-specified points, \(\SI{60}{\percent}\) and \(\SI{95}{\percent}\) RH. The calibration points used by the one-point and two-point procedures are excluded from the reported errors.

\begin{figure}[tbp]
    \centering
    \begin{minipage}[t]{0.48\linewidth}
        \centering
        \includegraphics[width=0.8\linewidth]{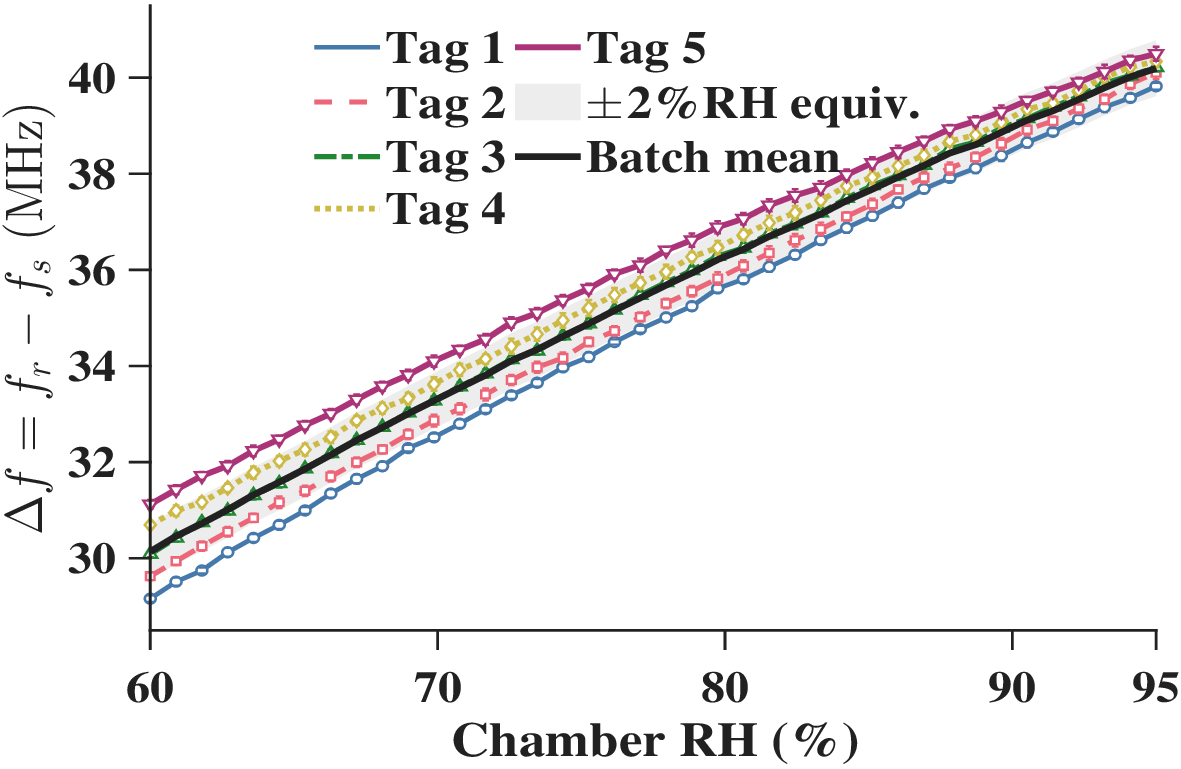}
    \end{minipage}%
    \hfill%
    \begin{minipage}[t]{0.48\linewidth}
        \centering
        \includegraphics[width=0.8\linewidth]{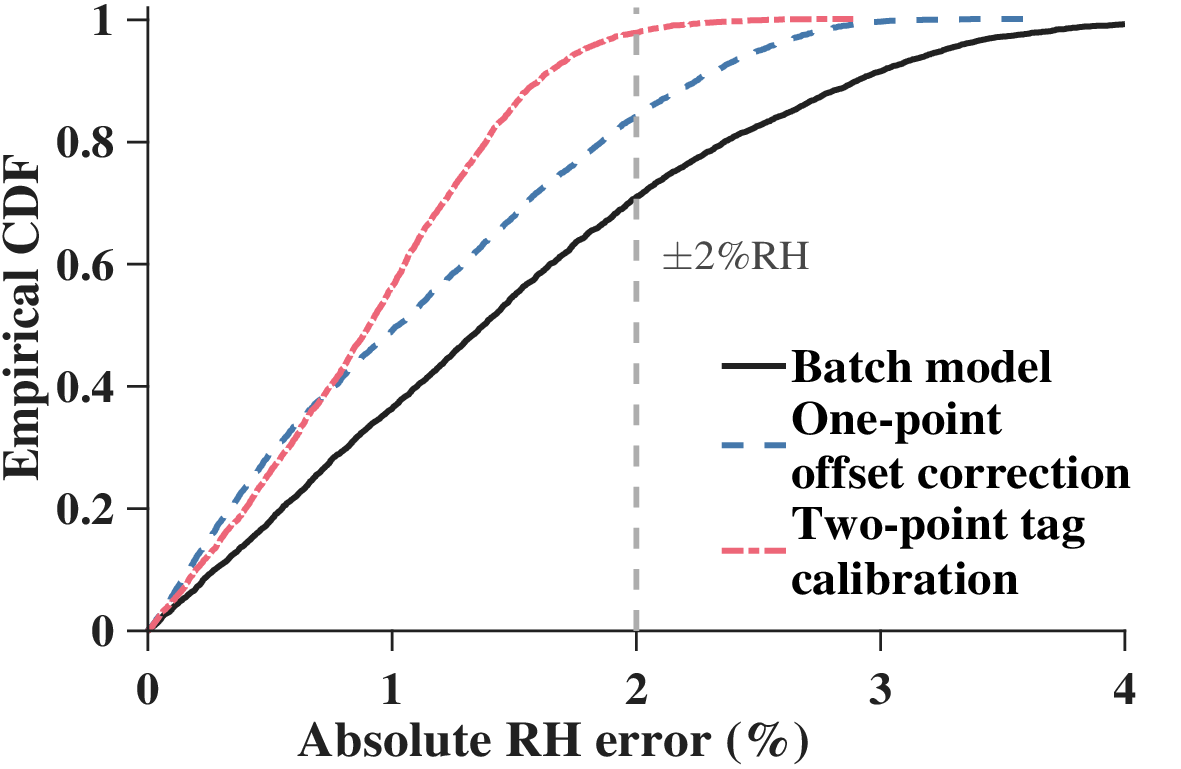}
    \end{minipage}
    \caption{Tag-to-tag transfer and calibration cost.
    Left: five fabricated MaskTags preserve monotonic near-linear spacing-to-RH trends, but with different intercepts and slightly different slopes.
    Right: leave-one-tag-out error cumulative distribution functions (CDFs) compare a shared batch model, one-point offset correction, and two-point tag-level calibration. Errors are computed on per-tag per-RH means. Calibration points are excluded from the one-point and two-point CDFs.}
    \Description{Two plots compare five tags and three calibration methods. Left: resonance spacing increases with chamber humidity for every tag, with nearly parallel lines displaced around the batch mean. Right: cumulative absolute-error curves rise fastest for two-point tag calibration, followed by one-point offset correction and the shared batch model. A vertical guide marks an absolute error of two percentage points RH.}
\label{fig:multitag_transfer}
\end{figure}

All tags preserve a monotonic near-linear response in Fig.~\ref{fig:multitag_transfer}, with a fitted slope of \(0.288 \pm 0.014\,\si{\mega\hertz\per\percent}\) across tags and per-tag \(R^2\) values of \numrange{0.998}{0.999} on per-RH means. The shared batch model achieves \SI{1.49}{\percent} RH MAE on held-out tags. One-point correction reduces the error to \SI{1.12}{\percent} RH MAE, and two-point tag-level calibration reaches \SI{0.91}{\percent} RH MAE, with \SI{97.7}{\percent} of held-out estimates falling within \(\pm\SI{2}{\percent}\) RH. The fabricated tags therefore show similar monotonic responses with tag-specific offsets and small slope differences. The prototype uses a lightweight two-point calibration for each tag and applies the resulting mapping across wearers and sessions.

\subsection{Temperature Transfer and Lightweight Compensation}
\label{sec:temperature-transfer}

The 25~$^\circ$C spacing-to-RH mapping transfers across the evaluated indoor temperature range with a small temperature-dependent bias. Higher-precision tracking benefits from a lightweight temperature term.

\begin{figure}[tbp]
    \centering
     \includegraphics[width=\linewidth]{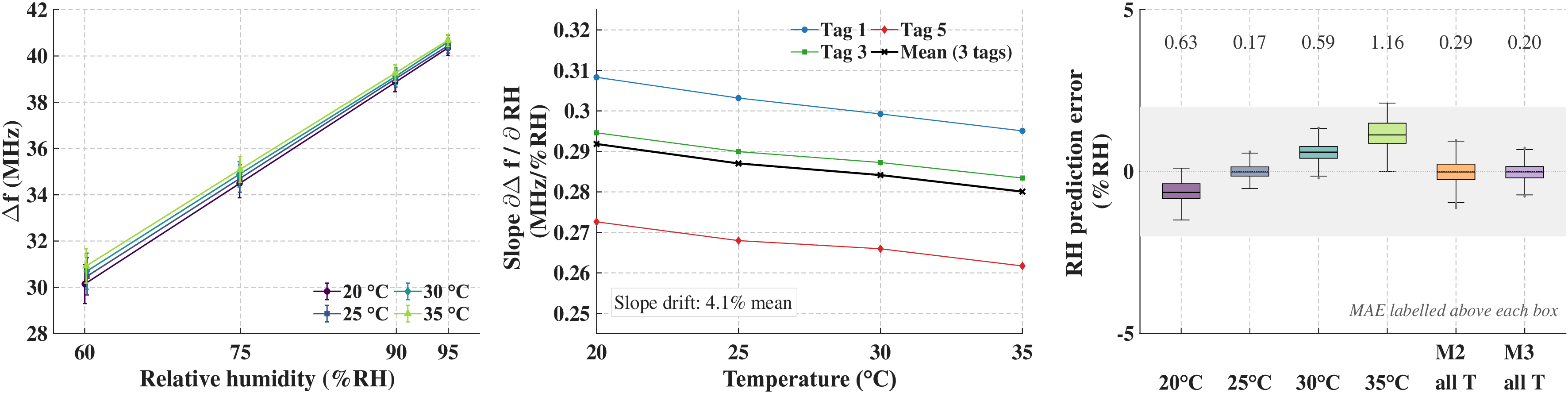}
   \caption{Temperature transfer and compensation of the spacing-to-RH mapping.
    Left: Spacing--RH curves remain monotonic and nearly parallel across 20--35~$^\circ$C. Error bars show pooled standard deviation over three tags and 10 repeats per condition.
    Center: Per-tag slopes and the mean slope vary weakly with temperature. The 20--35~$^\circ$C relative slope drift averages 4.1\%, with tag-level values from 3.9\% to 4.4\%.
    Right: Signed RH prediction errors. Numbers above boxes denote MAE. \(M_1\) uses the 25~$^\circ$C calibration, while \(M_2\) and \(M_3\) add lightweight temperature compensation.}
    \Description{Three plots summarize temperature effects. Left: four nearly parallel spacing-versus-humidity curves rise across the tested humidity range. Center: the spacing-to-humidity slopes of three tags and their mean decrease slightly as temperature rises. Right: box plots show temperature-dependent signed errors for the fixed calibration and errors centered nearer zero for the two compensated models; mean absolute errors appear above the boxes.}
\label{fig:temp-transfer}
\end{figure}

We measured three MaskTags at 20, 25, 30, and 35~$^\circ$C over 60--95\% RH, with 10 repeated spectra per condition. The left panel of Fig.~\ref{fig:temp-transfer} shows that \(\Delta f\) remains monotonic with RH at all temperatures. The four curves are nearly parallel. Temperature mainly shifts the intercept, while the spacing--RH slope changes by only 4.1\% on average from 20 to 35~$^\circ$C (center panel of Fig.~\ref{fig:temp-transfer}). Applying the 25~$^\circ$C calibration directly to other temperatures introduces an equivalent residual drift of 0.04--0.15\% RH/$^\circ$C. At 35~$^\circ$C, the MAE is 1.16\% RH.

This behavior is consistent with the self-referenced design. Because the sensing and reference resonances are fabricated on the same carrier, most substrate- and geometry-level thermal drift appears as a shared frequency shift and is suppressed by the reference--sensing spacing. The residual differential coefficient of 0.02--0.06~MHz/$^\circ$C is consistent with temperature-dependent water uptake in the LaT-PEDOT sensing path.

The right panel of Fig.~\ref{fig:temp-transfer} compares three conversion choices. \(M_1\) applies the 25~$^\circ$C calibration with no temperature correction. \(M_2\) adds a linear temperature correction, and \(M_3\) also allows the RH slope to vary with temperature. Under leave-one-temperature-out cross-validation, \(M_2\) and \(M_3\) reduce the pooled MAE over all temperatures and tags to 0.29\% RH and 0.20\% RH, respectively. The small slope drift makes \(M_2\) a lightweight correction when a corresponding temperature input is available. Without a temperature input, RH can still be estimated using the fixed \(M_1\) mapping; its cross-temperature errors are shown in Fig.~\ref{fig:temp-transfer}.

\subsection{Concurrent Wearer Recovery and Per-Wearer Humidity Tracking}
\label{sec:ConcurrentWearers}

The concurrent evaluation distinguishes single-frame attribution from complete per-wearer RH tracking. The dense ten-wearer layout measures window-level attribution error under spectral superposition. Static and dynamic trials report coverage \(P(A)\), accepted-frame ID accuracy \(P(I\mid A)\), RH agreement \(P(R\mid A,I)\), and all-frame joint success \(P(A,I,R)\), using the event definitions in Sec.~\ref{sec:ExpSetup}.

The dense ten-wearer stress test gives a mean single-shot tag-attribution error of \(5.39\%\) across ten locations, with the far-corner P10 reaching \(8.90\%\). The minimum separable inter-tag spacing \(d_{\mathrm{sep,min}}\) increases from \(\SI{0.15}{\mega\hertz}\) to \(\SI{0.92}{\mega\hertz}\) across the tested range-angle grid, while the maximum frequency-estimation error \(e_{f,\max}\) ranges from \(\SI{0.14}{\mega\hertz}\) to \(\SI{1.88}{\mega\hertz}\). Both measures increase with range and off-boresight angle in the dense-layout protocol of Appendix~\ref{ap:concurrent_geometry}, raising the likelihood of ambiguous attribution and loss of the primary resonance pair.

\subsubsection{Trajectory-Level Per-Wearer RH Tracking} \label{sec:identity_attributed_rh_tracking}

\begin{figure}[t]
\centering
\begin{subfigure}[t]{0.49\textwidth}
\centering
    \includegraphics[width=\linewidth]{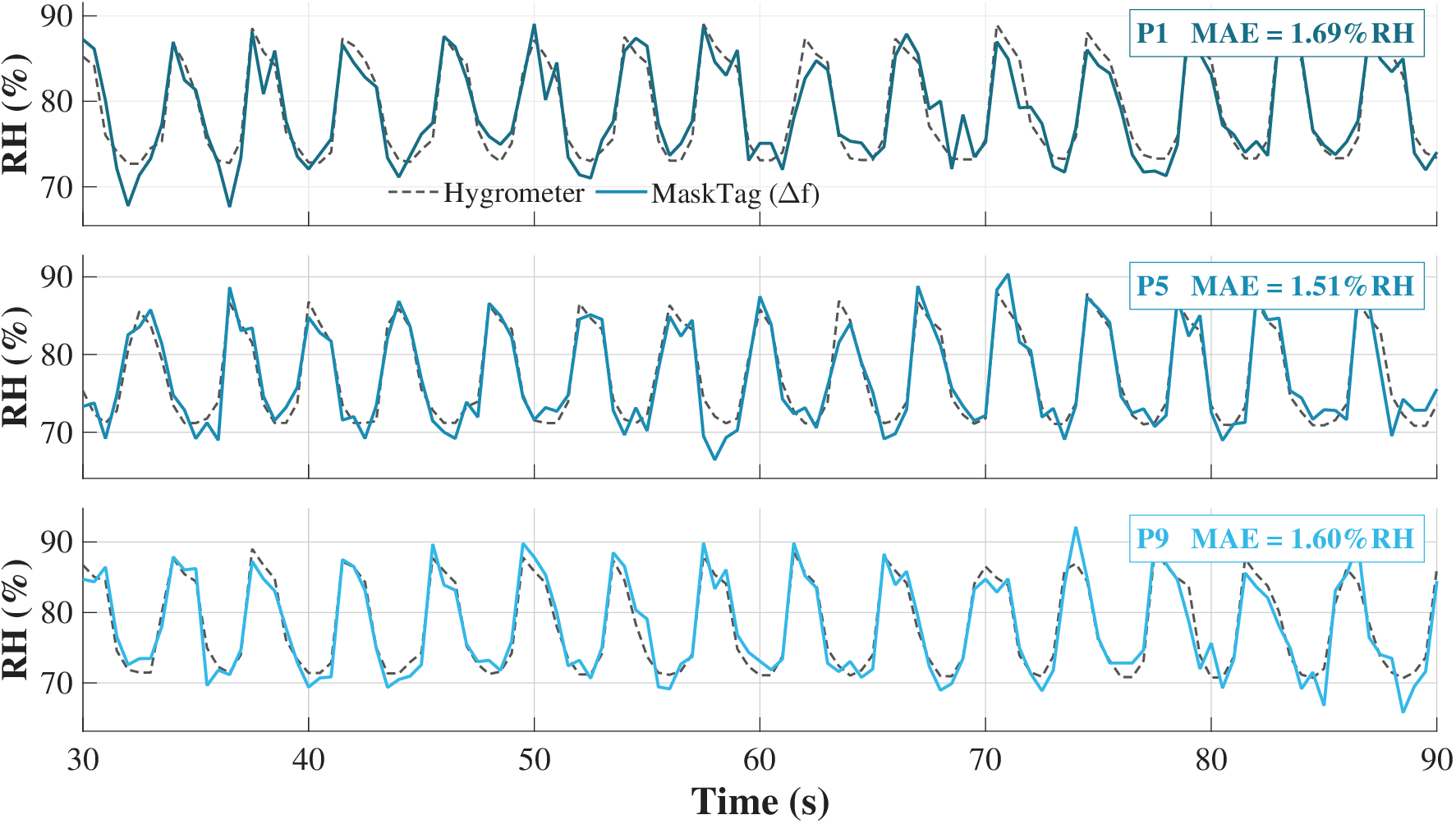}
\caption{Per-wearer RH trajectories.}
\label{fig:concurrent_trajectories}
\end{subfigure}
\hfill
\begin{subfigure}[t]{0.49\textwidth}
\centering
\includegraphics[width=\linewidth]{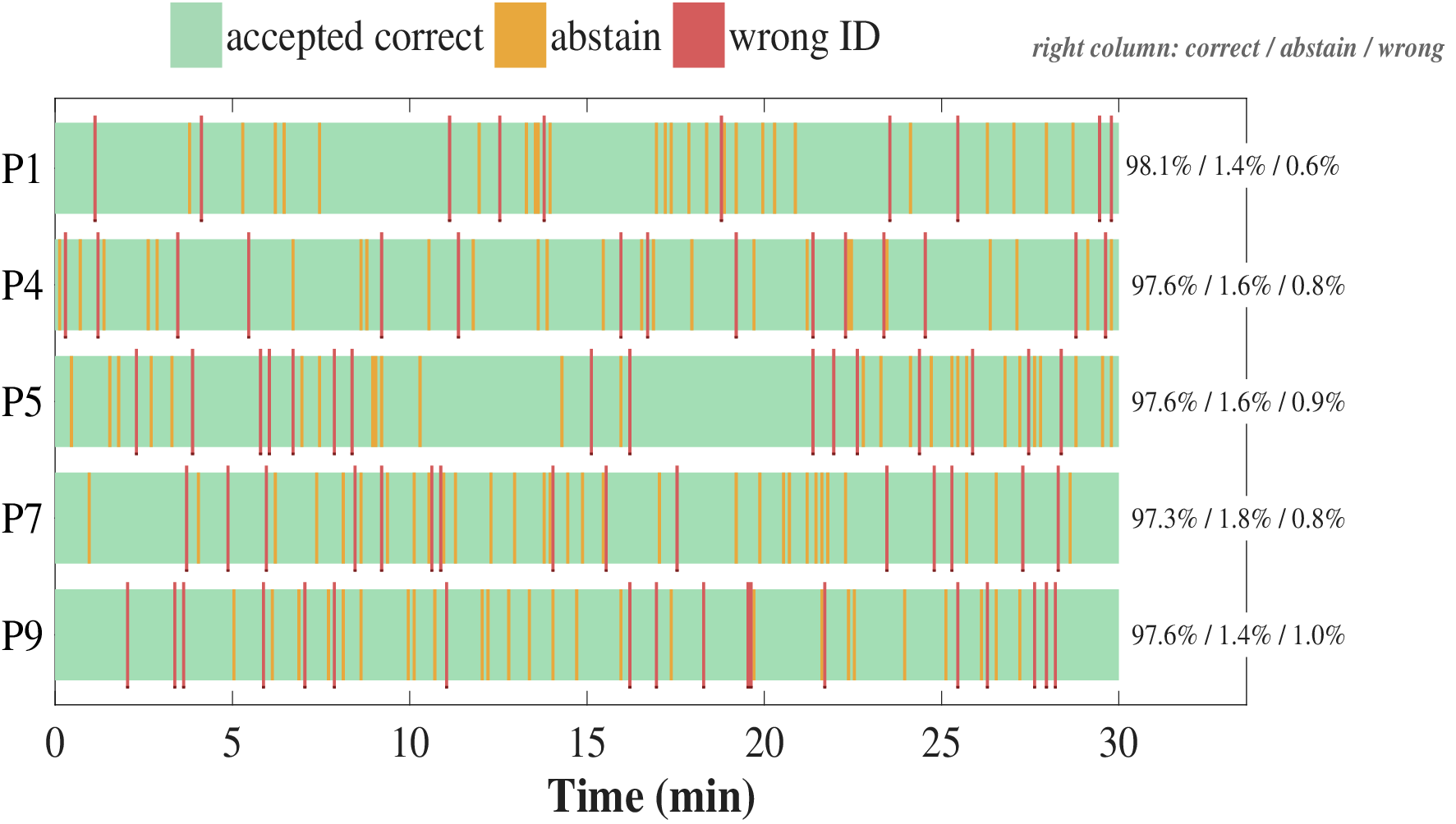}
\caption{Track continuity and failures.}
\label{fig:concurrent_timeline}
\end{subfigure}
\caption{Concurrent per-wearer humidity tracking. (a) Representative per-wearer RH trajectories. Solid curves show MaskTag estimates, and dashed curves show synchronized compact in-mask references. (b) Track timeline showing correctly attributed accepted frames, abstentions, and wrong-ID frames.}
\Description{Left: three stacked time-series plots for P1, P5, and P9 compare solid MaskTag humidity traces with dashed hygrometer traces; their repeated peaks and troughs largely align. Right: five wearer timelines over 30 minutes are mostly accepted-correct segments, interrupted by brief abstentions and wrong-ID events. The right-hand annotations give the proportions of these three states for each wearer.}
\label{fig:concurrent_tracking_overview}
\end{figure}

\begin{table}[htbp]
\centering
\caption{Detailed concurrent per-wearer RH tracking metrics corresponding to Fig.~\ref{fig:concurrent_summary}.}
\label{tab:concurrent_tracking_summary}
\scriptsize
\setlength{\tabcolsep}{2pt}
\renewcommand{\arraystretch}{1.05}
\begin{tabular}{@{}lcccccccc@{}}
\toprule
Setting & Wearers & Duration & Coverage & ID error & \shortstack{Switch rate\\(/min)} & \shortstack{RH MAE\\(\% RH)} & \shortstack{RH RMSE\\(\% RH)} & Joint success\\
\midrule
Static, meeting room
& 3
& 30 min
& 99.2\%
& 0.4\%
& 0.05
& 1.35
& 1.64
& 95.5\% \\
Static, meeting room
& 5
& 30 min
& 98.4\%
& 0.9\%
& 0.12
& 1.55
& 1.86
& 92.8\% \\
Natural yaw, hallway
& 5
& 30 min
& 92.5\%
& 1.7\%
& 0.34
& 1.80
& 2.44
& 85.4\% \\
Speech and conversation
& 5
& 30 min
& 88.6\%
& 2.6\%
& 0.46
& 2.20
& 2.80
& 78.6\% \\
Dense stress test
& 10
& 30 min
& 90.6\%
& 3.8\%
& 0.66
& 2.45
& 3.07
& 75.7\% \\
Worst case
& 10
& 30 min
& 81.2\%
& 7.8\%
& 1.15
& 2.95
& 3.92
& 64.5\% \\
\bottomrule
\end{tabular}
\begin{minipage}{0.98\linewidth}
\footnotesize
\textit{Note.} Coverage is computed over wearer--frame instances. ID error is one minus accepted-frame ID accuracy, and RH error is computed over accepted, correctly attributed instances with an initialized RH state against the corresponding wearer's synchronized compact in-mask RH reference. All-frame joint success uses the same instance denominator and requires a valid accepted estimate, correct identity, an initialized RH state, and \(|\mathrm{RH}_{\mathrm{est}}-\mathrm{RH}_{\mathrm{ref}}|\leq 2\%\mathrm{RH}\).
\end{minipage}
\end{table}

Each participant wore one MaskTag and one synchronized compact in-mask hygrometer, enabling per-wearer RH reference traces. We evaluated five concurrent scenarios: static 3-wearer, static 5-wearer, dense 10-wearer, 5-wearer natural head motion, and 5-wearer speech. Tag, wearer, and position assignments were randomized across trials to avoid biasing a particular tag or participant toward a favorable geometry.

Fig.~\ref{fig:concurrent_tracking_overview} shows representative wearer-associated RH trajectories in panel (a) and track continuity in panel (b), including accepted, correctly attributed frames, abstentions, and wrong-ID intervals. Fig.~\ref{fig:concurrent_summary} summarizes coverage, accepted-frame ID accuracy, the fraction within \(\pm 2\%\) RH among accepted and correctly attributed frames, and all-frame joint success. Static settings reach 95.5\% all-frame joint success for three wearers and 92.8\% for five wearers. Natural motion and speech reduce coverage and RH agreement, yielding all-frame joint success of 85.4\% and 78.6\%, respectively, while accepted-frame ID accuracy remains high. The dense ten-wearer setting reaches 75.7\% all-frame joint success, consistent with the geometry-dependent boundary summarized above. Table~\ref{tab:concurrent_tracking_summary} also reports detailed MAE, RMSE, switch rate, and the worst-case joint success of 64.5\%.

The boundary cases arise from dense spectral superposition under unfavorable geometry and speech-induced airflow variability. In the dense layout, \(P_8\) and \(P_{10}\) combine longer reader-to-wearer ranges with larger off-boresight angles, where ID-line collisions and confidence-based sample rejection reduce coverage (rejection rates and diagnostic categories in Appendix~\ref{ap:operating-envelope}).

\subsection{Concurrent Motion-Conditioned Humidity Tracking}
\label{sec:motion_tracking}

Motion can reduce tag readability during head turning and fragment identities under multi-tag spectral superposition. A matched-control experiment measures the PMRS-supplied monostatic return margin as the wearer turns from frontal to side-facing orientations. A five-wearer experiment then measures the confidence-gated per-wearer RH tracking pipeline during scripted yaw, random head motion, speech, and walking against synchronized in-mask hygrometers.

\subsubsection{Head-Motion Readability under Pitch and Yaw}

\begin{figure}[t]
    \centering
    \includegraphics[width=0.95\linewidth]{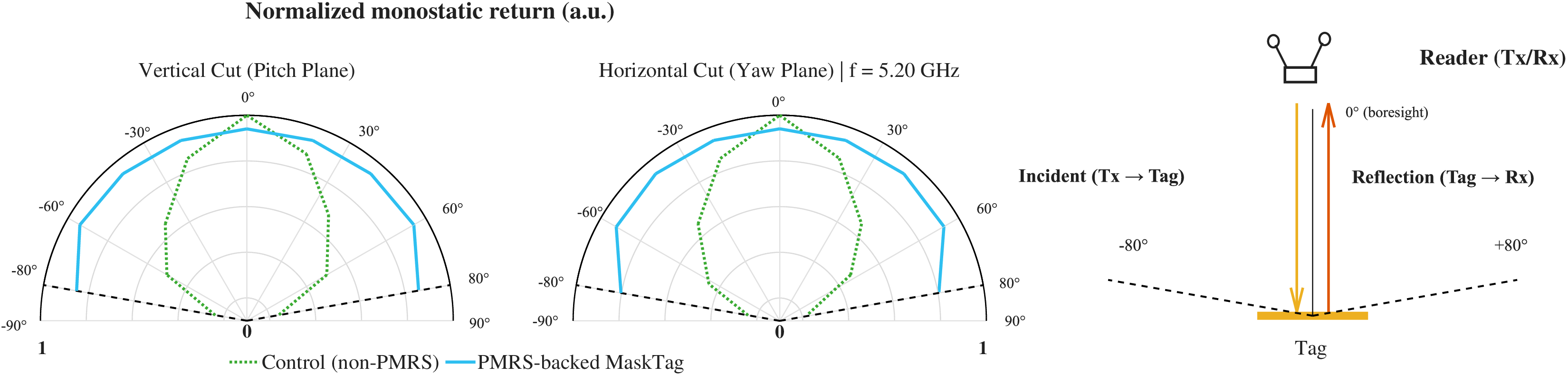}
    \caption{Head-motion readability under natural pitch and yaw rotations. Participants wearing the MaskTag-mounted mask perform random head motions while the SDR reader continuously measures the tag response under the same reader geometry. The vertical-motion panel reports pitch-dominant nodding, and the horizontal-motion panel reports yaw-dominant shaking. Compared with the matched non-PMRS control tag under the same wearing protocol, the PMRS-backed MaskTag preserves a stronger return across both nodding and shaking motions, providing readout margin for subsequent humidity and ID tracking.}
    \Description{Two semicircular polar plots compare normalized monostatic return in the pitch and yaw planes. The solid PMRS-backed MaskTag curve remains broad across off-axis angles, while the dotted non-PMRS control falls sharply away from boresight. A schematic at right shows the shared transmitting and receiving reader above the tag, with incident and reflected paths and angular limits.}
\label{fig:head_motion_identification}
\end{figure}

We use the same 5 GHz OFDM SDR reader configuration with a fixed directional antenna and do not perform beam steering during the trial. Participants wear the MaskTag-mounted mask and perform random head rotations in two dominant motion planes: pitch-dominant nodding and yaw-dominant shaking. The reader records tag responses continuously, and we group the outputs by the observed head angle \(\theta\) in each plane. We define normalized monostatic return as the background-subtracted tag-response magnitude normalized to the matched non-PMRS control tag's boresight return. Reliable head-angle annotations extend through the \(80^\circ\) bin but not to \(83^\circ\), so we report \(80^\circ\) as the largest off-frontal angle. We repeat the same protocol with a matched non-PMRS control tag under the same reader geometry.

Fig.~\ref{fig:head_motion_identification} shows that the PMRS aperture increases the tag's angular readout margin. During both pitch-dominant nodding and yaw-dominant shaking, the matched non-PMRS control retains a strong return only near frontal orientations and enters deep-fade regions as the head moves off-axis. In contrast, the PMRS-backed tag degrades smoothly and remains observable at the largest reliable \(80^\circ\) bin. Quantitatively, MaskTag retains normalized returns of 0.86 and 0.81 in the pitch and yaw planes, whereas the control drops to 0.23 and 0.22, yielding a 3.7\(\times\) return-margin advantage. The tag's spectral features therefore remain readable during the evaluated natural head motion.

\subsubsection{Motion-Conditioned RH Tracking}
\label{sec:motion_conditioned_rh}

\begin{figure}[t]
\centering
\begin{subfigure}[t]{0.49\textwidth}
\centering
 \includegraphics[width=0.8\linewidth]{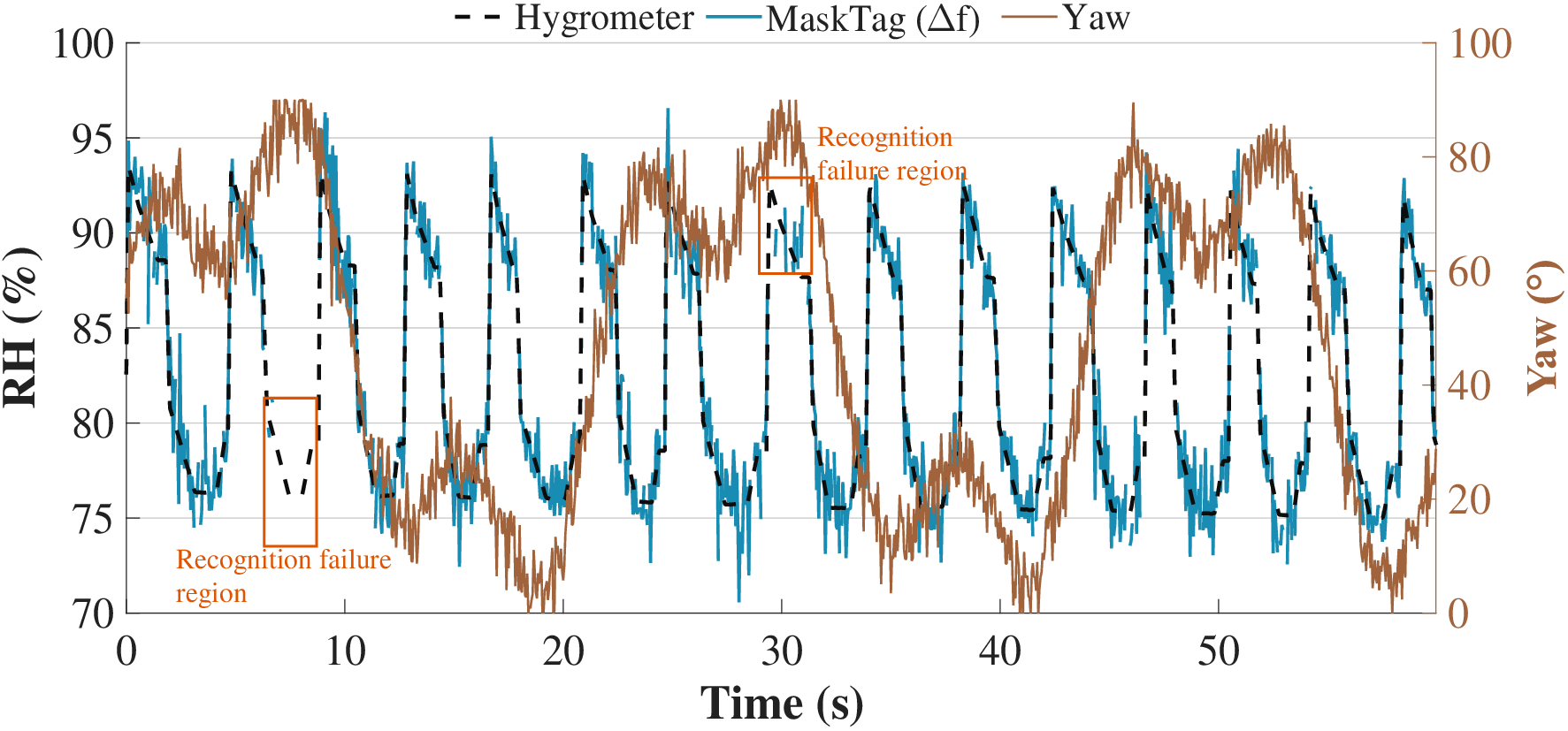}
\caption{Representative motion trace.}
\label{fig:motion_trace}
\end{subfigure}
\hfill
\begin{subfigure}[t]{0.49\textwidth}
\centering
 \includegraphics[width=0.8\linewidth]{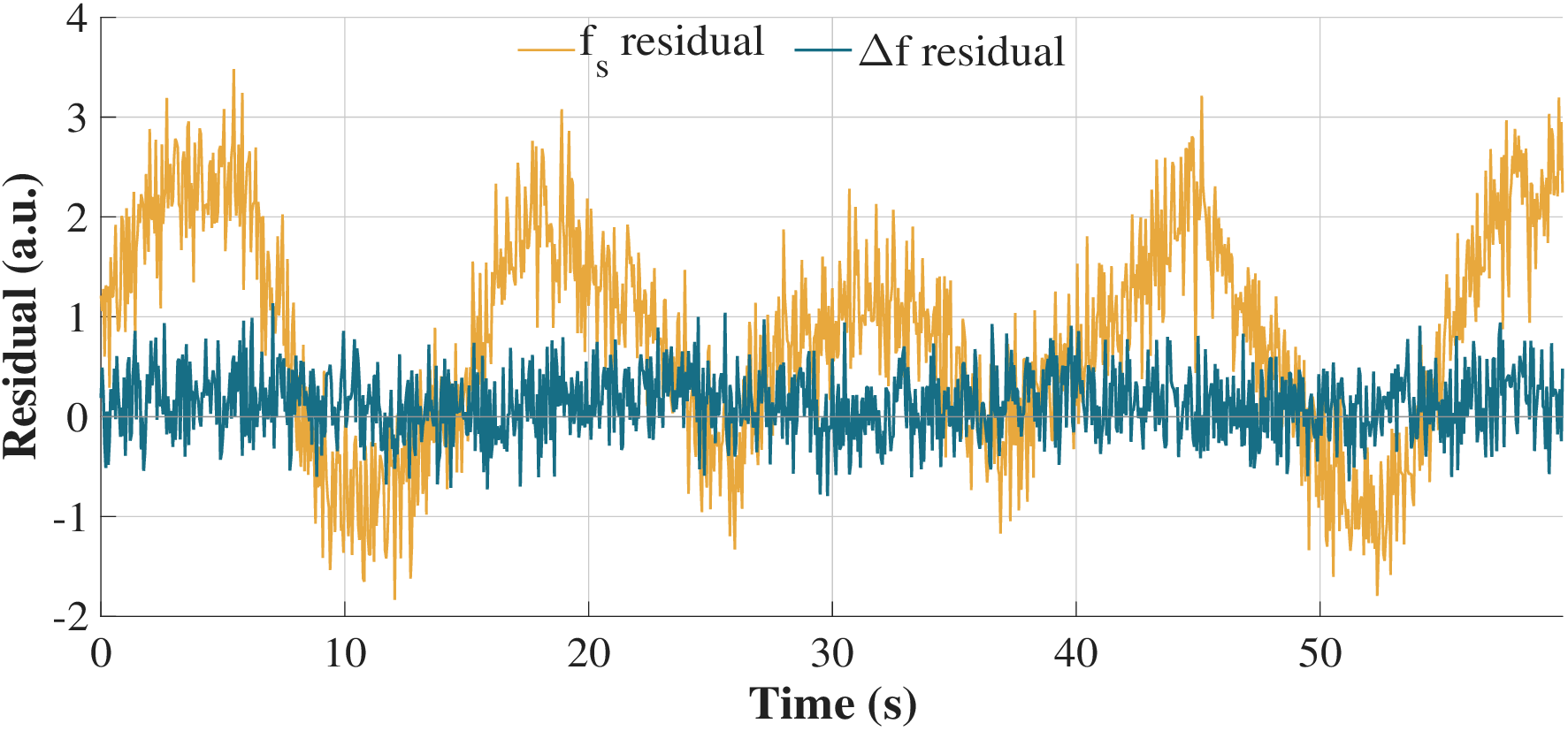}
\caption{Self-reference ablation.}
\label{fig:motion_residual}
\end{subfigure}
\caption{Motion-conditioned RH tracking.
(a) Representative random-yaw RH trajectory under concurrent readout, compared with the synchronized in-mask hygrometer.
(b) Representative residual traces (in arbitrary units) from the same motion-conditioned setting, illustrating that self-referenced \(\Delta f\) remains trackable while absolute \(f_s\) accumulates motion-driven drift.}
\Description{Left: a humidity time series overlays the MaskTag estimate, hygrometer reference, and yaw angle, with two boxed recognition-failure intervals. Outside those intervals, humidity peaks and troughs largely follow the reference during changing yaw. Right: the absolute sensing-frequency residual makes broad excursions, whereas the self-referenced spacing residual fluctuates within a narrower band around zero.}
\label{fig:motion_rh_tracking}
\end{figure}

\begin{table}[t]
\centering
\caption{Motion-conditioned RH tracking.}
\label{tab:motion_tracking_summary}
\scriptsize
\setlength{\tabcolsep}{2pt}
\renewcommand{\arraystretch}{1.05}
\begin{tabular}{@{}llccccccc@{}}
\toprule
Condition & Motion & Wearers & Coverage & \shortstack{\(\Delta f\) MAE\\(\% RH)} & \shortstack{\(f_s\) MAE\\(\% RH)} & \shortstack{Amplitude/phase\\MAE (\% RH)} & \shortstack{Within\\\(\pm2\%\) RH} & \shortstack{Reacquisition\\latency} \\
\midrule
Static
& $0^\circ$
& 5
& 98.4\%
& 1.55
& 2.30
& 3.20
& 95.2\%
& -- \\
Scripted yaw
& $30^\circ$
& 5
& 97.9\%
& 1.40
& 2.55
& 3.55
& 92.6\%
& 0.7~s \\
Scripted yaw
& $60^\circ$
& 5
& 95.4\%
& 1.65
& 3.05
& 4.20
& 88.4\%
& 1.1~s \\
Scripted yaw
& $80^\circ$
& 5
& 80.6\%
& 2.30
& 4.45
& 5.95
& 74.5\%
& 2.1~s \\
Random yaw
& natural
& 5
& 92.5\%
& 1.80
& 3.35
& 4.65
& 93.9\%
& 1.4~s \\
Pitch and roll
& natural
& 5
& 94.0\%
& 1.65
& 3.00
& 4.25
& 87.6\%
& 1.0~s \\
Speech
& reading
& 5
& 88.6\%
& 2.20
& 3.80
& 5.10
& 91.1\%
& 1.5~s \\
Walking with sway
& natural
& 5
& 80.0\%
& 2.55
& 4.30
& 5.55
& 72.8\%
& 1.8~s \\
\bottomrule
\end{tabular}
\begin{minipage}{0.98\linewidth}
\footnotesize
\textit{Note.} Coverage is computed over wearer--frame instances. RH error is computed from accepted, correctly attributed instances with an initialized RH state, relative to the synchronized compact in-mask reference. The \(\Delta f\), \(f_s\), and amplitude-and-phase columns report RH MAE. The \(\Delta f\) and absolute \(f_s\) values are extracted from the same packets.
\end{minipage}
\end{table}

\begin{figure}[tbp]
    \centering
    \includegraphics[width=0.98\textwidth]{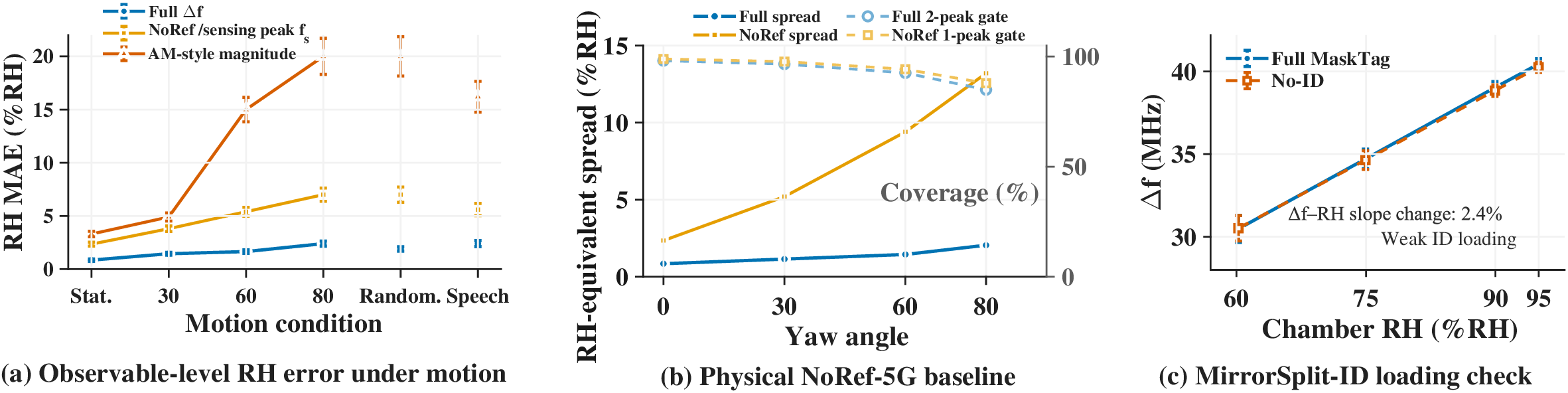}
    \caption{Motion-conditioned observable ablation. (a) The self-referenced spacing readout \(\Delta f\) keeps RH MAE lower than the no-reference (NoRef) \(f_s\)-only and amplitude-modulation (AM)-style magnitude readouts under yaw, random motion, and speech. (b) A physical 5 GHz no-reference (NoRef-5G) baseline shows a larger RH-equivalent spread. Coverage is reported after the corresponding two-peak or one-peak gate. (c) MirrorSplit-ID changes the fitted spacing--RH slope by 2.4\%, indicating weak ID loading. Error bars denote standard error in (a) and standard deviation in (c).}
\Description{Three panels compare readout alternatives. Left: humidity-error curves show the full spacing readout below the sensing-peak-only and magnitude readouts across motion conditions. Center: the physical no-reference baseline's humidity-equivalent spread grows steeply with yaw, while the full readout stays lower; dashed curves show coverage. Right: full-tag and no-ID spacing-versus-humidity curves nearly overlap.}
\label{fig:motion_observable_ablation}
\end{figure}

The experiment uses the common setup and fixed trajectory pipeline in Secs.~\ref{sec:ExpSetup} and~\ref{sec:ConcurrentWearers}. We illuminated five wearers simultaneously on the same reader channel at a mean reader-to-wearer distance of 1.2~m. We evaluated scripted yaw angles of \(0^\circ\), \(30^\circ\), \(60^\circ\), and \(80^\circ\), pitch and roll perturbations, random natural head turning, speech, and walking with body sway. Each condition lasted 30 minutes and was repeated three times. Tag, wearer, and position assignments were randomized across repeats.

Because the protocol above keeps reader, references, calibration, and trajectory logic fixed, the following comparisons isolate the sensing observable. We report RH MAE, output coverage, RH-equivalent spectral spread, and reacquisition latency after low-confidence intervals. From the same motion-conditioned packets, we benchmark the self-referenced spacing observable ($\Delta f$) against two single-feature alternatives: tracking the unreferenced sensing frequency alone ($f_s$-only, labeled \texttt{NoRef} in Fig.~\ref{fig:motion_observable_ablation}) and tracking link-scaled reflection magnitude (\texttt{AM-style magnitude}). To verify that the gain stems from physical co-design rather than reader post-processing alone, we also fabricate and test a 5 GHz tag lacking the sealed reference branch (\texttt{NoRef-5G}) across yaw angles, alongside a prototype without MirrorSplit-ID spirals (\texttt{No-ID}) to verify that identity loading does not perturb the primary resonances.

Fig.~\ref{fig:motion_rh_tracking} and Table~\ref{tab:motion_tracking_summary} summarize end-to-end RH tracking during motion. The self-referenced \(\Delta f\) readout maintains wearer-associated RH tracking through moderate head motion. Through \(60^\circ\), \(\Delta f\) remains in the low-error, high-coverage region. At \(80^\circ\), coverage decreases, and reacquisition slows, marking the degraded operating region. Natural yaw, pitch, and roll perturbations follow the same envelope. Speech and walking remain trackable but reduce coverage as the confidence gate rejects short unreliable intervals. Across the reported conditions, absolute sensing-peak tracking and amplitude- and phase-based readouts incur larger RH errors, supporting the use of reference--sensing spacing as the primary respiratory observable.

The observable ablations in Fig.~\ref{fig:motion_observable_ablation} show the same ordering as the end-to-end motion study: the self-referenced spacing observable \(\Delta f\) is less sensitive to yaw- and speech-induced link perturbation than \(f_s\)-only or magnitude-style readouts. The NoRef-5G control removes the co-located reference path, while the ID-loading check verifies that the in-aperture identity features do not materially disturb the humidity response. The ablations indicate that common-path spacing suppresses motion-induced RH error, while the PMRS aperture maintains link margin during moderate head motion. Beyond that margin, confidence gating lowers coverage and slows reacquisition by rejecting frames that fail the reader's reliability checks.

\subsection{Repeated-Cycle and Short-Term Storage Stability of Humidity Estimation}
\label{sec:storage_stability}

We evaluated repeated-cycle stability and short-term storage retention with the same three independently fabricated tags on Day~0, Day~10, and Day~15. The 60--85\% RH cycle spans the range commonly observed in the evaluated in-mask setting. Before each run, the tags were placed in the chamber before it reached 60\% RH. On Day~0, each tag then completed five cycles consisting of an approximately linear ramp from 60\% to 85\% RH followed by purge and dry-down to 60\% RH. During each ramp, the USRP reader recorded 10~s of data at reference levels of 63, 68, 73, 78, and 83\% RH. The five cycles required approximately \SIrange{8}{9}{\hour}. After the Day~0 experiment, we kept the tags in an open box at room temperature and exposed them to ambient air, with no special storage procedure. We repeated the same protocol on Day~10 and Day~15 and calculated all estimates using the unchanged Day~0 tag-level spacing-to-RH mappings, along with the same aggregation and error definitions used in the other RH evaluations. Each tag--day--humidity condition therefore contains five 10-s acquisitions collected in separate ramp-and-dry-down cycles.

\begin{figure}[t]
    \centering
    \includegraphics[width=0.95\linewidth]{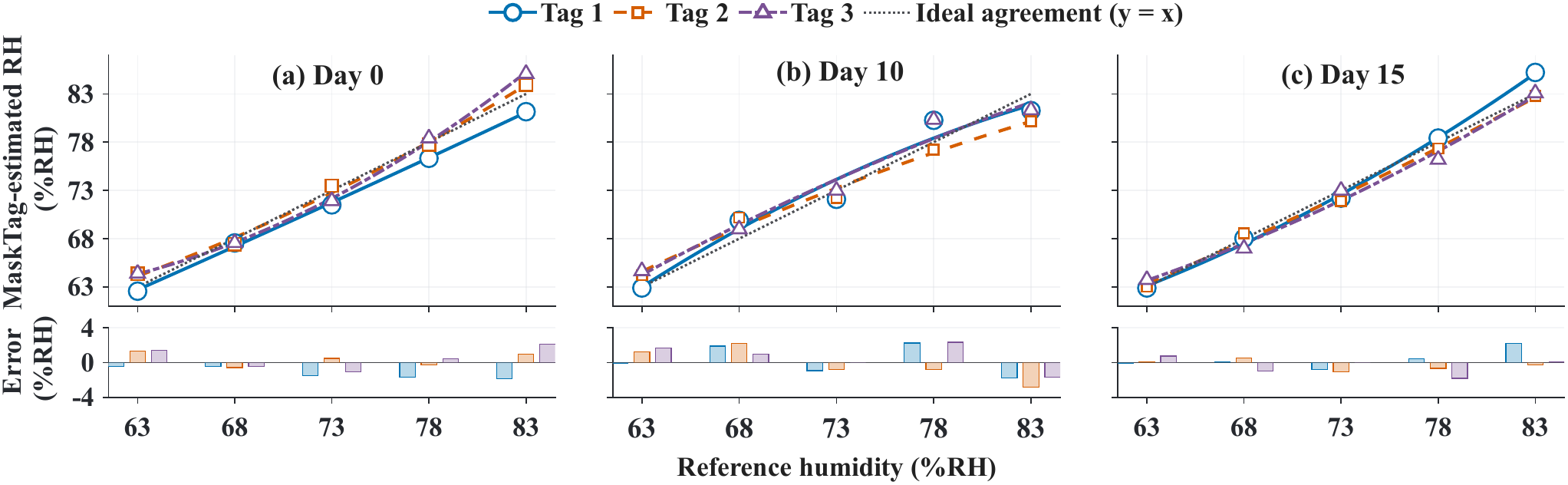}
    \caption{Repeated-cycle humidity response across short-term storage.
    MaskTag-estimated humidity for the same three tags measured at Day~0, Day~10, and Day~15 across five reference humidity levels. Markers show the mean of five cycle-level estimates, each obtained from a 10-s USRP acquisition during a separate 60--85\% RH ramp, and the dotted line denotes ideal agreement. The lower panels show the corresponding signed estimation errors, revealing whether storage introduces a common directional shift.}
    \Description{Three columns correspond to storage days zero, ten, and fifteen. In each upper plot, three tag-specific humidity estimates lie near the dotted identity line over five reference levels. The lower grouped bars show signed errors at the same humidity levels, with both positive and negative deviations rather than a uniform directional shift across all tags and days.}
\label{fig:overview_main_day_span}
\end{figure}

As shown in Fig.~\ref{fig:overview_main_day_span}, all three tags showed an increasing response to reference humidity on every measurement day and remained in close agreement. Across the 45 tag--day--humidity means, the pooled RMSE was \SI{1.27}{\percent} RH, the pooled MAE was \SI{1.03}{\percent} RH, and the signed bias was \SI{0.02}{\percent} RH. The day-wise RMSE rose from \SI{1.16}{\percent} RH at Day~0 to \SI{1.64}{\percent} RH at Day~10 and returned to \SI{0.91}{\percent} RH at Day~15, showing stable estimation across the evaluated storage interval. Each repeated estimate was acquired in a separate ramp-and-dry-down cycle, so the \SIrange{8}{9}{\hour} protocol evaluates repeatability under recurring humidity loading and recovery.

\begin{figure}[t]
    \centering
    \includegraphics[width=0.95\linewidth]{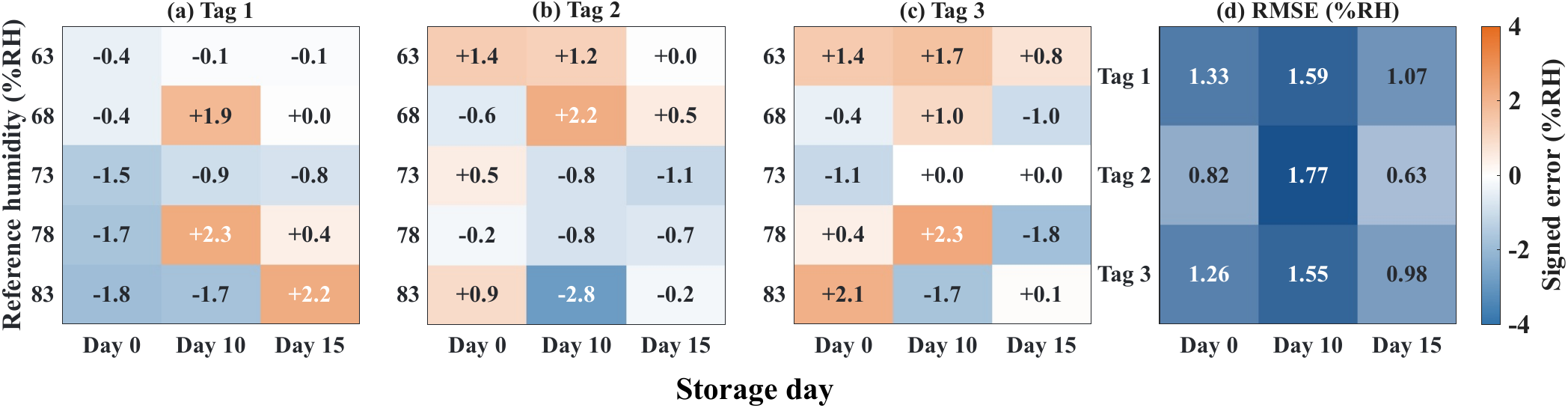}
    \caption{Tag-, humidity-, and time-dependent error structure.
    Panels (a)--(c) show the signed humidity-estimation errors for each tag across reference humidity and storage day using the five cycle-level estimates. Panel (d) summarizes the RMSE of each tag at each time point. This resolved view distinguishes persistent tag-specific deviation, humidity-dependent local error, and changes shared across a measurement day.}
    \Description{Three annotated heat maps show each tag's signed humidity errors, with reference humidity in rows and storage day in columns. Warm and cool cells distinguish positive and negative deviations. A fourth matrix lists RMSE for all three tags and days; the day-ten column has higher RMSE values than the corresponding day-zero and day-fifteen entries.}
\label{fig:overview_stability_day_span}
\end{figure}

Because a pooled bias close to zero can conceal positive and negative deviations that cancel during aggregation, we further resolve the error by tag, humidity condition, and storage day in Fig.~\ref{fig:overview_stability_day_span}.

As shown in Fig.~\ref{fig:overview_stability_day_span}, positive and negative deviations occur at different humidity levels and vary across tags and storage days. Across the nine tag--day combinations, the RMSE ranged from \SI{0.63}{\percent} RH to \SI{1.77}{\percent} RH. The tag with the largest error varied across humidity levels and storage days. Together, the repeated ramp-and-dry-down measurements and resolved error distributions show stable humidity response over the evaluated 15-day interval, with errors remaining centered near zero across conditions.

\subsection{Walking-Motion Test Across Speeds}
\label{sec:walking_speed_stress}

Walking combines body translation with head and torso motion, producing a stronger system-level motion condition than a single-factor perturbation. A participant traversed a \SI{4}{\meter} straight path between turn points located \SI{2}{\meter} on either side of the midpoint. The reader antenna was positioned \SI{0.5}{\meter} from the walking line along the perpendicular through its midpoint. We evaluated stationary operation and walking at \SI{0.5}{\meter\per\second}, \SI{1.0}{\meter\per\second}, \SI{1.5}{\meter\per\second}, and \SI{2.0}{\meter\per\second}. A compact RH sensor fixed inside the mask provided the reference trajectory.

\begin{figure}[tbp]
    \centering
        \begin{subfigure}[b]{0.49\linewidth}
        \centering
        \includegraphics[width=\linewidth]{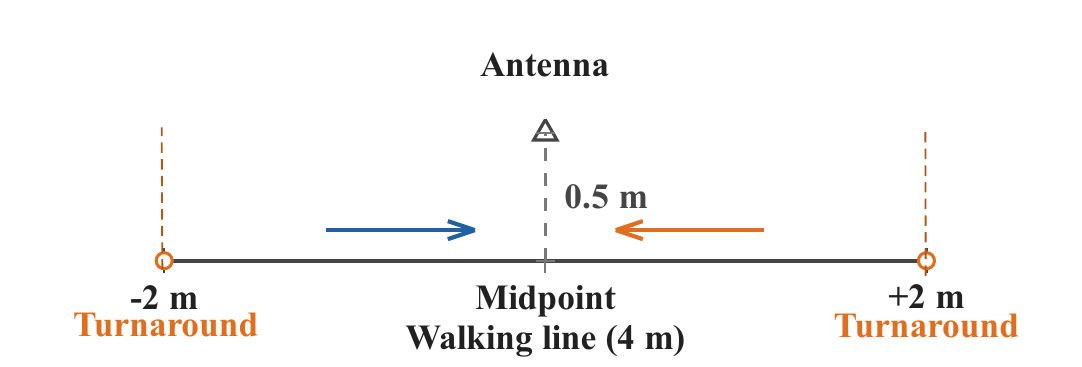}
        \caption{Experimental geometry.}
    \end{subfigure}
    \hfill
    \begin{subfigure}[b]{0.49\linewidth}
        \centering
        \includegraphics[width=\linewidth]{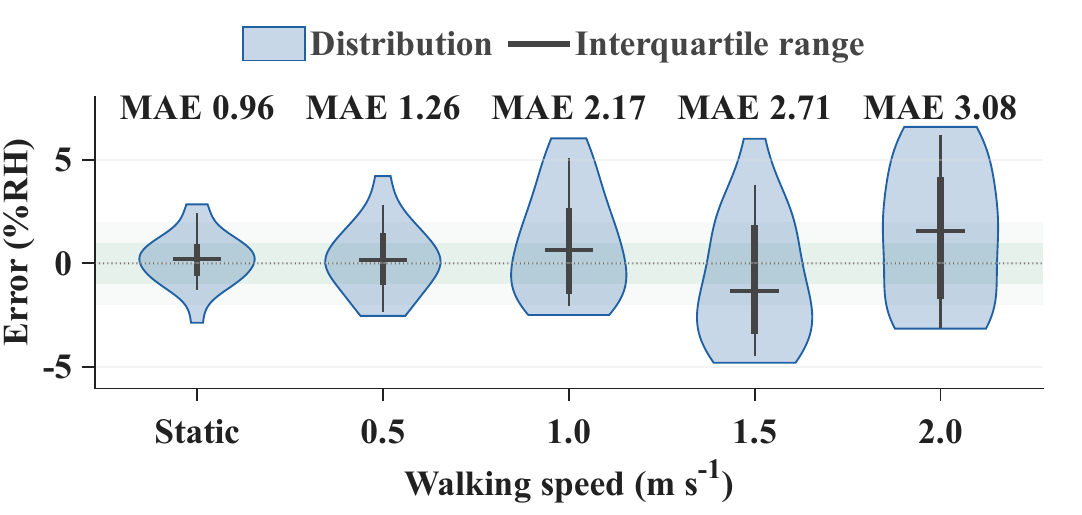}
        \caption{RH error distributions.}
    \end{subfigure}

    \begin{subfigure}[t]{0.215\linewidth}
        \centering
        \includegraphics[width=\linewidth]{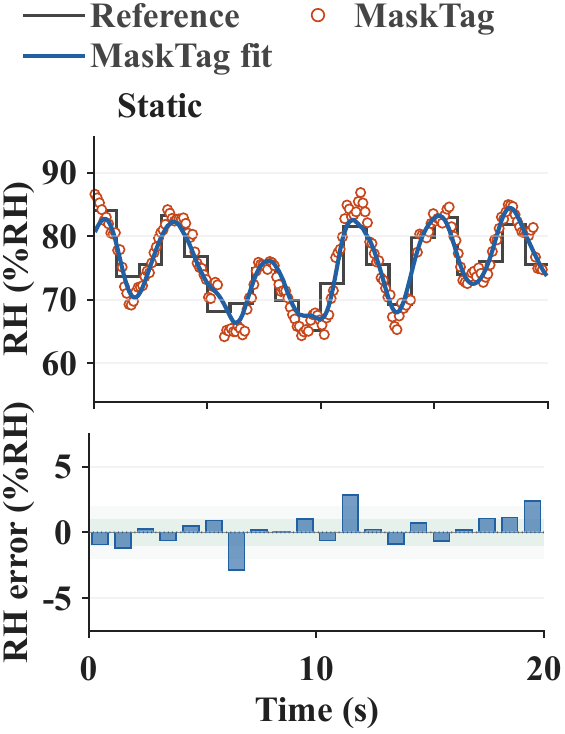}
        \caption{}
    \end{subfigure}
    \hfill
    \begin{subfigure}[t]{0.185\linewidth}
        \centering
        \includegraphics[width=\linewidth]{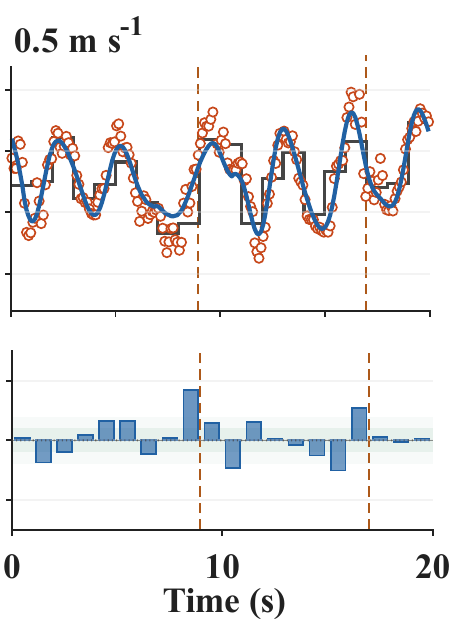}
        \caption{}
    \end{subfigure}
    \hfill
    \begin{subfigure}[t]{0.185\linewidth}
        \centering
        \includegraphics[width=\linewidth]{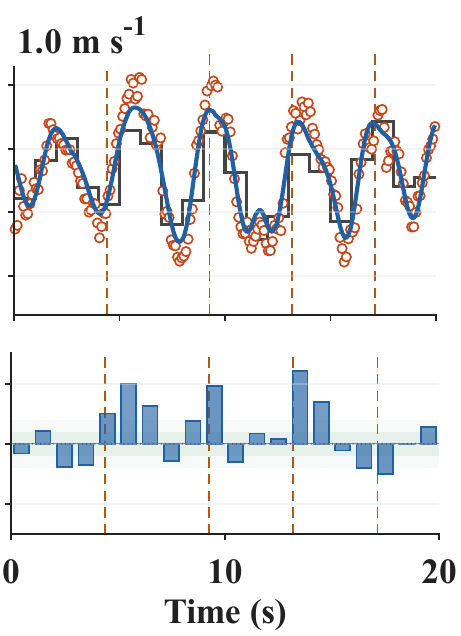}
        \caption{}
    \end{subfigure}
    \hfill
    \begin{subfigure}[t]{0.185\linewidth}
        \centering
        \includegraphics[width=\linewidth]{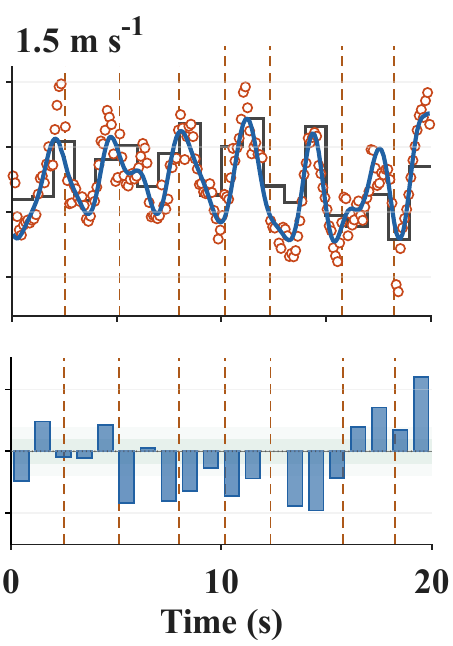}
        \caption{}
    \end{subfigure}
    \hfill
    \begin{subfigure}[t]{0.185\linewidth}
        \centering
        \includegraphics[width=\linewidth]{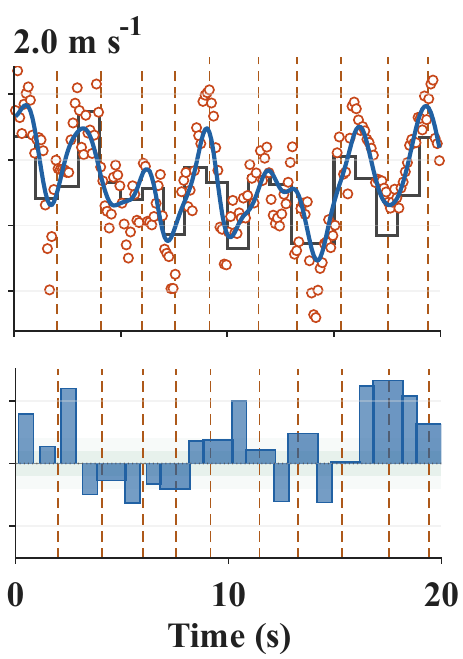}
        \caption{}
    \end{subfigure}
    \caption{Walking-motion test.
    (a) The participant traverses a \SI{4}{\meter} line with turnaround points at \(\pm\SI{2}{\meter}\). The reader antenna is positioned \SI{0.5}{\meter} from the walking line along the perpendicular through its midpoint.
    (b) RH-error distributions under static operation and walking speeds from \SI{0.5}{\meter\per\second} to \SI{2.0}{\meter\per\second}. The annotated MAE increases from \SI{0.96}{\percent} RH under the static condition to \SI{3.08}{\percent} RH at \SI{2.0}{\meter\per\second}.
    (c)--(g) Representative 20-second reference, MaskTag, fitted-RH, and instantaneous-error traces under the corresponding conditions.
    Walking introduces a speed-dependent increase in error, while the fitted RH trajectories continue to follow the reference dynamics over the evaluated range.}
    \Description{Top left: a straight walking path has turnaround points two meters either side of its midpoint, with the antenna half a meter perpendicular to the midpoint. Top right: humidity-error violin plots broaden from static operation to higher walking speeds. The five lower panels show reference traces, MaskTag samples, fitted curves, and signed error bars over twenty seconds; samples scatter more widely at faster speeds, and dashed vertical lines mark turnaround events.}
\label{fig:walking_speed_stress}
\end{figure}

Fig.~\ref{fig:walking_speed_stress} shows that MaskTag follows the overall reference evolution and preserves the periodic RH modulation associated with breathing. Under stationary operation and \SI{0.5}{\meter\per\second} walking, the signed errors remain concentrated around zero, and the MAE values are \SI{0.96}{\percent} RH and \SI{1.26}{\percent} RH, respectively. At higher speeds, the pointwise estimates show a wider spread. The corresponding MAE values are \SI{2.17}{\percent} RH at \SI{1.0}{\meter\per\second}, \SI{2.71}{\percent} RH at \SI{1.5}{\meter\per\second}, and \SI{3.08}{\percent} RH at \SI{2.0}{\meter\per\second}. At every evaluated speed, the fitted trajectory retains the principal reference changes and visible breathing cycles, although pointwise error increases with speed.

\section{Discussion}
\label{sec:Discussion}

\paragraph{Application pathways and reader-covered deployment.}

The local humidity trajectory offers several timescales of information for mask-based monitoring. Its level and persistence can support checks for near-saturation and condensation risk, while changes in slope and recovery may inform comfort, fit, or replacement decisions. Sustained changes relative to a wearer's own baseline can support personalized hydration checks and provide a basis for warnings about dehydration risk or other physiological anomalies. For example, the decline observed during the water-abstinence protocol in Appendix~\ref{ap:motivating_observation} motivates studying RH trends for personalized hydration support. Combining these trajectories with activity, ambient heat, respiratory rate, or other wearable measurements could also inform fatigue and heat-strain warnings. The passive tag keeps batteries and user-operated electronics off the mask, while its identity features associate the recovered trajectories with individual wearers in a shared reader area.

Reader-covered deployment could extend across wards, nursing stations, operating rooms, and occupational personal protective equipment (PPE) work areas. The walking-speed study quantifies the motion-related increase in speed-conditioned RH error and provides guidance for reader placement, polarization diversity, and temporal tracking in higher-motion zones. Across multiple sites, differences in wearer baselines and recording conditions would also matter when interpreting long-term trends. Unequal observation durations and infrequent events could produce heterogeneous and imbalanced training data. Future work could examine whether federated methods developed for heterogeneous client distributions~\citep{Li2025FedWMSAM} and long-tailed data~\citep{Li2025FedWCM} help train models of respiratory-humidity trajectories across these sites.

\paragraph{Operational wear interval and lifetime.}
Healthcare protocols specify how long masks may be worn before replacement. A current healthcare infection-prevention guideline states that masks and respirators should be replaced at least every four hours, and earlier when they become moist, soiled, or difficult to breathe through~\citep{WAHealth2026ARIIPC}. MaskTag's three-hour continuous-wear study therefore covers a representative healthcare wearing episode within this four-hour interval. At each of the Day~0, Day~10, and Day~15 checkpoints, the same three tags completed an \(\SIrange{8}{9}{\hour}\), five-cycle 60--85\% RH protocol and were read successfully at every scheduled acquisition. The unchanged Day~0 mappings preserved humidity-estimation accuracy through Day~15.

\paragraph{Reader requirements for covered-area deployment.}
Covered-area operation requires a fixed-band OFDM-like probe and access to the complex spectrum at sufficient frequency resolution to distinguish the tag's sensing and identity features. A co-sited transmit/receive arrangement with polarization diversity supplies the observations for background cancellation, attribution, confidence checks, and per-tag resonance tracking. After initial spectral registration, the reader probes the same band without sweeping. A compact SDR or field-programmable gate array (FPGA)-based radio can implement these operations while handling self-interference and the site background; our SDR configuration is specified in Appendix~\ref{ap:ReaderAttribution}. Scaling the mask-side device also requires attention to fabrication, material exposure, and unit cost (Appendix~\ref{ap:translation}).

\section{Conclusion}\label{sec:Conclusion}
MaskTag establishes a self-referenced passive interface for respiratory humidity tracking on a moving face. Within a \(\SI{25}{\milli\meter}\) valve-scale footprint, a humidity-sensitive resonance and a co-located sealed reference encode RH in their reference--sensing spectral spacing. The same spectrum therefore supports both remote readout and respiratory sensing. Controlled-RH characterization produced a near-linear response (\(R^2=0.98\)).

At \(\SI{2}{\meter}\), three-hour wearing sessions with 15 participants achieved a participant-level median MAE of \(\SI{0.67}{\percent}\) RH and a median correlation of \(r=0.994\) against the synchronized in-mask reference. Without special storage handling, the same three tags retained their humidity response across the Day~0, Day~10, and Day~15 ramp-and-dry-down tests, with a pooled MAE of \(\SI{1.03}{\percent}\) RH using the unchanged Day~0 mappings. During walking at speeds up to \(\SI{2.0}{\meter\per\second}\), MaskTag continued to follow breathing-linked RH dynamics, with MAE at or below \(\SI{3.08}{\percent}\) RH over the evaluated range. These results show that common-path self-reference can support a compact passive respiratory interface during extended and mobile wear. The motion and concurrent-wearer tests identify the conditions that affect its accuracy and availability. These longitudinal observations can inform respiratory-microclimate management and wearer-specific hydration checks. Their potential warning applications include dehydration risk, other physiological anomalies, fatigue, and heat strain.

\begin{acks}
This work was supported by the Guangdong Provincial Key Lab of Integrated Communication, Sensing and Computation for Ubiquitous Internet of Things (No.~2023B1212010007), China NSFC Grant (No.~62472366), the Project of Department of Education of Guangdong Province (Nos.~2023KCXTD042, 2024GCZX003, 2024KCXTD008, 2025KCXTD056, and 2025WZJD013), the ``111 Center'' (No.~D25008), and the Shenzhen Science and Technology Foundation (No.~ZDSYS20190902092853047).
\end{acks}

\FloatBarrier
\bibliographystyle{ACM-Reference-Format}
\bibliography{MaskTag}

\FloatBarrier

\appendix

\section{Transduction and Model Inputs}
\label{app:sec4_details}

\begin{figure}[tbp]
    \centering
    \includegraphics[width=0.4\linewidth]{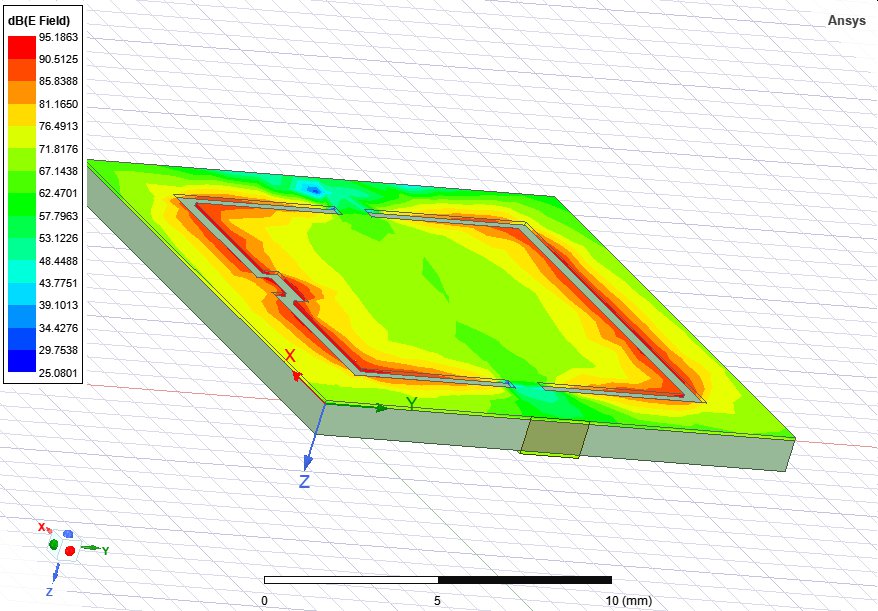}
    \caption{PMRS carrier for valve-scale spectral displacement. The simulated electric-field distribution is concentrated along the ring-slot rim, creating the coupling region where the non-contact LaT-PEDOT C--R--C branch perturbs the sensing resonance.}
    \Description{Oblique full-wave simulation view of a rectangular ring-slot carrier. A color map shows high electric-field magnitude concentrated along the slot edges, with lower magnitude over much of the surrounding substrate and central region. A millimeter scale and coordinate axes indicate the tag geometry.}
\label{fig:tag_current}
\end{figure}

\subsection{Electrical Cross-Check and Full-Wave Inputs for the Humidity-Responsive Layer}
\label{ap:material_eis}

\begin{figure}[tbp]
    \centering
    \includegraphics[width=0.98\linewidth]{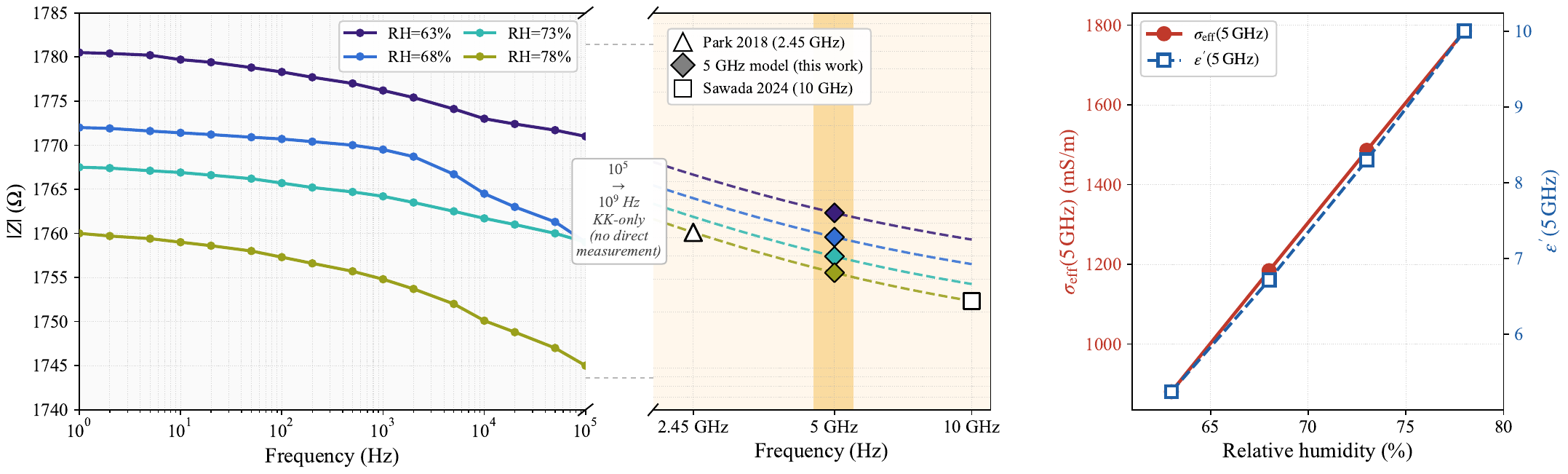}
    \caption{Supporting electrical measurements and \SI{5}{\giga\hertz} model inputs for LaT-PEDOT.
    Left: Measured EIS at four RH levels over \(\SIrange{1}{1e5}{\hertz}\) provides the low-frequency material response.
    Center: Dashed curves show the Kramers--Kronig model bridge, while the published \SI{2.45}{\giga\hertz} resonator response~\citep{Park2018SciRep_PEDOTPSS_MWRH} and direct \SI{10}{\giga\hertz} dielectric measurements~\citep{Sawada2024JPCC_WaterDielectric} provide microwave comparisons.
    Right: The resulting \SI{5}{\giga\hertz} \(\sigma_{\mathrm{eff}}(\mathrm{RH})\) and \(\varepsilon'(\mathrm{RH})\) values provide the humidity-dependent loading used in the full-wave model.}
    \Description{Left: measured impedance-magnitude curves at four humidity levels decrease with frequency, with higher humidity giving lower impedance. Center: dashed model-bridge curves span the microwave range, with distinct markers for two literature comparisons and the five-gigahertz model values. A labeled gap distinguishes the unmeasured bridge from the low-frequency measurements. Right: the modeled effective conductivity and real permittivity at five gigahertz both rise with humidity on separate vertical axes.}
\label{fig:app_eis}
\end{figure}

Fig.~\ref{fig:app_eis} bridges the low-frequency material measurements and the operating-band model inputs. Low-frequency EIS establishes the fabricated material's monotonic humidity-dependent electrical response. A \SI{2.45}{\giga\hertz} PEDOT:PSS-loaded resonator, flexible-film PEDOT:PSS sensing, chipless spectral humidity tags, and direct \SI{10}{\giga\hertz} dielectric measurements provide complementary microwave context~\citep{Park2018SciRep_PEDOTPSS_MWRH,Sulaiman2022Characterisation,Borgese2017ChiplessHumidityRFID,Sawada2024JPCC_WaterDielectric}. The \SI{5}{\giga\hertz} effective-parameter values define the ordering and range of the RH-dependent material parameters used in the full-wave sensing-region simulation of Fig.~\ref{fig:HFSS_bias}. At the circuit level, Sec.~\ref{sec:crc_model} represents the local branch through the effective resistance \(R_s(\mathrm{RH})\) and geometry-controlled coupling \(C_s\). The fabricated-tag VNA curve in Fig.~\ref{fig:humidity_bias} provides direct evidence of operation in the band through its monotonic sensing-resonance displacement.

\subsection{Transport Rationale of LaT-PEDOT}
\label{app:lat_transport}

A continuous PEDOT:PSS film at practical thickness can retain water over multiple breathing cycles because transport is limited by film-scale diffusion and by liquid-bound regions formed under high RH. A first-order diffusion estimate gives \(t\approx 2.3L^2/(\pi^2D_{\mathrm{eff}})\), where \(L\) is the effective transport length and \(D_{\mathrm{eff}}\) is the effective vapor-transport diffusivity of the hydrated sensing layer. This relation explains why sub-micrometer thinning accelerates response, but also why relying on thickness control alone is fragile for mask-scale fabrication.

Increasing the effective water contact angle reduces the capillary driving force for liquid entry~\citep{Washburn1921CapillaryFlow}, while shorter, exposed transport paths facilitate moisture exchange~\citep{Chen2017UltrafastHygrometer}. These complementary changes underpin the Thread and Lock design in Sec.~\ref{sec:Sensitivity}: the sensing layer can release retained moisture more readily after near-saturated exhalation.

\begin{figure}[tbp]
    \centering
    \includegraphics[width=0.4\linewidth]{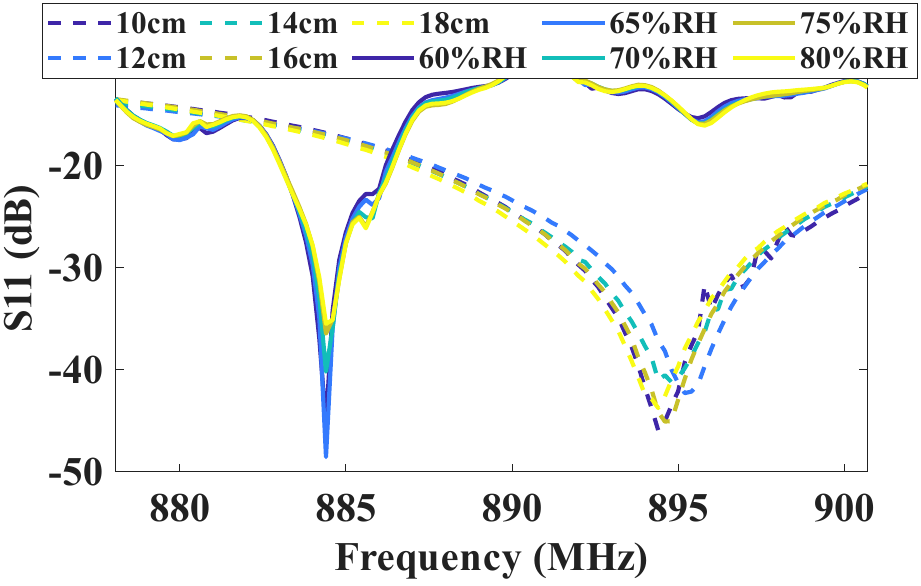}
    \caption{Magnitude and spectral ambiguity in a conventional resistive-loading control tag. Humidity changes are distinguishable under a fixed geometry, but a small reader--tag distance change (\SI{10}{\centi\meter} to \SI{18}{\centi\meter}) produces magnitude and spectral variations comparable to an approximately \SI{10}{\percent} RH change.}
    \Description{Overlaid reflection-magnitude spectra for a conventional control tag. Solid curves compare humidity settings and cluster around one spectral notch; dashed curves compare reader distances and cluster around another. Both groups vary in notch depth and position, illustrating that the measured spectrum depends on geometry as well as humidity.}
\label{fig:RFID_Dis_S11_840MHz_960MHz}
\end{figure}

\subsection{First-Order Derivation of the Non-Contact C--R--C Branch}
\label{app:crc_derivation}

The C--R--C branch in Fig.~\ref{fig:tag_equiv_crc} consists of the equivalent fringing capacitance \(C_s\) defined in Sec.~\ref{sec:crc_model} and the humidity-dependent resistance \(R_s(\mathrm{RH})\). Across the MHz-scale neighborhood used for local resonance tracking, \(R_s\) and \(C_s\) are treated as locally constant with frequency at each RH state. Its impedance is \(Z_{\mathrm{CRC}}(\omega,R_s)=R_s+1/(j\omega C_s)\), and its admittance is \(Y_{\mathrm{CRC}}=1/Z_{\mathrm{CRC}}=G_{\mathrm{CRC}}+jB_{\mathrm{CRC}}\), with \(B_{\mathrm{CRC}}\) given by Eq.~\eqref{eq:crc_susceptance}. The conductance term broadens the loaded response, while the susceptance term moves its zero crossing. With the unloaded slot-cavity admittance \(Y_0(f)\), the loaded input admittance is \(Y_{\mathrm{in}}(f)=Y_0(f)+Y_{\mathrm{CRC}}(\omega,R_s)\). Its zero-crossing condition, \(\operatorname{Im}\{Y_{\mathrm{in}}(f)\}=0\), defines the sensing resonance as in Sec.~\ref{sec:crc_model}.

For a small humidity-driven change \(R_s\rightarrow R_s+\Delta R_s\), implicit differentiation of the resonance condition gives
\begin{equation}
\delta f_s
\approx
-
\frac{
\partial B_{\mathrm{CRC}}/\partial R_s
}{
\partial \operatorname{Im}\{Y_0(f)\}/\partial f
+
\partial B_{\mathrm{CRC}}/\partial f
}
\Delta R_s .
\label{eq:crc_first_order}
\end{equation}
All derivatives are evaluated at the initial operating point \((f_0,R_{s,0})\), with the geometry-controlled coupling \(C_s\) held fixed for this local resistance-driven term. Because the measured MHz-scale displacement is small relative to the \SI{5}{\giga\hertz} carrier, this first-order relation captures the tag's local sensitivity.

In a locally cavity-dominated slope region, \(\left|\partial B_{\mathrm{CRC}}/\partial f\right|\) is smaller than the slot-cavity susceptance slope. The corresponding approximation omits \(\partial B_{\mathrm{CRC}}/\partial f\) from the denominator of Eq.~\eqref{eq:crc_first_order}.

At a fixed frequency, the branch resistance sensitivity is
\[
\frac{\partial B_{\mathrm{CRC}}}{\partial R_s}
=
-\frac{2\omega^3 C_s^3R_s}
{\left[1+(\omega C_sR_s)^2\right]^2}.
\]
Its magnitude is largest at the stationary point \(\omega R_s C_s=1/\sqrt{3}\). This stationary point identifies a useful comparable-impedance region for initial co-design. Full-wave simulation and fabricated-tag measurements then verify that the selected geometry produces a resolvable humidity-driven displacement while keeping the loaded reference and sensing peaks separately trackable.

\paragraph{Trace-placement tolerance.}
\label{ap:dielectric_perturbation}

The trace trajectory controls the two fringing couplings represented by \(C_1\) and \(C_2\) in the single C--R--C model of Sec.~\ref{sec:crc_model}. Because the slot electric field is concentrated near the metal rims, a trace placed near the slot center couples weakly to the sensing mode. Bringing the polymer path toward both rims increases coupling and the available humidity-driven displacement, provided that a non-conductive clearance is maintained.

Coupling is selected together with loaded-resonance trackability. Insufficient participation produces a displacement that is difficult to resolve. Excessive branch conductance or dielectric loss broadens the sensing feature and can reduce separation from the reference and ID lines. A conductive cross-slot path also degrades the intended non-contact loading condition. The viable design region therefore requires the sensing peak to shift monotonically across the target RH range while remaining sharp enough for reliable sub-bin peak fitting.

The mirrored serpentine path distributes slot-edge field coupling along both rims within the valve-scale area while preserving the non-bridging gap. Trace width, path length, and clearance jointly tune the effective resistance and coupling. Full-wave simulation guides the candidate layout, while post-fabrication spectral registration and the humidity sweep verify that the selected geometry meets the displacement and trackability criteria for the substrate, patterning process, and reader resolution.

\section{Reader and Breath-Level State Definitions}\label{ap:reader_state_details}

\subsection{In-Aperture Identity Modelling and Humidity-Conditioned Codebook}
\label{ap:In-Aperture}

\subsubsection{Weak-Loading Constraint and Spectral Drift Bounds}
\label{ap:weak-loading}\label{ap:guard-band}

We model the \(K\) mirrored microspiral pairs as weak frequency-selective shunt branches along the feedline. Their equivalent admittance and first-order split frequencies are
\[
Y_{\mathrm{ID}}(\omega)=
\sum_{k=1}^{K}\sum_{\sigma\in\{-1,+1\}}
\frac{1}{R_k+j\omega(L_k+\sigma M_k)+\frac{1}{j\omega C_k}},
\qquad
f_{\pm,k}\approx\frac{1}{2\pi\sqrt{(L_k\pm M_k)C_k}}.
\]
Here, \(R_k\), \(L_k\), and \(C_k\) are the effective resistance, inductance, and capacitance of pair \(k\), and \(M_k\) is its mutual inductance. The two values of \(\sigma\) represent the coupled even and odd modes. Thus, \(L_k\) and \(C_k\) primarily control the pair's nominal center frequency, while \(M_k\) controls the even--odd split spacing.

For \(p\in\{r,s\}\), let \(f_p(\Delta f)\) denote the measured resonance location over the spacing range characterized during registration, with \(\Delta f\) defined by Eq.~\eqref{eq:delta_f_definition}. We define
\[
\Omega_p=\left[\min_{\Delta f}f_p(\Delta f)-\gamma_p,\;
\max_{\Delta f}f_p(\Delta f)+\gamma_p\right],
\qquad \Omega_{\mathrm{bb}}=\Omega_r\cup\Omega_s,
\]
where \(\gamma_p\) accounts for peak-fitting residuals, link-induced jitter, grid leakage, and fabrication tolerance. The target ID lines satisfy
\[
f_{+,k}^{\star},f_{-,k}^{\star}\notin\Omega_{\mathrm{bb}},
\qquad \operatorname{dist}(f_{\pm,k}^{\star},\Omega_{\mathrm{bb}})\ge\gamma_{\mathrm{ID}},
\]
where \(\gamma_{\mathrm{ID}}\) is the minimum spectral clearance needed for stable ID extraction. With feedline characteristic impedance \(Z_0\), the weak-loading condition is
\[
\max_{\omega:\omega/(2\pi)\in\Omega_{\mathrm{bb}}}|Z_0Y_{\mathrm{ID}}(\omega)|\le\eta_{\mathrm{bb}},
\]
where \(\eta_{\mathrm{bb}}\) is a conservative design threshold. We impose this condition across the primary resonance bands because the ID resonances serve a different function. At the ID-line frequencies, \(Y_{\mathrm{ID}}\) must be visible enough to create narrowband fingerprints. Near \(f_r\) and \(f_s\), it must remain small enough to avoid biasing \(\Delta f(t)\).

Let \(Y_p(f)\) denote the local admittance model of resonance \(p\). An additional ID admittance perturbation \(\Delta Y_{\mathrm{ID}}(f)\) gives the first-order shift and required bound
\[
\delta f_p^{\mathrm{ID}}\approx
-\frac{\operatorname{Im}\{\Delta Y_{\mathrm{ID}}(f_p)\}}
{\left.\frac{\partial}{\partial f}\operatorname{Im}\{Y_p(f)\}\right|_{f=f_p}},
\qquad |\delta f_p^{\mathrm{ID}}|<\gamma_p,\quad p\in\{r,s\}.
\]
The reported spacing-to-RH characterization uses tags with the MirrorSplit-ID module and therefore reflects the integrated design. The physical No-ID control retains the same sensing and reference pair. Under the same RH protocol, adding MirrorSplit-ID changes the fitted spacing--RH slope by 2.4\% (Fig.~\ref{fig:motion_observable_ablation}(c)), showing that the identity features weakly perturb the humidity response.

\subsubsection{Layout, Frequency Grid, and Registration}
\label{ap:layout-to-grid}

For the OFDM grid \(f_m=f_c+m d_{\mathrm{sc}}\), \(f_c\) is the center frequency and \(d_{\mathrm{sc}}\) is the subcarrier spacing. We select target pairs \(f_{\pm,k}^{\star}=f_c+m_{\pm,k}d_{\mathrm{sc}}\) outside the primary-resonance guard bands. Their center is \((f_{+,k}^{\star}+f_{-,k}^{\star})/2\), and their split spacing is \(|f_{+,k}^{\star}-f_{-,k}^{\star}|\). The split-frequency relation initializes \(L_k,C_k,M_k\). Spiral length \(l_{\mathrm{ID}}\) and outer size \(L_{\mathrm{ID}}\) tune the center through inductance and effective capacitance, while mirrored spacing \(g_{\mathrm{ID}}\) and coupling orientation set the split. Trace and gap width \(W_{\mathrm{ID}}\) affect \(Q\) and line sharpness, and the number of pairs \(K\) determines the number of paired code lines. Full-wave simulation and post-fabrication spectral registration refine the design; the measured constellation locations and margins are stored in the reader's codebook.

\subsubsection{Humidity-Conditioned Matching Regions}
\label{ap:conditioned-codebook}

The relative center offset \(o_{\mathrm{ID},k}\) and split spacing \(d_{\pm,k}\) are defined in Sec.~\ref{sec:MultiTag}. The sensing peak intentionally moves with humidity, so matching uses the simultaneously measured \(\Delta f(t)\). For tag \(n\) and site \(k\), registration traces estimate \(\mu_{o,n,k}(\Delta f)=\operatorname{median}\{o_{\mathrm{ID},n,k}(t)\mid\Delta f(t)\in\mathcal B(\Delta f)\}\), where \(\mathcal B(\Delta f)\) is a local registration neighborhood. The codebook stores the offset margin \(\epsilon_{o,n,k}(\Delta f)\), the geometry-dominated split center \(\mu_{\pm,n,k}\), and split margin \(\epsilon_{\pm,n,k}\). The conditioned region is
\[
\mathcal R_{n,k}(\Delta f)=\left\{(o_{\mathrm{ID}},d_{\pm}):
|o_{\mathrm{ID}}-\mu_{o,n,k}(\Delta f)|\le\epsilon_{o,n,k}(\Delta f),\;
|d_{\pm}-\mu_{\pm,n,k}|\le\epsilon_{\pm,n,k}\right\}.
\]
A candidate point is compatible with tag \(n\) only if it falls inside the corresponding conditioned region for the current \(\Delta f(t)\). These fixed matching margins accommodate baseline characterization spread, subcarrier leakage, peak-fitting residuals, link jitter, humidity-induced anchor shifts, and expected fabrication tolerances. We include tags in the deployment codebook only when their matching regions remain separate throughout the measured spacing range.

\subsection{Reliability Filtering}
\label{ap:ReaderAttribution}

SDR-mode experiments use a USRP N321-class reader with one transmit chain and two receive chains. The reader uses 8--11 dBi dual-polarized directional panel antennas with approximately \SI{50}{\degree} nominal beamwidth and 24 dBm effective isotropic radiated power (EIRP). Runtime tracking uses a fixed \SI{160}{\mega\hertz} OFDM-like probing band in the \SI{5}{\giga\hertz} Wi-Fi band and does not sweep frequency. A sweep-based registration step locates the tag-specific sensing, reference, and ID templates before runtime; subsequent tracking probes this same band. The horizontal and vertical (H/V) branches maintain separate background templates, phase histories, feature scores, and complex residuals. Their scores are compared noncoherently for each tag, and the branches are never phase-aligned or coherently summed.

\subsubsection{Branch-Local Background Cancellation and Peak Extraction}
\label{ap:reader-input}\label{ap:feature-chains}

For polarization \(p\in\{H,V\}\), the input is the per-packet response \(H_{\mathrm{on},p}[m,t]\) and previously measured static-background template \(H_{\mathrm{bg},p}[m]\), where \(m\) indexes subcarriers and \(t\) indexes packets. Each branch fits a complex gain \(\hat c_{p,t}\) and residual timing slope \(\hat\tau_{p,t}\) per packet to minimize the squared 2-norm of the residual
\[
\Delta H_p[m,t]=H_{\mathrm{on},p}[m,t]
-\hat c_{p,t}H_{\mathrm{bg},p}[m]e^{-j2\pi(f_m-f_c)\hat\tau_{p,t}}.
\]
This follows OFDM timing-offset sanitization~\citep{Kotaru2015SpotFi} and complex vector background subtraction~\citep{VillaGonzalez2023VectorBackground}. For each candidate \(\tau\), \(c\) has a closed-form least-squares solution, and \(\tau\) is found by a one-dimensional search.

Each branch detrends the log magnitude along frequency and emphasizes narrowband peaks:
\[
\begin{aligned}
u_p[m,t]&=\log(|\Delta H_p[m,t]|+\eta)
-\operatorname{smooth}_m\left(\log(|\Delta H_p[m,t]|+\eta)\right),\\
\kappa_p[m,t]&=-\left(u_p[m+1,t]-2u_p[m,t]+u_p[m-1,t]\right).
\end{aligned}
\]
Here, \(\eta>0\) is a fixed numerical floor. Subtracting the smooth component suppresses residual spectral ripples. Local maxima of \(\kappa_p\) define candidate MirrorSplit-ID lines and reference and sensing peaks. Around each maximum \(m_0\), subcarrier-level interpolation and quadratic sub-bin fitting give
\[
\hat m=m_0+
\frac{\kappa_p[m_0-1]-\kappa_p[m_0+1]}
{2(\kappa_p[m_0-1]-2\kappa_p[m_0]+\kappa_p[m_0+1])},
\qquad \hat f=f_c+\hat m d_{\mathrm{sc}}.
\]
Sharpness and fitting residual provide peak-quality scores.

The phase-derived chain supplies a candidate-stability cue~\citep{Dullaert2011ChiplessDetection,Nair2013GroupDelayHumidity}; RH is estimated from the reference--sensing spacing. Each branch forms \(\phi_p[m,t]\) by unwrapping \(\angle\Delta H_p[m,t]\) along the subcarrier index \(m\), then computes
\[
\tau_{g,p}[m,t]=-\frac{1}{2\pi}\frac{\phi_p[m+1,t]-\phi_p[m-1,t]}{2d_{\mathrm{sc}}}.
\]
The branch-local temporal difference \(s_p[m,t]=\tau_{g,p}[m,t]-\tau_{g,p}[m,t-1]\) suppresses slow residual group-delay and phase-slope drift. Peaks unstable in this feature receive lower confidence. Within the spectral region assigned to each tag, each branch combines its noise-normalized peak and stability scores into \(Q_{\mathrm{pol},p,n}(t)\) independently for each polarization channel.

\subsubsection{Conditioned Assignment and Sparse Identity Support}
\label{ap:sparse-attribution}

Compatibility gates, costs, and assignments are evaluated independently for each branch, so one codeword cannot be assembled from peaks observed on different branches. For a branch-local reference--sensing hypothesis \(q\) and registered tag \(n\), \(\widehat{\Delta f}_{p,n,q}(t)=s_n(\hat f_{r,p,q}(t)-\hat f_{s,p,q}(t))\), using the orientation sign \(s_n\) fixed during spectral registration (Eq.~\eqref{eq:delta_f_definition}). The paired ID lines and the reference and sensing anchors come from the same packet and branch. Candidate MirrorSplit pairs give points \(\hat{\mathbf c}_{p,q,j}=(\widehat o_{p,q,j},\widehat d_{p,q,j})\). Define the center vector \(\boldsymbol\mu_{n,k}(\Delta f)=(\mu_{o,n,k}(\Delta f),\mu_{\pm,n,k})^{\mathsf T}\) and the diagonal normalization matrix \(\Sigma_{n,k}(\Delta f)=\operatorname{diag}(\epsilon_{o,n,k}^2(\Delta f),\epsilon_{\pm,n,k}^2)\). A candidate first passes the rectangular region \(\mathcal R_{n,k}(\Delta f)\) in Appendix~\ref{ap:conditioned-codebook}. Compatible candidates receive the normalized center cost
\(C_{p,n,k,q,j}(\Delta f)=\|\Sigma_{n,k}(\Delta f)^{-1/2}(\hat{\mathbf c}_{p,q,j}-\boldsymbol\mu_{n,k}(\Delta f))\|_2^2\); incompatible candidates receive \(+\infty\).

Rectangular linear assignment matches the observed pairs to the expected sites~\citep{Crouse2016Assignment}. Each site \(k\) has its own dummy \(\emptyset_k\), with cost \(C_{\mathrm{miss}}>0\), while extra observed peaks may remain unassigned. The tag-level cost is
\[
D_{p,n}(t)=\min_{q,\pi}\sum_k
C_{p,n,k,q,\pi(k)}\left(\widehat{\Delta f}_{p,n,q}(t)\right),
\]
where \(\pi\) is injective over real candidates and can map site \(k\) only to its site-specific dummy. An all-dummy assignment is inadmissible: at least one complete observed MirrorSplit pair is required to seed a low-confidence hypothesis. Identity confirmation then requires the available multi-pair structure to match the stored codeword and pass the confidence checks. Unresolved equal-cost assignments remain ambiguous and are rejected.

Orthogonal matching pursuit (OMP) selects a compact support from the real-valued candidate feature-score vector \(\mathbf y(t)\) and unit-norm codeword atoms stored in the reader \(\mathbf D=[\mathbf d_1,\ldots,\mathbf d_N]\)~\citep{TroppGilbert2007OMP}. Starting with empty support and residual \(\mathbf y(t)\), each iteration selects the unused atom with the largest absolute residual correlation and recomputes the least-squares projection residual on the updated support. After the stopping rule yields \(\mathcal S_{\mathrm{OMP}}(t)\), the reader discards the unconstrained coefficients and performs one nonnegative least-squares (NNLS) refit of \(\mathbf y(t)\) on the selected subdictionary \(\mathbf D_{\mathcal S_{\mathrm{OMP}}(t)}\)~\citep{LawsonHanson1995NNLS}. The remaining positive-support identities form the candidate set \(\mathcal S(t)\), where the nonnegative activation weights serve solely for support selection in the feature domain. For each candidate \(n\), let \(\mathcal P_n(t)\subseteq\{H,V\}\) contain branches with an admissible structural and codeword-consistent hypothesis. The retained branch is \(p_n^\star(t)=\arg\max_{p\in\mathcal P_n(t)}Q_{\mathrm{pol},p,n}(t)\). An empty \(\mathcal P_n(t)\) fails the structural check.

\subsubsection{Confidence Gating, Sample Rejection, and Short-Term Identity Hold}
\label{ap:reliability-gates}

For \(n\in\mathcal S(t)\), the confidence score is \(Q_n(t)=w_{\mathrm{pk}}Q_{\mathrm{peak},n}(t)+w_gQ_{\mathrm{geom},n}(t)+w_\phi Q_{\mathrm{phase},n}(t)\). Peak sharpness and fitting residual give \(Q_{\mathrm{peak},n}\), and phase and group-delay stability give \(Q_{\mathrm{phase},n}\), both on \(p_n^\star(t)\). Geometric consistency uses the branch-specific assignment, with \(Q_{\mathrm{geom},n}(t)=g_{\mathrm{geom}}(D_{p_n^\star(t),n}(t))\) and \(g'_{\mathrm{geom}}(D)<0\). All components are normalized to the same larger-is-better orientation. The nonnegative weights, score normalization, and decision thresholds are fixed from validation data and remain constant across evaluation settings.

Eligibility for reconstruction requires (i) a valid reference--sensing peak-pair hypothesis from the dual-resonance carrier, (ii) a uniquely compatible MirrorSplit-ID codeword under its stored humidity-conditioned geometry, and (iii) confidence above the reliability threshold. Failure of any requirement results in sample rejection (abstention) for that identity; other identities are evaluated independently. We reserve \emph{link deep fade} for the physical case in which the primary resonance pair is not recoverable under the current range, angle, polarization, and multipath geometry.

A short-window temporal-consistency filter applies separate onset and offset thresholds with \(\tau_{\mathrm{on}}>\tau_{\mathrm{off}}\). A previously inactive identity becomes active only after its confidence remains above \(\tau_{\mathrm{on}}\) for the required short window. The set of identities eligible for reconstruction, \(\mathcal A(t)\subseteq\mathcal S(t)\), contains identities passing structural, confidence, and temporal checks. Brief signal dropouts place an established track in a short-term tracking-hold state, retaining identity association while suspending new spacing estimates. Held identities remain outside \(\mathcal A(t)\), complex reconstruction, and current-frame accuracy metrics. The track is released when confidence remains below \(\tau_{\mathrm{off}}\), or the reliability checks remain unsatisfied, for the configured hold interval. Once valid signals are reacquired, the reader resumes outputting refined spacing estimates.

\subsubsection{Target-Preserving Complex Reconstruction}
\label{ap:per-tag-reconstruction}

After gating, the reader transfers \(\mathcal A(t)\) and current peak hypotheses to complex reconstruction. For branch \(p\), let \(\Delta\mathbf h_p(t)\in\mathbb C^M\) contain its residual over \(M\) subcarriers. Registration supplies each tag's spectral topology, template shape, and search windows; the current candidate peaks locally align that shape within those windows to form \(\boldsymbol\gamma_{p,n}(t)\). With \(\Gamma_{p,\mathcal A(t)}(t)=[\boldsymbol\gamma_{p,n}(t)]_{n\in\mathcal A(t)}\), each branch jointly fits \(\Delta\mathbf h_p(t)\) on this template bank by complex least squares. The fit yields one unconstrained complex coefficient \(\widehat\alpha_{p,n}(t)\in\mathbb C\) per accepted tag, capturing its link amplitude and phase on that branch. Using \(p_n^\star(t)\), the reader preserves the measured target contribution by subtracting only the fitted responses of the other accepted tags:
\[
\widetilde{\mathbf h}_{p_n^\star,n}(t)=\Delta\mathbf h_{p_n^\star}(t)
-\sum_{j\in\mathcal A(t)\setminus\{n\}}
\widehat\alpha_{p_n^\star,j}(t)\boldsymbol\gamma_{p_n^\star,j}(t).
\]
The local alignment is used only to represent the current interfering responses; the subsequent log-magnitude curvature and quadratic sub-bin fit on \(\widetilde{\mathbf h}_{p_n^\star,n}(t)\) re-estimates the target \((f_{r,n}(t),f_{s,n}(t))\) inside those search windows. This target-specific refit preserves the humidity-dependent sensing shift and is the only step that outputs a new spacing estimate.

\subsubsection{Output States and Rejection Diagnostics}
\label{ap:operating-envelope}

Coverage is computed over wearer--frame instances and requires a valid target-specific spacing estimate, as defined in Sec.~\ref{sec:ExpSetup}; the rejection rate is \(1-\mathrm{coverage}\). Short-term tracking hold remains outside coverage and accepted-frame identity metrics, which are evaluated at the frame level before the downstream breath-level state update (Appendix~\ref{ap:Breath-aware}).

The rejection rates corresponding to the coverage values in Tables~\ref{tab:concurrent_tracking_summary} and~\ref{tab:motion_tracking_summary} are 7.5\% for five-wearer natural yaw, 11.4\% for five-wearer speech, 9.4\% for the dense ten-wearer stress test, and 20.0\% for five-wearer walking with sway.

Each rejected instance is assigned to the first processing stage that fails. A \emph{primary-pair miss}, or physical link deep fade, occurs when no stable reference--sensing pair is detected. A \emph{codeword-geometry rejection} covers the absence of a compatible codeword or an unresolved assignment collision. An \emph{evidence-quality rejection} covers insufficient observed pair structure, failure to enter the positive sparse support, confidence below the reliability threshold, or evidence that has not yet met the temporal-persistence rule. A \emph{target-refit rejection} occurs when a reconstruction-eligible identity cannot produce a valid branch-local reference--sensing refit after interference cancellation. This stage ordering makes the categories mutually exclusive.

\subsection{Breath-Aware Aggregation of the Self-Referenced Spacing Trace}\label{ap:Breath-aware}

Building on Sec.~\ref{sec:Breathing}, the estimator receives only refined per-tag spacing estimates from valid target-specific refits. Frames rejected during attribution or maintained only in the short-term tracking-hold state do not enter this trace.

\subsubsection{Accepted Spacing Trace and Respiration Timing}

Short gaps between accepted time-stamped spacing samples are interpolated onto a uniformly sampled sequence \(x[n]\), where \(n\) indexes sample time and \(x\) is expressed in MHz. An outlier rule based on the median and scaled median absolute deviation (MAD) suppresses isolated peak-fitting spikes. Respiration-band temporal filtering and local polynomial smoothing~\citep{SavitzkyGolay1964} produce a timing sequence \(x_s[n]\) and time derivatives \(\dot{x}_s[n]\) and \(\ddot{x}_s[n]\), expressed in MHz/s and MHz/s\(^2\), respectively.

Using the Hilbert transform, denoted by \(\mathcal{H}\), the analytic signal and unwrapped phase are \(z[n]=x_s[n]+j\,\mathcal{H}\{x_s[n]\}\) and \(\phi[n]=\operatorname{unwrap}(\arg z[n])\). Successive \(2\pi\) phase advances mark complete respiratory cycles. The tag-specific spacing--RH calibration determines the exhalation label independently of analytic-phase sign. Exhalation is assigned to the high-RH portion under that mapping; depending on the initial peak ordering, this can be the higher- or lower-spacing portion, while the complementary portion is inhalation.

\subsubsection{Exhalation Plateau and Breath-Level State}

Within each detected exhalation window \(W_k\), plateau candidates are samples with jointly small slope and curvature:
\[
P_k=
\left\{
n\in W_k:
\left|\dot{x}_s[n]\right|<\tau_{s,k},
\ \left|\ddot{x}_s[n]\right|<\tau_{c,k}
\right\}.
\]
The slope and curvature thresholds, in MHz/s and MHz/s\(^2\), are lower-quantile rules computed within the exhalation window. A plateau is valid only when it provides sufficient contiguous duration and accepted-sample support for a stable estimate.

For a valid plateau, the breath-level spacing observation is \(\widehat{\Delta f}_k=\operatorname{median}\{x[n]\mid n\in P_k\}\). A dimensionless plateau-quality score \(q_k\) combines within-plateau dispersion with the quality of the underlying peak fits. A fixed quality-weighted update operator \(\mathcal U\) combines successive valid observations, giving lower influence to lower-quality plateaus. With \(v_k\) denoting plateau validity, the breath-level spacing state is
\[
\widetilde{\Delta f}_k
=
\begin{cases}
\mathcal U\!\left(\widetilde{\Delta f}_{k-1},\widehat{\Delta f}_k;q_k\right),
& v_k=1,\\
\widetilde{\Delta f}_{k-1},
& v_k=0\ \text{and the state is initialized}.
\end{cases}
\]
Before the first valid plateau, the state remains uninitialized. An invalid plateau therefore outputs no new breath-level update but retains an initialized state. The RH mapping operates on the current initialized state, whether newly updated or held.

Short-term identity hold and breath-level state hold operate at different stages of the pipeline: identity hold maintains only the reader's identity association during brief spectral dropouts, whereas breath-level hold retains the last breath-level spacing aggregate when a newly accepted trace does not contain a valid exhalation plateau. New frame-level spacing estimates arise solely from valid target-specific refits.

\section{Prototype Construction, Readability, and Deployment}\label{ap:construction_deployment}

\subsection{Fabrication Process and Prototype Integration}
\label{ap:fabrication_design_details}

\begin{figure}[tbp]
    \centering
    \includegraphics[width=0.75\linewidth]{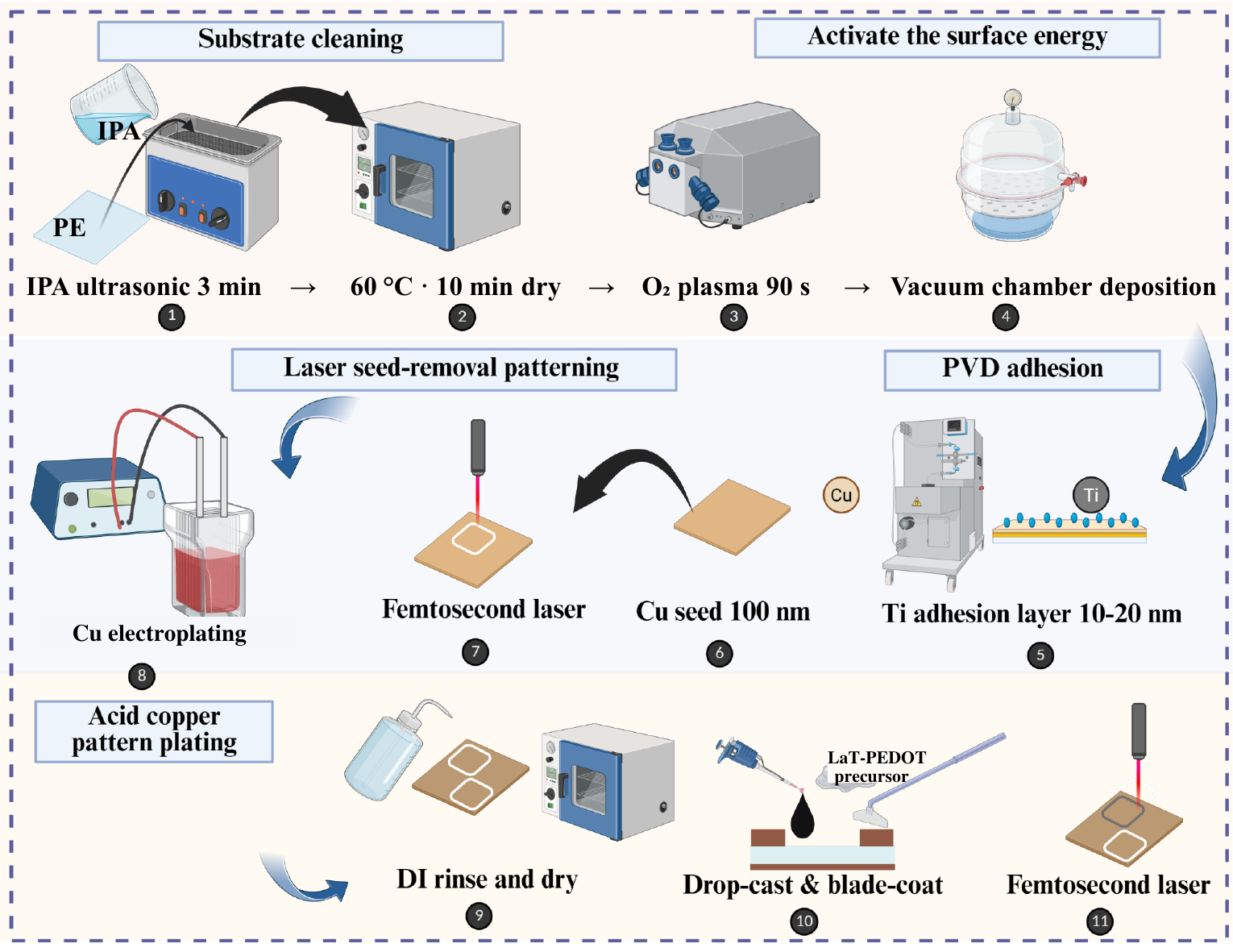}
    \caption{Research-prototype seed--pattern--plate and sensing-layer integration workflow. The process separates fine RF-pattern definition from conductor-thickness build-up on a flexible PE carrier, then deposits and laser-patterns the humidity-responsive sensing layer.}
    \Description{An eleven-step illustrated workflow follows arrows across three rows. It starts with cleaning and drying a flexible polyethylene sheet, then surface activation and thin-film deposition. The middle row depicts adhesion and copper seed layers, laser patterning, and a plating bath. The final row shows rinsing and drying, coating the sensing layer between conductors, and a final laser-patterning step.}
\label{fig:prototype_workflow}
\end{figure}

Fig.~\ref{fig:prototype_workflow} summarizes the research-prototype fabrication sequence.

\begin{figure}[tbp]
    \centering
    \includegraphics[width=\linewidth]{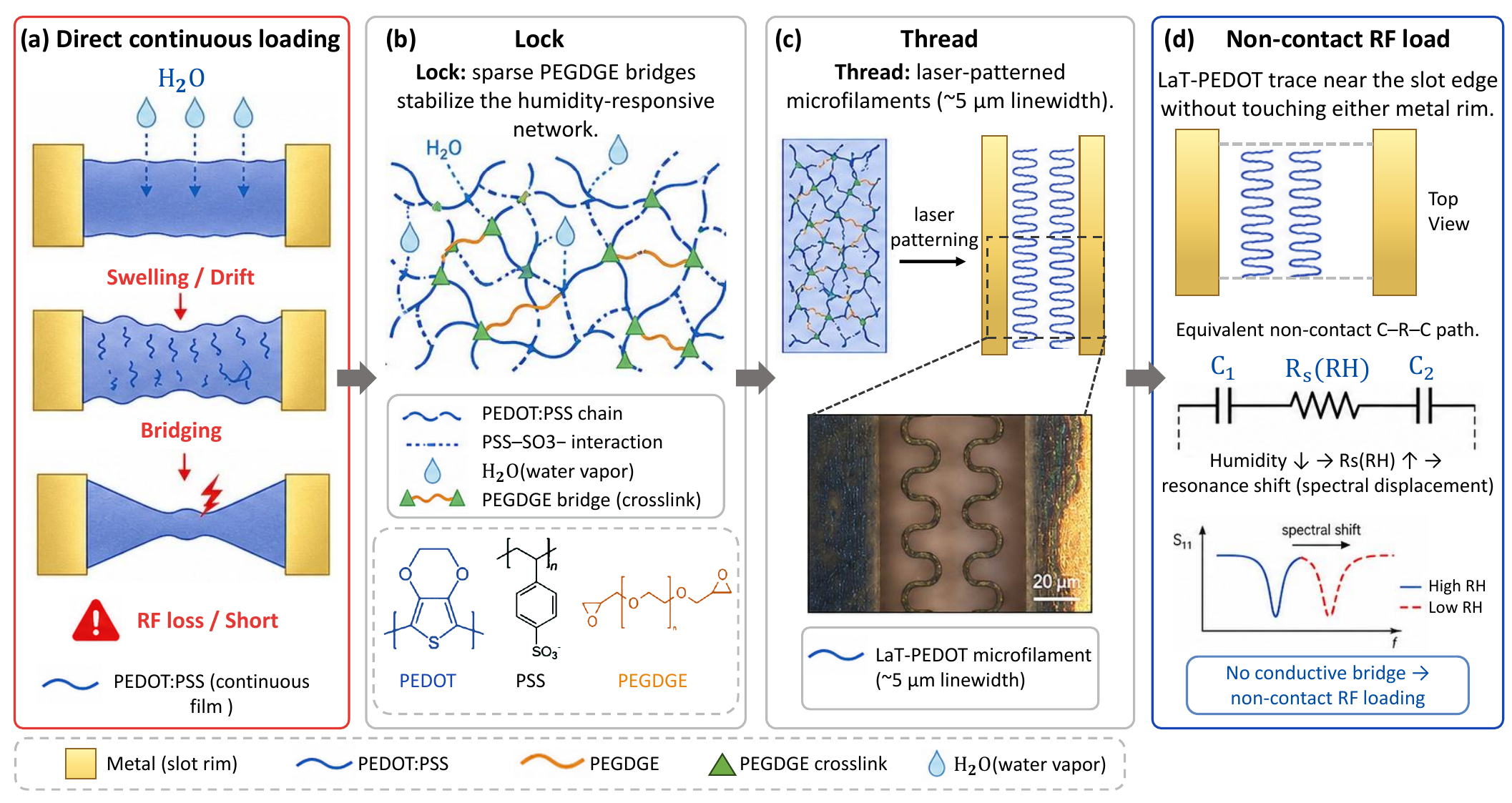}
       \caption{LaT-PEDOT integration as a non-contact RF load.
(a) Direct continuous loading is unsuitable for MaskTag: a blanket PEDOT:PSS film recovers slowly after high-humidity exposure, degrades under liquid-water contact, and can electrically bridge the slot, causing excessive RF loss or shorting.
(b) The Lock step introduces sparse PEGDGE crosslinks that stabilize the hydrophilic PEDOT:PSS network while preserving vapor access.
(c) The Thread step patterns the cured layer into microscale serpentine microfilaments.
(d) The microfilaments are placed near the slot-edge field with controlled clearance from both metal rims, forming a non-contact C--R--C branch that converts $R_s(\mathrm{RH})$ changes into spectral displacement without a conductive bridge.}
\Description{Four panels show the transition from a continuous polymer film to a non-contact RF load. Panel a illustrates swelling and conductive bridging between metal rims. Panel b shows sparse crosslinks joining polymer chains while water vapor enters the network. Panel c shows laser-patterned serpentine microfilaments and a microscope image. Panel d places these filaments between separated metal rims, shows the equivalent series capacitor-resistor-capacitor branch, and illustrates a humidity-dependent shift of the sensing notch.}
\label{fig:lat_pedot_integration}
\end{figure}

\subsubsection{LaT-PEDOT Patterning Window and Acceptance Criteria}
\label{sec:laser_parameter}

Femtosecond laser patterning defines the LaT-PEDOT microfilaments after curing. The usable peak fluence is at or above the threshold for removing the cured sensing layer and below the threshold for visible or electrical damage to the PE-supported stack and neighboring conductors. Beam size, scan overlap, and pulse repetition are calibrated together on the fabricated stack so that the polymer is removed continuously without heat accumulation or substrate distortion. This processing window is used for all prototypes, followed by optical inspection of trace continuity, clearance, and absence of debris across the slot.

\paragraph{LaT-PEDOT process and acceptance.}
\label{ap:recipe_lat}

The sensing layers use one fixed PEDOT:PSS formulation with sparse PEGDGE crosslinking and a wetting adjustment compatible with uniform deposition. After solvent removal and thermal curing, the Thread step patterns the layer into a serpentine microfilament trajectory near the slot-edge field while maintaining clearance from both metal rims. We jointly validate the formulation, deposited volume, curing schedule, and laser settings for the selected substrate and fabrication equipment.

Process-level acceptance requires the cured layer to remain stable under the humidity protocol and the patterned microfilaments to remain continuous, edge-following, and separated from both metal rims. Final spectral and identity checks are applied after assembly using the prototype screening criteria below.

\subsubsection{Prototype Geometry Constraints}
\label{ap:Parameters}

We tune the dimensions together to place the sensing, reference, and ID features within the 5~GHz readout band. After fabrication, we measure the spectrum of each tag. This post-fabrication spectral profile serves as the reference template for the reader. The carrier stack provides mechanical support, while the metal thickness is selected to maintain conductor continuity and limit loss.

\subsubsection{Seed--Pattern--Plate Metallization and Electroplating}
\label{ap:plating}

The prototypes use a seed--pattern--plate workflow on a flexible PE carrier. Surface activation prepares the carrier for adhesion, and deposition of a continuous titanium (Ti)/Cu seed stack produces the conductive precursor layer. Femtosecond-laser patterning removes unwanted seed material and defines the slot, feed, coupling window, ID features, contact pads, and temporary plating connections. Copper electroplating builds conductor thickness only on the retained pattern, after which the temporary connections and residual seed are removed. This sequence separates fine RF-feature definition from conductor-thickness build-up and preserves the micrometer-scale slot-gap, coupling-window, and ID-feature geometries needed by the spacing readout.

We jointly validate surface activation, seed thickness, laser scanning, bath conditions, and the plating schedule for the selected PE stock and fabrication equipment. Acceptance requires continuous conductors, clean non-bridging gaps, controlled loss, and resonance locations within the readout band that remain resolvable.

\subsubsection{Assembly of the Sensing and Reference Branches with Mask-Valve Integration}

After metallization, LaT-PEDOT is integrated only in the exposed sensing region. The cured polymer is patterned as described in Sec.~\ref{sec:laser_parameter}. The cover prevents direct user contact with the polymer while preserving vapor access and helping maintain the physical spacing that defines the non-contact RF load. The assembled sensing side faces the in-mask air, with the feed and PMRS side facing the external reader (Sec.~\ref{sec:prototype_workflow}).

\paragraph{Prototype Quality Control and Screening Criteria.}
\label{ap:prototype_quality_gates}

Each completed prototype undergoes one post-fabrication acceptance check before entering evaluation. Optical inspection checks trace continuity, the absence of seed residues across the slot, and the non-bridging placement of the LaT-PEDOT microfilaments. Spectral inspection checks that the reference and sensing resonances are present and separated by the intended spectral guard region. Reader-side inspection checks that the ID features remain detectable without masking the reference--sensing peak pair. Prototypes that fail any of these checks are not used for the evaluation. After prototype acceptance, Sec.~\ref{sec:ExpSetup} verifies link readability for each session geometry.

\subsection{Electromagnetic Design for Wide-Angle and Reader-Facing PMRS Readability}\label{ap:Derivation_PMRS_Retrodirection}

\subsubsection{Equivalent Magnetic-Ring Model for Wide-Angle Readability}

To provide design intuition for the PMRS aperture (Sec.~\ref{sec:PMRS}), we use an equivalent circular ring model to explain why a circumferential slot can reduce orientation-dependent monostatic nulls. In a balanced-path approximation for the coupled circumferential currents, observation along the incident direction yields constructive addition. The ring distributes the scattering path around the aperture, reducing sensitivity to a deep local null under yaw or pitch. The matched-control measurements in Sec.~\ref{sec:motion_tracking} establish the realized wide-angle readability under loss, feed asymmetry, near-body loading, and higher-order modes.

\subsubsection{External-Coupling Margin}
\label{ap:proof_couple}

The coupling window increases the observable return without globally retargeting the slot perimeter. Its effective coupling capacitance is
\begin{equation}
C_{\mathrm{win}}\approx\epsilon_0\epsilon_{\mathrm{eff,slot}}
\frac{L_{\mathrm{cell}}W_{\mathrm{cell}}}{g_c},
\label{eq:cwin}
\end{equation}
where \(L_{\mathrm{cell}}W_{\mathrm{cell}}\) is the local window area and \(g_c\) is the effective coupling separation. For a resonator with equivalent capacitance \(C_r\) coupled to a feed line of characteristic impedance \(Z_0\) through a small capacitive port, the external quality factor scales as
\begin{equation}
Q_e\approx\frac{C_r}{Z_0\omega_0 C_{\mathrm{win}}^2}.
\label{eq:qe_cwin}
\end{equation}
Increasing \(C_{\mathrm{win}}\) lowers \(Q_e\) and strengthens external coupling. The loaded quality factor satisfies \(1/Q_L=1/Q_0+1/Q_e\), where \(Q_0\) is the intrinsic quality factor including radiation, conductor, and dielectric losses.

A very small coupling window leaves \(Q_e\) too high, weakening the observable return and reducing read range. An overly large window lowers \(Q_e\) too far, broadens the resonance, and degrades peak localization. The coupling window provides enough external return for meter-scale readout while preserving the sharp sensing and reference resonances needed for reference--sensing spacing tracking.

\begin{figure}[tbp]
  \centering
    \includegraphics[width=0.6\linewidth]{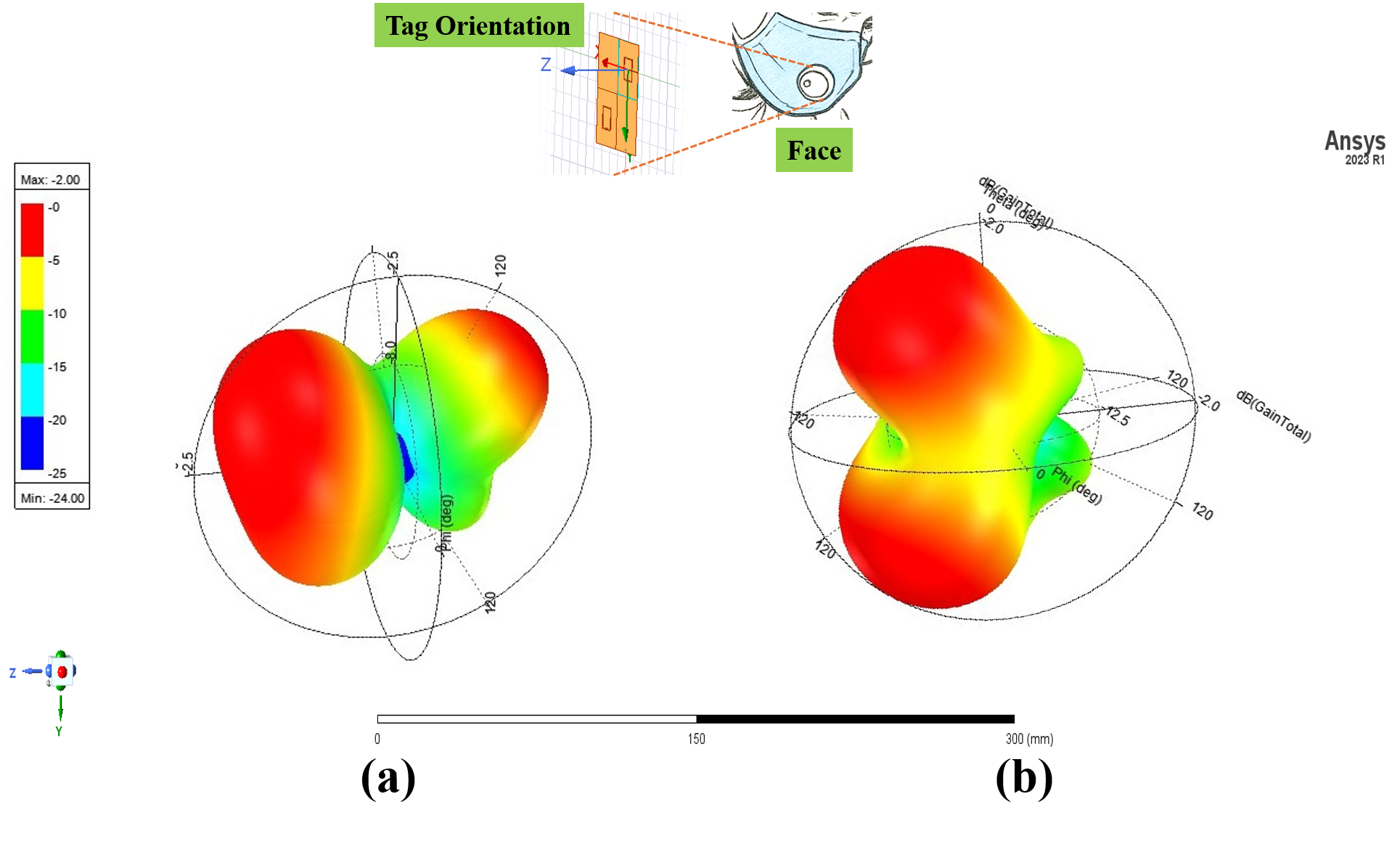}
  \caption{Outward-biased stackup for reader-facing return.
(a) A symmetric stack radiates comparable energy toward both sides of the slot.
(b) Reducing the wearer-facing electrical thickness biases the simulated main
lobe toward the outward reader side while preserving the valve-scale stackup.}
  \Description{Two three-dimensional simulated radiation patterns share a gain color scale. The left pattern has prominent lobes toward both sides of the tag, while the right pattern redistributes the lobes toward the outward side. An inset relates tag orientation to a mask worn on the face.}
\label{fig:outward_biased_stackup}
\end{figure}

\subsubsection{Asymmetric Electrical Thickness for Reader-Facing Return}
\label{ap:thickness}

A mask-mounted slot aperture radiates toward both the wearer and the outward reader. After preserving the sensing exposure and dual-resonance spectral geometry, the stackup biases more of the limited return toward the outward reader side.

We model the slot mouth as a voltage-driven aperture with wearer-facing and outward radiation conductances \(G_+\) and \(G_-\). The outward power fraction is \(\rho_{\mathrm{out}}=G_-/(G_++G_-)\). The governing thickness parameter is electrical:
\[
\xi_\pm=k_0\sqrt{\epsilon_\pm}h_\pm,
\]
where \(k_0\) is the free-space wavenumber, \(\epsilon_\pm\) is the effective permittivity on each side of the slot, and \(h_\pm\) is the corresponding physical thickness. For electrically thin layers, changing thickness mainly alters stored reactive energy and has little effect on radiation conductance. In a moderate electrical-thickness regime, small asymmetries can change \(G_+\) and \(G_-\) enough to bias the simulated pattern. Excessive thickness, however, increases form-factor burden and can introduce additional loss or surface-wave effects.

We therefore keep both sides within a moderate electrical thickness range and slightly reduce the wearer-facing electrical thickness. This stackup requires no added reflector. Full-wave simulation in Fig.~\ref{fig:outward_biased_stackup} verifies this front--back allocation trend.

\subsection{Practical Deployment and Scalability Considerations}
\label{ap:translation}

\subsubsection{Manufacturing Compatibility and Cost}
MaskTag's operating principle is compatible with scalable fabrication routes beyond the sputtering and femtosecond-laser patterning used for controlled prototyping. Its chipless, battery-free architecture, PE substrate, Cu metallization, and solution-processable LaT-PEDOT layer readily lend themselves to printing, plating, and roll-to-roll manufacturing. The demonstrated fabrication margins define the continuity, spectral-registration, packaging, and process-tolerance targets for these manufacturing routes. At manufacturing scale, material use, process yield, metallization, and packaging jointly determine unit cost. Manufacturing must preserve the required RF tolerance and sensing repeatability.

\subsubsection{Material Exposure}
MaskTag's mask-side stack contains PEDOT:PSS stabilized with PEGDGE, PE, Cu, Ti, and a breathable top film, with no battery or active electronics. Deployment qualification requirements include respiratory-path safety and biocompatibility evaluation under standards from the International Organization for Standardization (ISO), including ISO 18562 and ISO 10993, together with particle shedding, extractables and leachables, corrosion, valve flow, pressure drop, and packaged aging.

\section{Complete Participant and Concurrent Results}\label{ap:complete_results}

\subsection{Three-Hour On-Mask Tracking Performance Across Participants}\label{ap:onmask_subjects}

Each session lasted 180 min, while the reported metrics use the valid time-aligned recording intervals before and after the planned RF-acquisition pause. Within these intervals, samples are excluded only when either the MaskTag stream or the hygrometer stream has a logging gap or a missing timestamp.

\begin{table}[htbp]
\centering
\caption{Three-Hour On-Mask Tracking Performance Across Participants. Metrics are participant-level values computed against a synchronized compact in-mask reference over valid time-aligned estimates.}
\label{tab:onmask_subjects}
\begin{tabular}{lccccc}
\toprule
Participant & Wear duration & MAE (\% RH) & RMSE (\% RH) & Pearson \(r\) & Within \(\pm2\%\) RH \\
\midrule
P1 & 180 min & 0.28 & 0.32 & 0.997 & 99.5 \\
P2 & 180 min & 0.17 & 0.22 & 0.997 & 99.9 \\
P3 & 180 min & 0.45 & 0.62 & 0.996 & 97.7 \\
P4 & 180 min & 1.89 & 2.61 & 0.951 & 85.6 \\
P5 & 180 min & 1.16 & 1.34 & 0.959 & 91.3 \\
P6 & 180 min & 0.24 & 0.29 & 0.997 & 99.9 \\
P7 & 180 min & 1.00 & 1.26 & 0.963 & 92.3 \\
P8 & 180 min & 0.73 & 0.91 & 0.986 & 92.5 \\
P9 & 180 min & 0.40 & 0.44 & 0.996 & 97.9 \\
P10 & 180 min & 1.67 & 2.32 & 0.958 & 90.6 \\
P11 & 180 min & 0.70 & 0.83 & 0.992 & 94.7 \\
P12 & 180 min & 0.56 & 0.66 & 0.996 & 97.7 \\
P13 & 180 min & 0.67 & 0.87 & 0.994 & 97.4 \\
P14 & 180 min & 0.30 & 0.37 & 0.996 & 98.3 \\
P15 & 180 min & 1.76 & 2.34 & 0.958 & 87.5 \\
\midrule
Median & 180 min & 0.67 & 0.83 & 0.994 & 97.4 \\
IQR & -- & 0.35--1.08 & 0.41--1.30 & 0.961--0.996 & 91.8--98.1 \\
\bottomrule
\end{tabular}
\end{table}

\FloatBarrier
\subsection{Dense Concurrent Geometry and Attribution Boundary}\label{ap:concurrent_geometry}

We use the 5 GHz OFDM SDR reader with a directional antenna for concurrent interrogation. The actual reader--tag ranges span from \(\SI{0.58}{\meter}\) to \(\SI{1.79}{\meter}\), with a mean range of \(\SI{1.22}{\meter}\). The azimuth angle \(\phi\), defined as the horizontal angle between the antenna main-beam direction and the line of sight to the tag, has a mean absolute value of \(\SI{20.6}{\degree}\) and a maximum absolute value of \(\SI{44.1}{\degree}\). P5 is an unobstructed mid-range case, and P6 adds human blockage at a comparable range and angle. P7 uses mid-far side incidence, P9 is a far frontal case, and P8 and P10 occupy the far corners.

The predefined P1--P10 topology establishes a one-to-one mapping between each registered tag identity and its assigned spatial location, providing ground truth for evaluating single-shot decoding across the designed range, off-boresight, blockage, and multipath conditions. A mismatch is counted as a tag-attribution error.

The reader operates at \SI{10}{\hertz}, so each 30-s window contains approximately 300 frame-level interrogations of the same ten-tag superposed channel. To characterize the temporal variability of the single-shot attribution error at each location, we divide the 30-min concurrent experiment into 60 non-overlapping 30-s windows. Within each window, we compute the window-level error rate for each location as the fraction of frame-level readouts in which the tag worn at that location is incorrectly attributed. The location-level rate is the mean across the 60 windows.

We define \(d_{\mathrm{sep,min}}\) as the smallest inter-tag frequency spacing required to keep concurrent tag responses separable under a given geometry. We denote the maximum frequency-estimation error under a given geometry by \(e_{f,\max}\).

\subsection{Detailed Trajectory-Level Concurrent Tracking Metrics}\label{app:concurrent_details}

\begin{figure}[htbp]
    \centering
    \includegraphics[width=0.55\linewidth]{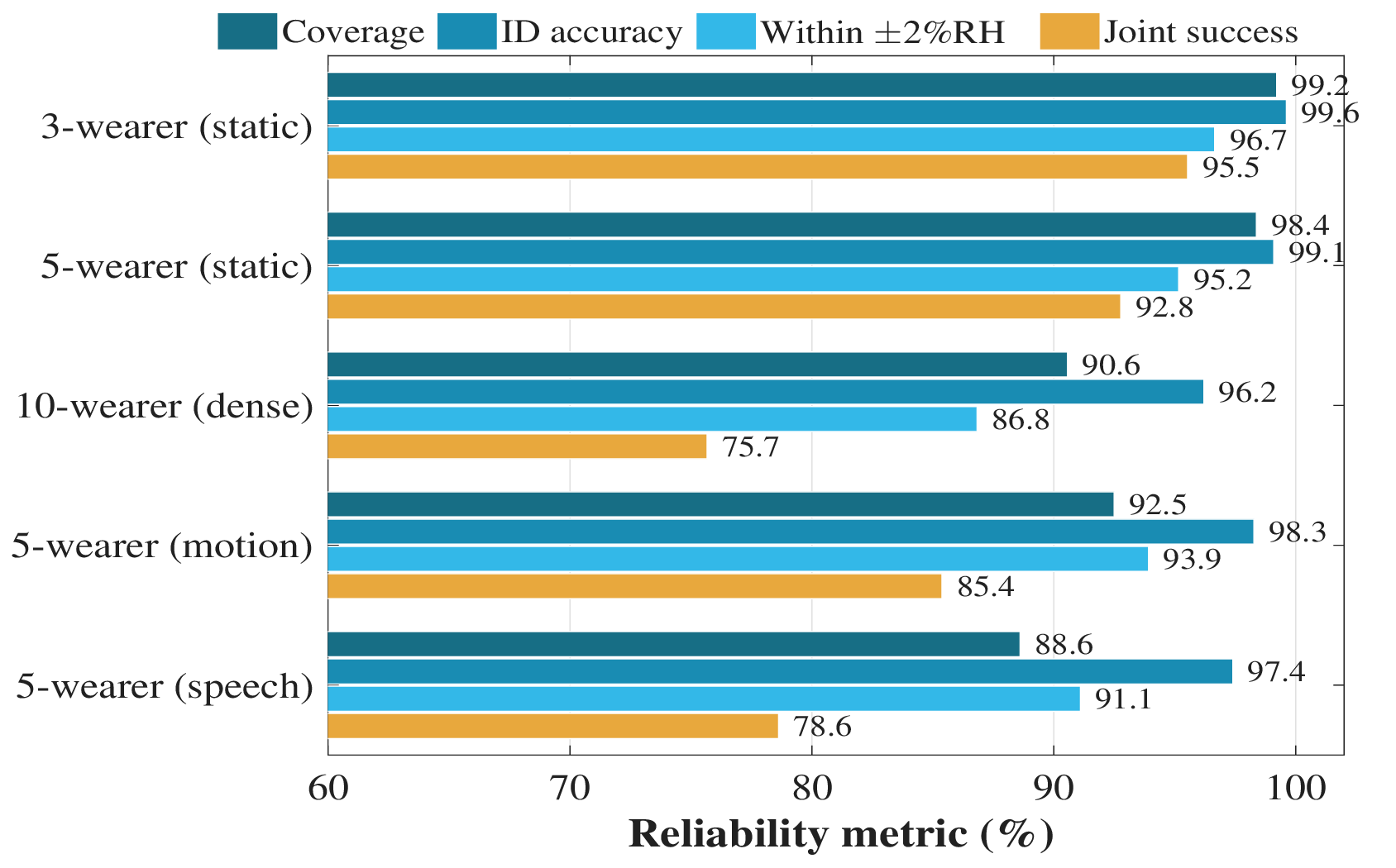}
    \caption{Cross-scenario reliability of concurrent MaskTag tracking. Bars summarize reader-output coverage, accepted-frame ID accuracy, within $\pm 2\%$ RH rate among accepted and correctly attributed frames, and all-frame joint success across static, dense, motion, and speech conditions.}
\Description{Grouped horizontal bars compare coverage, ID accuracy, humidity agreement within $ \pm 2\%$ RH, and joint success in five scenarios. The two static scenarios have the highest overall reliability. Dense ten-wearer operation, motion, and speech reduce coverage and joint success more than accepted-frame ID accuracy, with dense operation showing the lowest joint success.}
\label{fig:concurrent_summary}
\end{figure}

Fig.~\ref{fig:concurrent_summary} reports the within-\(\pm2\%\) RH rate among accepted and correctly attributed frames across wearers, complementing the error and tracking metrics in Table~\ref{tab:concurrent_tracking_summary}.

\FloatBarrier

\section{Longitudinal In-Mask RH Observation}\label{ap:motivating_observation}

\begin{figure}[tbp]
    \centering
    \includegraphics[width=0.5\linewidth]{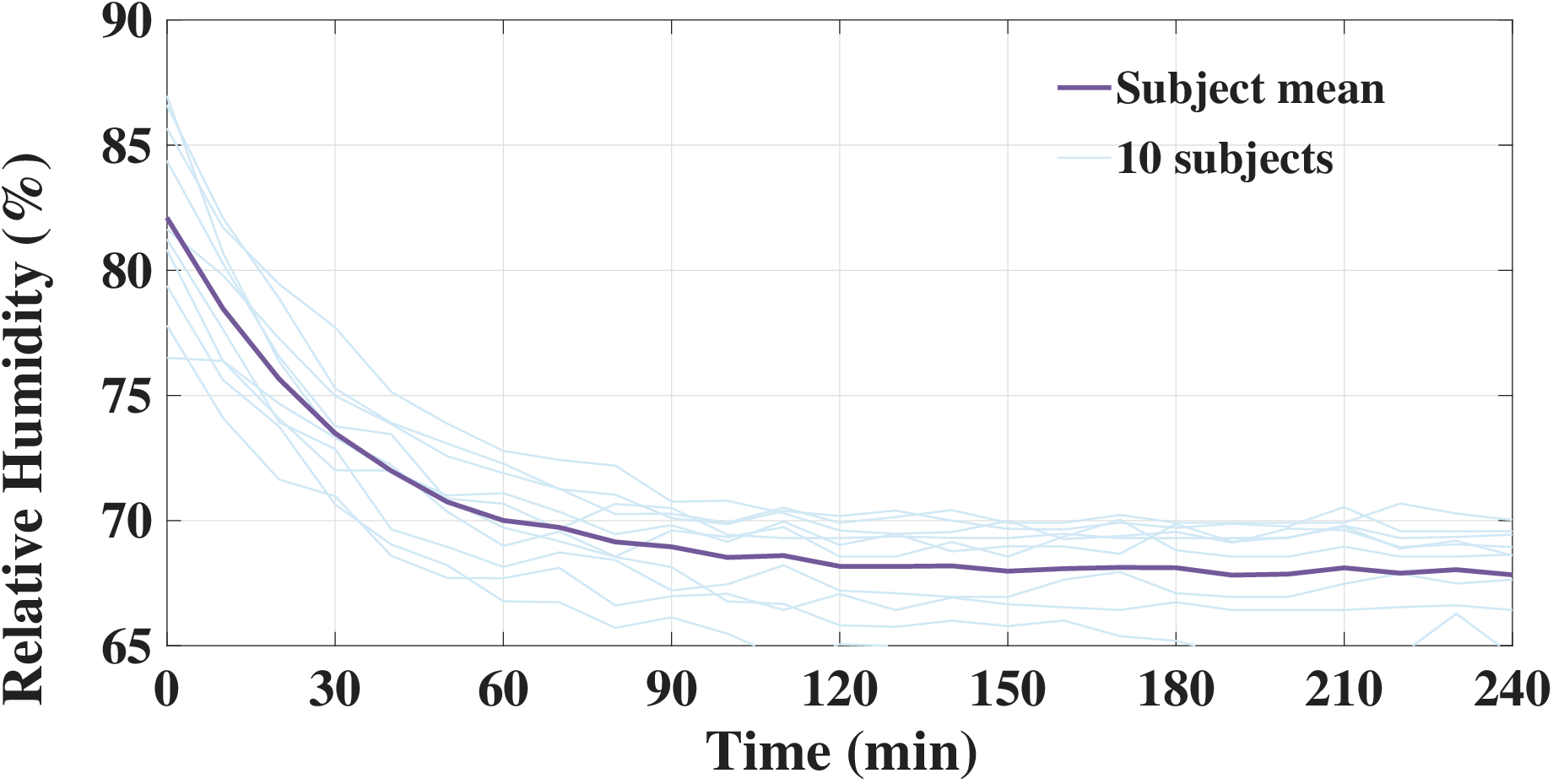}
    \caption{Longitudinal in-mask RH trends across participants during a four-hour water-abstinence protocol. The result motivates personalized trend-based hydration support and dehydration-risk prompts based on sustained within-user change.}\Description{A four-hour humidity time series overlays ten individual participant traces and a thicker participant-mean curve. The traces start at different humidity levels, fall most rapidly early in the observation, and then flatten. The mean curve follows the same downward-then-levelling pattern. Some individual traces meet the lower displayed humidity boundary near the end of the observation.}
\label{fig:water_lack}
\end{figure}

Under a four-hour water-abstinence protocol, we monitored 10 participants at 10-minute intervals. In-mask RH showed an apparent longitudinal decline across the observation period (Fig.~\ref{fig:water_lack}). These longitudinal measurements support the hydration-monitoring discussion in Secs.~\ref{sec:Introduction} and~\ref{sec:Discussion}.

\end{document}